\documentclass[10pt,twocolumn,letterpaper]{article}

\usepackage[pagenumbers]{template/cvpr}
\usepackage{amsmath,amssymb,amsthm,booktabs}
\newcounter{lemma}
\newcounter{proposition}
\newcounter{corollary}
\newcounter{assumption}

\usepackage{xcolor,colortbl}
\usepackage[skins,xparse]{tcolorbox}
\definecolor{IFBoxProposition}{HTML}{8D5145}
\definecolor{IFBoxCorollary}{HTML}{466A88}
\definecolor{IFBoxLemma}{HTML}{466A88}
\definecolor{IFBoxAssumption}{HTML}{747C84}
\definecolor{IFStatementFill}{HTML}{F5F7F9}
\definecolor{IFStatementInk}{HTML}{243542}
\newsavebox{\IFStatementTagBox}

\newcommand{\IFBoxTitle}[4]{
  \sbox{\IFStatementTagBox}{
    \begin{tabular}[t]{@{}r@{}}
      #1~#2
      \if\relax\detokenize{#4}\relax\else
        \\{\normalfont\scriptsize Proof in App.~\ref{#4}}
      \fi
    \end{tabular}}
  \parbox[t]{\dimexpr\linewidth-\wd\IFStatementTagBox-8pt\relax}{\raggedright #3}
  \hfill\usebox{\IFStatementTagBox}}
\tcbset{ifstatement/.style={enhanced, frame hidden, sharp corners,
  colback=IFStatementFill, colbacktitle=IFStatementFill, coltitle=IFStatementInk,
  borderline west={1.2pt}{0pt}{#1}, boxrule=0pt, titlerule=0pt, boxsep=0pt,
  fonttitle=\bfseries\normalsize, left=5pt, right=4pt, top=2pt, bottom=2pt,
  toptitle=3pt, bottomtitle=1.5pt,
  before skip=4pt plus 1pt minus 1pt, after skip=4pt plus 1pt minus 1pt,
  before upper={\IFDisplaySkips}}}
\NewTColorBox{proposition}{O{} O{}}{ifstatement=IFBoxProposition, fontupper=\small, code={\refstepcounter{proposition}},
  title={
    \if\relax\detokenize{#2}\relax
      \IFBoxTitle{Proposition}{\theproposition}{#1}{#2}
    \else
      {\fontsize{9.4pt}{11.4pt}\selectfont#1}\hfill\mbox{\normalfont\small Prop.~\theproposition\,
        {\scriptsize(\hyperref[#2]{App.~\ref*{#2}})}}
    \fi}}
\NewTColorBox{corollary}{O{} O{}}{ifstatement=IFBoxCorollary, fontupper=\small, code={\refstepcounter{corollary}},
  title={\IFBoxTitle{Corollary}{\thecorollary}{#1}{#2}}}
\NewTColorBox{lemma}{O{} O{}}{ifstatement=IFBoxLemma, code={\refstepcounter{lemma}},
  title={\IFBoxTitle{Lemma}{\thelemma}{#1}{#2}}}
\NewTColorBox{assumption}{O{} O{}}{ifstatement=IFBoxAssumption, code={\refstepcounter{assumption}},
  title={\IFBoxTitle{Assumption}{\theassumption}{#1}{#2}}}
\definecolor{IFAccent}{HTML}{2D648C}
\definecolor{IFInk}{HTML}{243542}
\definecolor{IFMethodFill}{HTML}{EAF2F7}
\definecolor{IFCategoryFill}{HTML}{F2F3F5}
\definecolor{IFFindingFill}{HTML}{F2F6F8}
\newcommand{\best}[1]{\ifmmode\mathbf{#1}\else\textbf{#1}\fi}
\newcommand{\second}[1]{\underline{#1}}

\newtcolorbox{IFfindingbox}{
  colback=IFFindingFill,colframe=IFAccent,
  boxrule=0pt,leftrule=0.8pt,arc=0pt,
  left=5pt,right=5pt,top=4pt,bottom=4pt,
  before skip=6pt,after skip=6pt,
  fontupper=\normalfont\normalsize
}

\usepackage{nicematrix,tabularx}
\definecolor{IFMainSpectrum}{HTML}{F2F4F7}
\definecolor{IFMainCalib}{HTML}{F7F5F1}
\definecolor{IFMainOurs}{HTML}{E0EBF5}

\ifdefined\newfontfamily
  \newfontfamily\IFTableNumbers{TeX Gyre Termes}
\else
  \let\IFTableNumbers\rmfamily
\fi
\newcommand{\IFNorm}[2]{{\IFTableNumbers#1\kern.8pt\makebox[19.5pt][l]{\fontsize{5.5}{6}\selectfont\color{black!75}(#2)}}}
\newcommand{\IFRaw}[1]{{\IFTableNumbers#1\kern.8pt\makebox[19.5pt]{}}}

\newlength{\IFPairedScoreWidth}
\newcommand{\IFScoreWithSD}[2]{#1\kern.5pt{\fontsize{5.5}{6.5}\selectfont\textpm#2}}
\newcommand{\IFPair}[2]{
  {\IFTableNumbers
  \makebox[\IFPairedScoreWidth][r]{#1}\kern1pt
  \textcolor{black!55}{/}\kern1pt\makebox[\IFPairedScoreWidth][l]{#2}}
}

\usepackage{algorithm,algpseudocode}
\usepackage{graphicx}
\usepackage{fontawesome5}
\usepackage{placeins,multicol}

\newlength{\IFFloatGap}
\makeatletter
\AtBeginDocument{
  \setlength{\textfloatsep}{\IFFloatGap}
  \setlength{\dbltextfloatsep}{\IFFloatGap}
  \setlength{\floatsep}{\IFFloatGap}
  \setlength{\dblfloatsep}{\IFFloatGap}
  \setlength{\intextsep}{\IFFloatGap}
  \setlength{\@fpsep}{\IFFloatGap}
  \setlength{\@dblfpsep}{\IFFloatGap}
  \flushbottom

  \setlength{\baselineskip}{\dimexpr\baselineskip\relax plus 0.25pt}
}
\makeatother

\makeatletter
\def\cvprsection{\@startsection{section}{1}{\z@}
  {-8pt plus -2pt minus -1pt}{5pt}{\large\bf}}
\def\cvprsubsection{\@startsection{subsection}{2}{\z@}
  {-6pt plus -2pt minus -1pt}{4pt}{\elvbf}}
\def\cvprsubsubsection{\@startsection{subsubsection}{3}{\z@}
  {-5pt plus -1pt minus -1pt}{3pt}{\tenbf}}
\newcommand{\IFDisplaySkips}{
  \setlength{\abovedisplayskip}{5pt plus 2pt minus 1pt}
  \setlength{\belowdisplayskip}{5pt plus 2pt minus 1pt}
  \setlength{\abovedisplayshortskip}{2pt plus 1pt}
  \setlength{\belowdisplayshortskip}{3pt plus 1pt minus 1pt}}
\g@addto@macro\normalsize{\IFDisplaySkips}
\g@addto@macro\small{\IFDisplaySkips}
\g@addto@macro\footnotesize{\IFDisplaySkips}
\AtBeginDocument{\IFDisplaySkips}
\makeatother

\renewcommand{\topfraction}{0.95}
\renewcommand{\textfraction}{0.05}
\definecolor{cvprblue}{rgb}{0.21,0.49,0.74}
\usepackage[pagebackref,breaklinks,colorlinks,allcolors=cvprblue]{hyperref}
\providecommand{\theHproposition}{\arabic{proposition}}

\def\confName{Preprint}
\def\confYear{}
\title{IF-Merge: Model Merging with Iterative Function-Space Feedback}
\author{%
Yifu Guo$^{1,*}$\quad Hongjin Lin$^{1,*}$\quad Haoxiang Zhu$^{2}$\quad Kaiyang Li$^{3}$\quad Zishan Xu$^{4}$\\[2pt]
JinYang Huang$^{2}$\quad Tianyi Wang$^{5}$\quad Wei-Shi Zheng$^{1}$\quad Enneng Yang$^{1,\dagger}$\quad Ruixuan Wang$^{1,\dagger}$\\[2pt]
{\small $^1$Sun Yat-sen University\quad $^2$Central South University}\\
{\small $^3$University of Connecticut\quad $^4$Shanghai Jiao Tong University}\\
{\small $^5$Southern University of Science and Technology}\\[1pt]
{\footnotesize $^*$Equal contribution.\quad $^\dagger$Corresponding authors.}\\[1pt]
{\small\href{https://github.com/euyis1019/IF-Merge}{\faGithub\ GitHub}%
}
}
\makeatletter
\patchcmd{\@maketitle}{\vskip .375in}{\vskip 0pt}{}{}
\patchcmd{\@maketitle}{\vspace*{24pt}}{\vspace*{4pt}}{}{}
\patchcmd{\@maketitle}{\vspace*{12pt}}{\vspace*{0pt}}{}{}
\patchcmd{\@maketitle}{\vskip .5em}{\vskip 2pt}{}{}
\patchcmd{\@maketitle}{\Large \bf \@title}{\Large \bf \raisebox{6pt}[\height][\depth]{\@title}}{}{}
\def\ps@IFPreprint{%
  \let\@oddhead\@empty
  \let\@evenhead\@empty
  \def\@oddfoot{\normalfont\hbox to\textwidth{%
    \rlap{\fontsize{8pt}{9.6pt}\selectfont\textit{Preprint}}\hfil\thepage\hfil}}%
  \let\@evenfoot\@oddfoot}
\makeatother
\hypersetup{
  pdftitle={IF-Merge: Model Merging with Iterative Function-Space Feedback},
  pdfauthor={Yifu Guo, Hongjin Lin, Haoxiang Zhu, Kaiyang Li, Zishan Xu, JinYang Huang, Tianyi Wang, Wei-Shi Zheng, Enneng Yang, Ruixuan Wang},
  pdfsubject={Model merging with iterative function-space feedback},
  pdfkeywords={model merging, function-space fitting, CLIP, Flan-T5}
}
\begin{document}
\maketitle
\thispagestyle{IFPreprint}
\begin{abstract}
Model merging combines multiple task experts into a single merged model. Existing methods mostly match the experts in weight or activation space, whereas the ultimate criterion lies in function space: the experts' predictions. Expanding the teacher--student KL divergence around the merged model shows that the prediction loss of a weight deviation depends jointly on activation statistics and output curvature, both of which change as the model is updated. We propose IF-Merge, an iterative method that fits the experts in function space. Starting from any merged model, IF-Merge re-estimates both on unlabeled samples in every round and solves all layers in parallel, without gradient training. IF-Merge improves over WA, TA, and Iso-CTS by an average of 13.04\% on CLIP with 8, 14, and 20 tasks and 5.23 points on Flan-T5-base. Ablations show that function-space fitting and re-estimation both contribute. We further analyze the endpoints reached from different initializations: their predictions become closer while their weight differences persist, and low-loss linear paths connect them.
\end{abstract}

\vspace{-10pt}
\section{Introduction}
\begin{figure}[t]
\centering
\includegraphics[width=.97\linewidth]{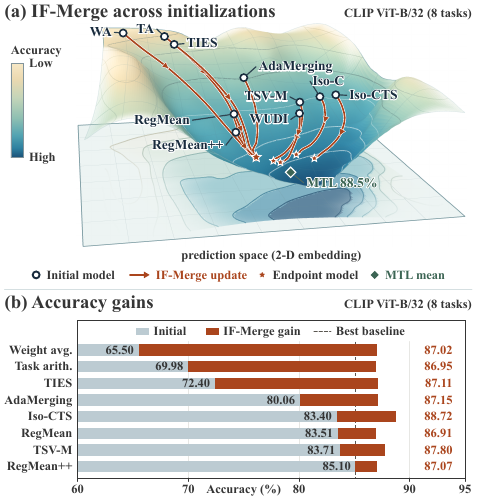}
\caption{IF-Merge from different initializations. (a) Multidimensional scaling of pairwise Jensen--Shannon (JS) distances between the models' predictive distributions; planar distances approximate prediction disagreement. IF-Merge brings the predictions closer and raises accuracy. The multi-task learning (MTL) reference is jointly trained on labeled data. (b) Accuracy of each initialization and the gain from IF-Merge with seed~0.}
\label{fig:teaser}
\vspace{-6pt}
\end{figure}
Model merging combines the parameters of multiple task experts into a single merged model, reusing fine-tuned capabilities without retraining~\cite{wortsman2022soups,ilharco2023taskarithmetic,yang2025survey}. The merged model usually lags each expert on its task; closing this gap with only the experts and a few unlabeled samples~\cite{jin2023regmean,yang2024adamerging} is the central problem.

Existing methods all pull the merged model toward the experts but differ in where they measure the distance. Weight Averaging (WA) and Task Arithmetic (TA) measure it directly in weight space, treating all parameter directions equally~\cite{wortsman2022soups,ilharco2023taskarithmetic}; TIES selects individual parameters by magnitude and sign, and TSV-M and Iso-C adjust the singular structure of task matrices~\cite{yadav2023ties,gargiulo2025tsv,marczak2025isotropic}, still using only the weights. Activation-space methods use a little task data to match each merged layer's output to the corresponding expert layer's, so directions the task data never activate drop out of the comparison~\cite{jin2023regmean,nguyen2026regmeanpp,buzzega2025com,gu2026featcal}. Some works go further to function space, guiding merging with prediction entropy, teacher--student Kullback--Leibler divergence (KL), or Fisher information~\cite{yang2024adamerging,gauthier2024dam,dalili2025samerging,matena2022fisher,tam2024mats}. Merging ultimately needs to match the experts' predictions, and close activations do not guarantee close predictions.

We measure this distance in function space, comparing the predictive distributions (softmax of the final logits) of the merged model and the experts on task inputs~\cite{dhawan2023fsd,dhawan2024fedfish}.
Expanding the KL between the two predictions around the merged model turns merging into a weighted fit to the expert weights, which we call the fitting objective. In it, each layer's weight-deviation cost depends jointly on both sides of the layer: activation statistics measure the activation change that a weight deviation induces, and output curvature measures the prediction loss that this change causes through the downstream network.
Activation-space fitting leaves out output curvature, so even its exact solution keeps a positive suboptimality gap under the fitting objective, which more accurate solving cannot remove.

We therefore propose IF-Merge, an iterative model merging method that combines activation statistics with function-space feedback and re-estimates both as the model is updated. IF-Merge starts from an existing merged model and in each round measures both on unlabeled samples. Because they depend on upstream and downstream layers, respectively, a single layer-by-layer pass can hardly keep them consistent; the weights of all layers are therefore solved in parallel from the same statistics, with the expert weights as references. The solutions form a full-model update direction, and teacher--student KL on an independent holdout set selects its step size; since an update changes the fitting objective, the next round starts from the accepted model. IF-Merge needs no gradient training and only a few hundred unlabeled samples per task, about 1--2\% of the training images on CLIP. It improves accuracy from every initialization tested and brings their predictions closer (Fig.~\ref{fig:teaser}).

On merging 8, 14, and 20 tasks with three CLIP backbones~\cite{radford2021clip} and 8 language understanding tasks with Flan-T5~\cite{chung2024flant5}, IF-Merge yields average gains over the WA, TA, and Iso-CTS baselines of 13.04\% on CLIP and 5.23 points on Flan-T5-base, with the best merging performance in all nine CLIP configurations. On 20-task ViT-B/32, function-space fitting outperforms activation-space fitting by 6.35\%, and re-estimation after each update outperforms keeping the initial statistics by 3.64\%. Endpoints reached from different initializations become closer in predictions while their weight differences remain in directions weakly constrained by the fitting objective; they are connected to one another, and to the MTL reference, by low-loss linear paths, and retain more of the pretrained model's capability on unseen tasks than joint training.
Our contributions are:
\begin{itemize}
\item \textbf{We unify model merging methods by the space in which the distance to the experts is measured, and introduce function-space fitting.} Weight-space and activation-space distances are special cases, with suboptimality gaps of a unified analytical form.
\item \textbf{We propose IF-Merge, which achieves SOTA performance.} Iteratively optimizing the above function-space fitting without gradient-based training, it performs best in all nine CLIP configurations and improves existing merged models at both Flan-T5 scales.
\item \textbf{We show that IF-Merge is insensitive to initialization and characterize its endpoint structure.} IF-Merge improves every initialization and reaches endpoints of similar accuracy; endpoint analysis links closer predictions, retained weight differences, and loss connectivity.
\end{itemize}

\vspace{-6pt}
\section{Related Work}
\vspace{-4pt}
IF-Merge can start from an existing merged model; common initializations are merges built from the expert weights by parameter averaging, task-vector combination, or adjustment of the spectral structure~\cite{wortsman2022soups,ilharco2023taskarithmetic,yadav2023ties,cheng2025wudi,gargiulo2025tsv,marczak2025isotropic}. We discuss how task data can further improve merging, through activation-space fitting and function-space signals, and then review work on endpoints and loss geometry as background for our analysis of endpoints from multiple initializations.

\noindent\textbf{Activation-space fitting.}
RegMean solves each layer in closed form by a layerwise regression weighted by the second moment of each expert's layer inputs~\cite{jin2023regmean}. Because merging changes the inputs of later layers, RegMean++ and CoM proceed in forward order with inputs produced by the merged prefix~\cite{nguyen2026regmeanpp,buzzega2025com}, FeatCal calibrates the weights of an existing merged model block by block on the current inputs~\cite{gu2026featcal}, and IterIS re-infers the layer inputs and solves again after each update~\cite{chen2025iteris}. With activation statistics alone, these methods cannot distinguish activation changes of equal magnitude that affect the predictions differently. IF-Merge adds output curvature, which measures the prediction loss an activation change causes.

\noindent\textbf{Function-space signals.}
Fisher Merging averages parameters weighted by the diagonal Fisher information at the experts~\cite{matena2022fisher}, and MaTS unifies such weighted fitting as a linear system and adds output curvature~\cite{tam2024mats}. Both fix their statistics at the experts, which cannot reflect the prediction loss a weight deviation actually causes at the merged model. AdaMerging, DAM, and SAMerging train on prediction entropy or teacher--student KL over unlabeled samples~\cite{yang2024adamerging,gauthier2024dam,dalili2025samerging}, and Output-Space Projection measures the effect of a single-layer update on the output through the downstream Jacobian~\cite{evans2026output}; they learn only merging coefficients, which restricts the solution to coefficient combinations of task vectors. IF-Merge estimates the curvature of the teacher--student KL at the merged model, uses it as the fitting metric to solve entire weight matrices, and re-estimates it after every update, without gradient training.

\noindent\textbf{Endpoints and loss geometry.}
Linear interpolation and mode connectivity are commonly used to probe the loss barrier between solutions~\cite{garipov2018connectivity,frankle2020lmc,neyshabur2020transfer,mirzadeh2021lmc,ainsworth2023rebasin}. In model merging, such analyses focus on the loss landscape between fine-tuned models or around a single merged model~\cite{wortsman2022soups,choi2024cart,lee2025saft}. To our knowledge, we are the first to systematically compare the endpoints that one merging method reaches from different initializations: their predictions become closer while their weight differences persist, and low-loss linear paths connect them to one another and to the joint-training solution (Sec.~\ref{sec:endpoint-analysis}).

\section{A Function-Space View of Model Merging}
\label{sec:analysis}
Sec.~\ref{sec:objective} derives a fitting objective for each weight matrix from the function-space objective, Sec.~\ref{sec:fitting} uses it to show that merging methods without output curvature keep a suboptimality gap, and Secs.~\ref{sec:trust} and~\ref{sec:state} derive the full-model update and the re-estimation that output curvature requires.

\subsection{Function-space objective and fitting objective}
\label{sec:objective}
Given $T$ task experts $\{\theta_t\}_{t=1}^{T}$, an initial merged model $\theta^{(0)}$, and disjoint unlabeled sets per task, $C_t$ for estimating statistics and $H_t$ for holdout, let $p_t$ and $q_{t,\theta}$ be the predictive distributions of the expert (teacher) and the merged model (student)~\cite{hinton2015distilling} on task $t$, and $\mathcal D_t$ the input distribution of task $t$. The function-space objective is the sum of teacher--student KL divergences over tasks:
\begin{equation}
\mathcal J(\theta)=\sum_{t=1}^{T}\mathbb E_{x\sim\mathcal D_t}\,
D_{\mathrm{KL}}\big(p_t(\cdot\mid x)\,\|\,q_{t,\theta}(\cdot\mid x)\big).
\label{eq:prediction-kl}
\end{equation}
A small $\mathcal J$ keeps the merged model's predicted probability of every class close to the expert's (App.~Lemma~\ref{lem:pinsker}). Eq.~\eqref{eq:prediction-kl} is defined in function space, whereas merging operates on weights. We therefore approximate it around the merged model by a weighted regression for each matrix, which can be solved directly.

Consider the $\ell$-th weight matrix $W_\ell\in\mathbb R^{d_{\mathrm{in}}\times d_{\mathrm{out}}}$ of the merged model $\theta$, with input $h_\ell$ and output $y_\ell=W_\ell^\top h_\ell$. The approximation takes three steps (App.~\ref{sec:app-local}). First, the logits are linearized in the weights around $\theta$~\cite{jacot2018ntk,ortizjimenez2023tangent}. Second, the KL is approximated as quadratic in the logit difference, with curvature given by the predictive Fisher information matrix $F(q_t)$ of the merged model's predictions $q_t=q_{t,\theta}$~\cite{martens2020natural}. Third, the curvature is made block-diagonal over weight matrices, and each matrix's block is factored into an input factor and an output factor (Kronecker factorization~\cite{martens2015kfac,tam2024mats}). This gives $\mathcal J(\theta)\approx\sum_\ell Q_\ell(W_\ell)$, with
\begin{equation}
\begin{aligned}
Q_\ell(X)&=\frac12\sum_{t=1}^{T}\Big\|A_{t,\ell}^{1/2}\,(X-W_{t,\ell})\,\Gamma_{t,\ell}^{1/2}\Big\|_F^2,\\
A_{t,\ell}&=\mathbb E_{C_t}\big[h_\ell h_\ell^\top\big],\quad
\Gamma_{t,\ell}=\mathbb E_{C_t}\big[J_{t,\ell}^\top F(q_t)J_{t,\ell}\big],
\end{aligned}
\label{eq:regression}
\end{equation}
where $W_{t,\ell}$ is expert $t$'s corresponding matrix and $J_{t,\ell}=\partial z_t/\partial y_\ell$ is the downstream Jacobian of $\theta$'s task-$t$ logits $z_t$. $Q_\ell$ measures the prediction loss caused by the weight deviation $X-W_{t,\ell}$ from each expert. The activation statistics $A_{t,\ell}$, the second moment of the layer inputs, convert a weight deviation into the activation change it induces on task samples (activation-space information). The output curvature $\Gamma_{t,\ell}$ carries the curvature $F(q_t)$ of the final predictions back to the layer output through $J_{t,\ell}$ and measures the prediction loss of that activation change (function-space information). We call $Q_\ell$, a weighted regression in $X$ with a closed-form solution, the fitting objective of $W_\ell$.

\subsection{Suboptimality gap of existing merging methods}
\label{sec:fitting}
Is output curvature necessary in Eq.~\eqref{eq:regression}, given that most existing methods fit the experts without it? To answer this, we evaluate all merging methods under one objective: any method's solution $X'$ for a matrix can be compared with the minimizer $X^\star$ under $Q_\ell$, and we call $Q_\ell(X')-Q_\ell(X^\star)$ its suboptimality gap. Fixing a matrix and a round, we omit the layer subscript.

Existing methods simplify Eq.~\eqref{eq:regression} in three ways: a different fitting metric, a restricted search space, or statistics from a different model state (Tab.~\ref{tab:unify}). Since $Q$ is quadratic, $X'$ has a positive suboptimality gap whenever the gradient $\nabla Q(X')=\sum_tA_t(X'-W_t)\Gamma_t$ is nonzero, and its norm bounds the gap from both sides, from which the gaps in Tab.~\ref{tab:unify} follow (App.~\ref{sec:app-mismatch}).

Activation-space fitting (RegMean, RegMean++, ReForge; metric $I\otimes A_t$ in Tab.~\ref{tab:unify}) is Eq.~\eqref{eq:regression} with $\Gamma_t=I$: it coordinates the experts by activation-change magnitude alone and yields the activation-space solution $X_A$. Changes of equal magnitude, however, can cause different prediction losses downstream, so $X_A$ generally differs from $X^\star$. Proposition~\ref{cor:input} gives $\nabla Q(X_A)$ in closed form.
\begin{proposition}[Suboptimality of activation-space fitting][sec:app-input]
\label{cor:input}
Let the activation-space solution $X_A$ satisfy $\sum_tA_t(X_A-W_t)=0$, and let $Z_t=A_t(X_A-W_t)$ be the fitting residual of task $t$. Then $\sum_tZ_t=0$, so with $\bar\Gamma$ the average of $\Gamma_t$ over tasks, $\nabla Q(X_A)$ satisfies
\begin{equation}
\begin{aligned}
\nabla Q(X_A)&=\sum_{t}Z_t\,(\Gamma_t-\bar\Gamma),\\
\|\nabla Q(X_A)\|_F&\leq\sum_t\|Z_t\|_F\,\|\Gamma_t-\bar\Gamma\|_2 .
\end{aligned}
\label{eq:hetero-conflict}
\end{equation}
\end{proposition}
\noindent Here $\sum_tZ_t=0$ means the residuals $Z_t$ balance under the activation-space metric; conflicts between expert mappings on shared input directions leave residuals, which all vanish if and only if some matrix reproduces every expert mapping (App.~Prop.~\ref{prop:app-conflict}). Reweighting the residuals by task, $\Gamma_t$ changes this balance: Eq.~\eqref{eq:hetero-conflict} writes $\nabla Q(X_A)$ as a sum of products of the residuals $Z_t$ and the cross-task differences $\Gamma_t-\bar\Gamma$, and $X_A$ has a positive suboptimality gap whenever it is nonzero. Thus, even after the activation-space regression is solved exactly, function-space information still indicates how to reconcile the experts further.

\begin{figure}[t]
\centering
\includegraphics[width=\columnwidth]{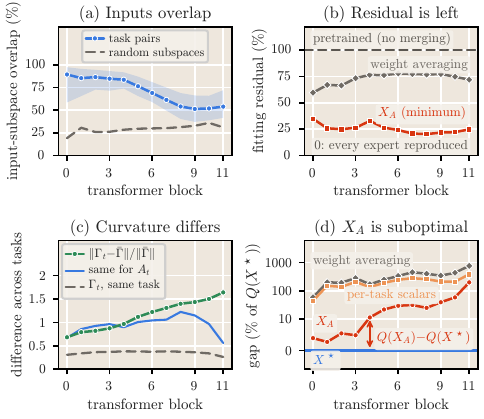}
\caption{Why fitting without function-space feedback is suboptimal (CLIP ViT-B/32, 8 tasks, TA initialization; one value per block). (a) Input-subspace overlap between task pairs (line: mean; band: range over pairs) and between random subspaces of the same dimensions. (b) Fitting residual: the part of the experts' layer outputs that a matrix fails to reproduce, as a percentage of that of the pretrained weights (dashed, 100\%; 0 reproduces every expert). $X_A$ attains the minimum, $\sum_t\langle X_A-W_t,Z_t\rangle$, yet keeps 20--35\%. (c) Cross-task difference of $\Gamma_t$ (green); gray dashed: its difference between two sample sets of the same task; blue: cross-task difference of $A_t$. (d) Suboptimality gap as a percentage of $Q(X^\star)$ (zero for the minimizer $X^\star$); the gap of $X_A$ grows with depth, as the difference in (c) does.}
\label{fig:a1}
\end{figure}

In Fig.~\ref{fig:a1}(a), input-subspace overlap exceeds the random reference, and the fitting residual of $X_A$, the smallest any matrix can reach, stays above 20\% of its value at the pretrained weights in every block (Fig.~\ref{fig:a1}(b)), indicating that expert requirements on shared features are not met simultaneously. The cross-task difference $\Gamma_t-\bar\Gamma$ grows with depth and far exceeds its variation between sample sets of the same task (Fig.~\ref{fig:a1}(c)), so the prediction losses of these residuals no longer balance. Accordingly, the suboptimality gap decreases from weight averaging to scalar combinations to matrix solving in activation space, yet the exact $X_A$ still has a noticeable one in deeper layers (Fig.~\ref{fig:a1}(d)). Retaining more of this difference increases the reduction in $\mathcal J$ estimated on $H_t$, and on 20 tasks from TA, adding output curvature raises accuracy by 6.35\% (App.~Fig.~\ref{fig:app-overlap}, Tab.~\ref{tab:clip-components}), linking this result to actual prediction gains; output curvature is thus necessary in the fitting objective.

\subsection{Output curvature requires a full-model update}
\label{sec:trust}
With output curvature, however, the matrices can no longer be merged one at a time. $A_{t,\ell}$ depends only on the network before the $\ell$-th matrix, so merging based on them alone can proceed sequentially along the merged prefix~\cite{nguyen2026regmeanpp,buzzega2025com}. $\Gamma_{t,\ell}$ depends on the entire network after that matrix and on the current predictions $q_t$: in any one-at-a-time order, later updates change the statistics of already merged matrices. Moreover, as Eq.~\eqref{eq:regression} expands at a single $\theta$, $\sum_\ell Q_\ell$ approximates Eq.~\eqref{eq:prediction-kl} only if all statistics come from the same merged model, so we measure and fix them all at the same $\theta$. The $Q_\ell$ then uncouple, and their minimizers $X_\ell$, solved in parallel, combine into a full-model update direction: $W_\ell\leftarrow W_\ell+\omega(X_\ell-W_\ell)$ with step size $\omega\in[0,1]$. Measuring, solving, and updating form one round.

\begin{table}[t]
\centering
\caption{Merging methods under Eq.~\eqref{eq:regression}: metric (output $\otimes$ input factor), search space, and reference state (where and how often statistics are estimated). Geometry: solution built from the weight structure; anchor: prior from the initialization. Fisher Merging uses the diagonal of the listed metric; $G_t$ approximates $\Gamma_t$ (Sec.~\ref{sec:statistics}). AdaM./SAM.: AdaMerging/SAMerging. Tangent TA/TAK:~\cite{ortizjimenez2023tangent,porrello2026tak}.}
\label{tab:unify}
\scriptsize
\setlength{\tabcolsep}{1pt}
\begin{tabular*}{\columnwidth}{@{\extracolsep{\fill}}lllll@{}}
\toprule
Method & Metric/basis & Search/form & Ref.\ state & Gap in \\
\midrule
WA & $I\otimes I$ & averaging & -- & Prop.~\ref{prop:mismatch} \\
TA & -- & coefficients & -- & Prop.~\ref{prop:app-scalar} \\
Tangent TA/TAK & train.\ disent. & coefficients & -- & Prop.~\ref{prop:app-tangent} \\
Iso-CTS, WUDI & geometry & fixed rule & -- & Prop.~\ref{prop:app-geometry} \\
RegMean & $I\otimes A_t$ & matrix & expert, once & Prop.~\ref{cor:input}, \ref{cor:stale} \\
RegMean++ & $I\otimes A_t$ & matrix & prefix, once & Prop.~\ref{cor:input} \\
ReForge & $I\otimes A_t$+anchor & matrix & expert, once & Prop.~\ref{cor:input}, \ref{cor:stale} \\
Fisher, MaTS & $\Gamma_t\otimes A_t$ & matrix & expert, once & Prop.~\ref{cor:stale} \\
AdaM., SAM. & pred.\ objective & scalar & merged & Prop.~\ref{prop:app-scalar} \\
\midrule
IF-Merge & $G_t\otimes A_t$ & matrix & merged, per round & -- \\
\bottomrule
\end{tabular*}
\end{table}

Parallel solving has a cost, as each $X_\ell$ assumes all other matrices fixed, whereas the full-model update changes them all at once, so a larger $\omega$ moves the updated network further from the solving statistics. With finite samples, the minimizer also fits $C_t$ itself (App.~\ref{sec:app-trust}). Since Eq.~\eqref{eq:prediction-kl} can be estimated on the independent $H_t$, we select $\omega$ by this estimate, the holdout KL $\mathcal L_H$, with $\omega=0$ rejecting the update.

Empirically, at $\omega=1$ the ratio of the actual reduction in $\mathcal L_H$ to the reduction predicted by $\sum_\ell Q_\ell$ falls in the second round to about a quarter of the first-round ratio at $\omega=1/8$, after which the best $\omega$ shifts to small or zero steps (App.~Fig.~\ref{fig:a2}(a), Tab.~\ref{tab:app-trust}); selecting $\omega$ by $\mathcal L_H$ improves both accuracy and KL over always taking $\omega=1$ (Sec.~\ref{sec:mechanism}).

\subsection{Re-estimation after each update}
\label{sec:state}
Eq.~\eqref{eq:regression} locally approximates $\mathcal J$ at the model state supplying $A_t$ and $\Gamma_t$; an accepted update moves the merged model away from that state, changing the prediction loss of the same weight deviation. The next round must therefore estimate $A_t$ and $\Gamma_t$ again at the new merged model, which we call re-estimation; $Q_\ell$ keeps its form but takes the new statistics. As a result, even the exact minimizer of the old $Q_\ell$ generally does not minimize the new one (Prop.~\ref{cor:stale}).
\begin{proposition}[Suboptimality under stale statistics][sec:app-point]
\label{cor:stale}
Let $X'$ be the minimizer under the statistics $A'_t$ and $\Gamma'_t$ of another model state, i.e., $\sum_tA'_t(X'-W_t)\Gamma'_t=0$, and let $E_t=X'-W_t$. Then, for the current $Q$,
\begin{equation}
\nabla Q(X')=\sum_t\Big[(A_t-A'_t)E_t\Gamma_t+A'_tE_t(\Gamma_t-\Gamma'_t)\Big].
\label{eq:stale}
\end{equation}
\end{proposition}
\noindent Changes in $A_t$ and $\Gamma_t$ act through $E_t$; Eq.~\eqref{eq:stale} covers expert~\cite{jin2023regmean,matena2022fisher,tam2024mats} and pre-update statistics.

Once the statistics are stale, solving the old $Q_\ell$ more accurately does not help; only re-estimation brings $Q_\ell$ back to the updated model, which is why IF-Merge (Sec.~\ref{sec:method}) re-estimates and reselects $\omega$ by $\mathcal L_H$ after every full-model update. On 20 tasks from the TA initialization, re-estimating both statistics (joint re-estimation) improves accuracy over fixed statistics by 3.64\% (App.~Tab.~\ref{tab:reestimation-strategies}). After the first update, current statistics reduce $\mathcal L_H$ at the same model about twice as much as reused old statistics (App.~Fig.~\ref{fig:a2}(b)).

\section{IF-Merge}
\label{sec:method}
Each IF-Merge round estimates $A_t$ and $\Gamma_t$ at the merged model, minimizes each $Q_\ell$ independently, selects the step size $\omega$ by $\mathcal L_H$, and re-estimates after each accepted update. Alg.~\ref{alg:ifmerge} summarizes the procedure (see also App.~Fig.~\ref{fig:method}).

\subsection{Estimating the two-sided statistics}
\label{sec:statistics}
At round $r$, we estimate $A^{(r)}_{t,\ell}$ (Eq.~\eqref{eq:regression}) from the layer inputs of the merged model $\theta^{(r)}$. Computing $\Gamma_t$ directly needs a backward pass per class, so we approximate it from function-space feedback by $G_t$, the second moment of normalized teacher--student KL gradients with respect to the layer output. With per-sample chi-square divergence $d_t=\sum_c(p_{t,c}-q_{t,c})^2/q_{t,c}$ and $\varepsilon=10^{-8}$,
\begin{equation}
\begin{aligned}
g_{t,\ell}&=J_{t,\ell}^{\top}(q_t-p_t),\qquad
u_{t,\ell}=-\frac{g_{t,\ell}}{\sqrt{d_t+\varepsilon}},\\
G^{(r)}_{t,\ell}&=\mathbb E_{C_t}\big[u_{t,\ell}u_{t,\ell}^\top\big].
\end{aligned}
\label{eq:output-moment}
\end{equation}
Before the scale normalization and shrinkage below, $0\preceq G_t\preceq\Gamma_t$ (App.~\ref{sec:app-G}): $G_t$ never exceeds the full output curvature, and one KL backward pass yields it for all layers, tied to the teacher--student disagreement and free of label-sampling noise. $Q_\ell$ built with $G_t$ stays positive semidefinite, so the analysis of Sec.~\ref{sec:analysis} applies.

$G_t$ weights the weight deviation by its task-specific effect on the prediction loss, propagated through the downstream network. Controls replacing $G_t$ with the second moment of the output activations or permuting $G_t$ across tasks support this task correspondence (App.~Fig.~\ref{fig:app-forward}, Tab.~\ref{tab:g-task-interventions}).

We normalize $A_t$ and $G_t$ by mean diagonal entries (scale normalization) and apply Ledoit--Wolf shrinkage~\cite{ledoit2004} to $G_t$ for finite-sample stability.

\begingroup
\setlength{\intextsep}{0pt}

\begingroup
\definecolor{IFMainWeight}{HTML}{EFF2F6}
\definecolor{IFMainActivation}{HTML}{F5F1E9}
\definecolor{IFMainFunction}{HTML}{EAF2F8}
\definecolor{IFMainOurs}{HTML}{C5DAEC}
\renewcommand{\IFScoreWithSD}[2]{{\IFTableNumbers#1\kern.4pt{\fontsize{6.5pt}{7.5pt}\selectfont\textpm#2}}}
\begin{table*}[t]
\centering
\caption{CLIP merging performance across backbones and task sets, reported as Acc. (\%). V/U denote labeled selection/unlabeled calibration. MTL denotes labeled joint training. Arrows indicate initialization selection followed by IF-Merge calibration. Gray-blue, warm gray, and light blue denote weight space, activation space, and function space. Darker blue highlights IF-Merge.}
\label{tab:clip-main}
\fontsize{7.5pt}{8.75pt}\selectfont
\setlength{\tabcolsep}{2pt}
\renewcommand{\arraystretch}{0.75}
\begin{NiceTabularX}{\textwidth}{lc*{9}{>{\IFTableNumbers\hspace*{4pt}}X[l]}}
\CodeBefore
  \rowcolor{IFMainWeight}{6-12}
  \rowcolor{IFMainActivation}{13-14}
  \rowcolor{IFMainFunction}{15-17}
  \rowcolor{IFMainOurs}{18-20}
\Body
\toprule
 & & \multicolumn{3}{c}{ViT-B/32} & \multicolumn{3}{c}{ViT-B/16} & \multicolumn{3}{c}{ViT-L/14}\\
\cmidrule(lr){3-5}\cmidrule(lr){6-8}\cmidrule(lr){9-11}
Method & Data & 8-task & 14-task & 20-task & 8-task & 14-task & 20-task & 8-task & 14-task & 20-task\\
\midrule
Individual FT & -- & 90.59 & 89.60 & 90.39 & 92.71 & 91.65 & 92.31 & 94.10 & 93.32 & 93.96\\
Zero-shot & -- & 48.11 & 57.13 & 55.97 & 55.32 & 61.25 & 59.61 & 64.92 & 68.32 & 65.23\\
MTL & Ref. & 88.53 & 88.28 & 88.35 & 91.94 & 90.40 & 90.58 & 92.29 & 92.59 & 93.13\\
\midrule
WA & None & 65.49 & 64.22 & 60.80 & 71.81 & 69.30 & 65.19 & 79.04 & 76.55 & 71.41\\
TA & V & 69.98 & 65.07 & 60.81 & 75.63 & 70.37 & 65.46 & 83.95 & 79.09 & 73.78\\
TIES & V & 72.40 & 66.81 & 63.02 & 77.60 & 72.37 & 68.05 & 86.31 & 80.93 & 76.35\\
TSV-M & V & 83.72 & 79.25 & 76.57 & 87.15 & 83.73 & 80.16 & 91.30 & 88.18 & 87.15\\
WUDI & V & 84.66 & 77.79 & 69.03 & 87.51 & 82.07 & 73.92 & 92.29 & 88.90 & 84.75\\
Iso-C & V & 83.82 & 79.00 & 74.63 & 88.49 & 83.30 & 78.85 & 92.44 & 88.14 & 86.67\\
Iso-CTS & V & 83.40 & 80.14 & 77.28 & 89.04 & 84.92 & 81.53 & \second{92.92} & 89.61 & 89.24\\
\midrule
RegMean & U+V & 83.59 & 78.65 & 75.33 & 86.29 & 81.90 & 78.57 & 89.92 & 86.49 & 84.65\\
RegMean++ & U+V & 85.11 & 80.37 & 77.50 & 87.41 & 83.05 & 79.57 & 90.75 & 87.26 & 85.65\\
\midrule
Fisher Merging & U & 68.29 & 66.76 & 62.88 & 75.89 & 72.08 & 67.37 & 77.56 & 66.26 & 64.64\\
MaTS & U+V & 82.67 & 78.69 & 75.47 & 86.01 & 81.61 & 78.41 & 90.44 & 86.94 & 85.34\\
AdaMerging & U & 80.05 & 74.02 & 68.10 & 83.40 & 77.62 & 72.94 & 89.46 & 86.27 & 82.18\\
\midrule
\textbf{IF-Merge} (WA) & U
  & \IFScoreWithSD{\second{87.00}}{0.04} & \IFScoreWithSD{\second{84.46}}{0.09} & \IFScoreWithSD{84.51}{0.08}
  & \IFScoreWithSD{\second{89.38}}{0.13} & \IFScoreWithSD{\second{86.97}}{0.00} & \IFScoreWithSD{86.40}{0.10}
  & \IFScoreWithSD{92.04}{0.03} & \IFScoreWithSD{\second{90.13}}{0.02} & \IFScoreWithSD{\second{90.02}}{0.02}\\
\textbf{IF-Merge} (TA) & V$\to$U
  & \IFScoreWithSD{86.96}{0.01} & \IFScoreWithSD{84.44}{0.07} & \IFScoreWithSD{\second{84.53}}{0.11}
  & \IFScoreWithSD{\second{89.38}}{0.10} & \IFScoreWithSD{86.96}{0.11} & \IFScoreWithSD{\second{86.45}}{0.06}
  & \IFScoreWithSD{92.06}{0.03} & \IFScoreWithSD{90.08}{0.04} & \IFScoreWithSD{\second{90.02}}{0.10}\\
\textbf{IF-Merge} (Iso-CTS) & V$\to$U
  & \IFScoreWithSD{\best{88.81}}{0.08} & \IFScoreWithSD{\best{86.02}}{0.09} & \IFScoreWithSD{\best{85.62}}{0.09}
  & \IFScoreWithSD{\best{91.40}}{0.06} & \IFScoreWithSD{\best{88.75}}{0.14} & \IFScoreWithSD{\best{88.29}}{0.07}
  & \IFScoreWithSD{\best{93.75}}{0.02} & \IFScoreWithSD{\best{91.87}}{0.03} & \IFScoreWithSD{\best{91.92}}{0.06}\\
\bottomrule
\end{NiceTabularX}
\end{table*}
\endgroup

\begin{algorithm}[t]
\caption{IF-Merge}
\label{alg:ifmerge}
\footnotesize
\algrenewcommand\algorithmicrequire{\textbf{Input:}}\algrenewcommand\algorithmicensure{\textbf{Output:}}
\begin{algorithmic}[1]
\Require experts $\{\theta_t\}_{t=1}^{T}$; initial merged model $\theta$; for each task $t$, unlabeled sets $C_t$ (statistics) and $H_t$ (holdout); step sizes $\Omega\ni0$; number of rounds $R$
\Ensure merged model $\theta$
\For{$r=1,\ldots,R$}
  \State Estimate at $\theta$, on $C_t$, for each task $t$ and matrix $\ell$:
  \Statex \quad\ $A_{t,\ell}$: second moment of the inputs of $W_\ell$;
  \Statex \quad\ $G_{t,\ell}$: second moment of the normalized teacher--student KL gradients at the output of $W_\ell$ (Eq.~\eqref{eq:output-moment}).
  \State Solve all matrices in parallel (Eq.~\eqref{eq:regression}):
  \Statex \quad\ $X_\ell\gets\arg\min_X\sum_t\big\|A_{t,\ell}^{1/2}(X-W_{t,\ell})\,G_{t,\ell}^{1/2}\big\|_F^2$.
  \State Let $\theta_\omega$ be $\theta$ with $W_\ell\gets W_\ell+\omega(X_\ell-W_\ell)$ for all $\ell$;
  \Statex \quad\ select $\omega^\star\gets\arg\min_{\omega\in\Omega}\mathcal L_H(\theta_\omega)$, the holdout KL.
  \State \textbf{if} $\omega^\star=0$ \textbf{then break} \Comment{no step lowers $\mathcal L_H$}
  \State $\theta\gets\theta_{\omega^\star}$ \Comment{full-model update}
\EndFor
\State \Return $\theta$
\end{algorithmic}
\end{algorithm}
\endgroup

\subsection{Iterative full-model updates}
\label{sec:dependency}
\label{sec:selection}
Fixing the metric of round $r$, we instantiate Eq.~\eqref{eq:regression} with $\widetilde A$ and $\widetilde G$; each minimizer satisfies the normal equations
\begin{equation}
\sum_t\widetilde A_{t,\ell}^{(r)}\,X\,\widetilde G_{t,\ell}^{(r)}
=\sum_t\widetilde A_{t,\ell}^{(r)}\,W_{t,\ell}\,\widetilde G_{t,\ell}^{(r)},
\label{eq:normal}
\end{equation}
where tildes denote the scale normalization and shrinkage above. Diagonally preconditioned conjugate gradient (PCG), warm-started from the current weights for at most 100 iterations, gives the solution $X_\ell^{(r)}$ (App.~\ref{sec:appendix-pcg}).

The solutions give the full-model update direction (Sec.~\ref{sec:trust}); $\mathcal L_H$ sets the step size $\omega$:
\begin{equation}
\begin{aligned}
\mathcal L_H(\theta)&=\tfrac1T\textstyle\sum_t\mathbb E_{H_t}D_{\mathrm{KL}}(p_t\|q_{t,\theta}),\\
W_\ell^{(r+1)}&=W_\ell^{(r)}+\omega_\ell^{(r)}\big(X_\ell^{(r)}-W_\ell^{(r)}\big),
\end{aligned}
\label{eq:interpolation}
\end{equation}

The step size is chosen from $\Omega=\{0,\tfrac18,\tfrac14,\tfrac12,1\}$: writing $\theta_\omega^{(r)}$ for the model that takes step $\omega$ in every target weight matrix, we select the $\omega$ that minimizes $\mathcal L_H(\theta_\omega^{(r)})$. For CLIP, we then reselect $\omega$ in $\Omega$ per Transformer block in turn, others fixed, breaking ties toward the smaller value. Iteration stops once all selected $\omega$ are zero.

After acceptance, we re-estimate $A$ and $G$ at $\theta^{(r+1)}$ and solve again (Sec.~\ref{sec:state}). With at most $R=4$ rounds, iteration stops early once the relative update norm $\delta_r<\tau$ ($\tau=10^{-8}$, App.~Eq.~\eqref{eq:relative-update}).

\begingroup
\definecolor{IFMainWeight}{HTML}{EFF2F6}
\definecolor{IFMainActivation}{HTML}{F5F1E9}
\definecolor{IFMainFunction}{HTML}{EAF2F8}
\definecolor{IFMainOurs}{HTML}{C5DAEC}
\renewcommand{\IFScoreWithSD}[2]{{\IFTableNumbers#1\kern.4pt\scalebox{0.75}{\textpm#2}}}
\raggedbottom
\setlength{\textfloatsep}{6pt plus 2pt minus 1pt}
\setlength{\floatsep}{6pt plus 2pt minus 1pt}
\setlength{\intextsep}{6pt plus 2pt minus 1pt}
\section{Experiments}
\label{sec:experiments}
We evaluate expert capability recovery across architectures and initializations (Sec.~\ref{sec:performance}), ablate two-sided fitting and re-estimation (Sec.~\ref{sec:mechanism}), and examine the structure retained as endpoint predictions converge (Sec.~\ref{sec:endpoint-analysis}).

\subsection{Experimental setup}
\label{sec:setup}
\textbf{Models and metrics.}
Vision tasks use CLIP~\cite{radford2021clip} with ViT-B/32, ViT-B/16, and ViT-L/14 backbones, evaluated by test accuracy on 8, 14, and 20 tasks. Text tasks use Flan-T5-base and Flan-T5-large, evaluated on the validation sets of 8 language-understanding tasks using Spearman correlation for STS-B and generated-answer accuracy for the others. Scores are averaged over tasks within each setting.

\noindent \textbf{Calibration data and optimization.}
IF-Merge uses 256 unlabeled samples per task in each of $C_t$ and $H_t$ to estimate statistics and select updates, respectively. We also report diagnostic KL on an independent diagnostic set that does not participate in update selection. Architecture-specific settings and diagnostic splits are given in App.~\ref{sec:appendix-architectures}.

\noindent \textbf{Paired comparisons.}
Teacher--student KL distillation (KD) and IF-Merge share the initialization, $C_t$, and $H_t$. The per-task image budget in Tab.~\ref{tab:clip-budget} is $|C_t|+|H_t|$. KD selects its learning rate and training steps by $\mathcal L_H$; IF-Merge uses the same criterion for step sizes and rounds. To account for sampling variability, we run multi-seed experiments with seeds 0--2 and report means $\pm$ sample standard deviations (SD). Accuracy gains are absolute, not relative, differences.

\subsection{Main results}
\label{sec:performance}

\textbf{Vision-model merging.}
IF-Merge improves WA, TA, and Iso-CTS across all three CLIP backbones and the 8-, 14-, and 20-task sets (Tab.~\ref{tab:clip-main}). Even the simplest initialization, weight averaging (WA), surpasses every initial merging baseline after IF-Merge in eight of the nine settings. Iso-CTS reaches the best merging performance in all nine, gaining 4.26\% on average. The mean WA--Iso-CTS gap narrows from 16.03\% to 1.72\%. IF-Merge thus recovers substantial expert capability lost through simple parameter combinations and raises strong merging initializations beyond all compared merging baselines.

\begin{table}[!htbp]
\centering
\caption{Method comparison from the same initialization on CLIP ViT-B/32. Each cell gives IF-Merge / ReForge Acc. (\%).}
\label{tab:clip-refinement}
\scriptsize
\setlength{\tabcolsep}{1.25pt}
\renewcommand{\arraystretch}{1.08}
\settowidth{\IFPairedScoreWidth}{{\IFTableNumbers\IFScoreWithSD{\best{00.00}}{0.00}}}
\begin{tabular*}{\columnwidth}{@{\extracolsep{\fill}}lccc@{}}
\toprule
Init. & 8-task & 14-task & 20-task\\
\midrule
WA & \IFPair{\IFScoreWithSD{\best{87.00}}{0.04}}{\IFScoreWithSD{84.60}{0.12}} & \IFPair{\IFScoreWithSD{\best{84.46}}{0.09}}{\IFScoreWithSD{80.14}{0.12}} & \IFPair{\IFScoreWithSD{\best{84.51}}{0.08}}{\IFScoreWithSD{77.93}{0.13}}\\
TA & \IFPair{\IFScoreWithSD{\best{86.96}}{0.01}}{\IFScoreWithSD{85.83}{0.23}} & \IFPair{\IFScoreWithSD{\best{84.44}}{0.07}}{\IFScoreWithSD{82.75}{0.41}} & \IFPair{\IFScoreWithSD{\best{84.53}}{0.11}}{\IFScoreWithSD{80.67}{0.18}}\\
TIES & \IFPair{\IFScoreWithSD{\best{87.02}}{0.13}}{\IFScoreWithSD{85.92}{0.43}} & \IFPair{\IFScoreWithSD{\best{84.51}}{0.08}}{\IFScoreWithSD{82.81}{0.24}} & \IFPair{\IFScoreWithSD{\best{84.44}}{0.10}}{\IFScoreWithSD{80.78}{0.07}}\\
TSV-M & \IFPair{\IFScoreWithSD{\best{87.83}}{0.15}}{\IFScoreWithSD{87.40}{0.06}} & \IFPair{\IFScoreWithSD{\best{85.07}}{0.03}}{\IFScoreWithSD{84.11}{0.05}} & \IFPair{\IFScoreWithSD{\best{84.67}}{0.23}}{\IFScoreWithSD{83.08}{0.07}}\\
WUDI & \IFPair{\IFScoreWithSD{87.97}{0.14}}{\IFScoreWithSD{\best{88.01}}{0.17}} & \IFPair{\IFScoreWithSD{\best{85.05}}{0.06}}{\IFScoreWithSD{84.76}{0.27}} & \IFPair{\IFScoreWithSD{\best{84.65}}{0.23}}{\IFScoreWithSD{83.26}{0.08}}\\
Iso-CTS & \IFPair{\IFScoreWithSD{\best{88.81}}{0.08}}{\IFScoreWithSD{87.58}{0.12}} & \IFPair{\IFScoreWithSD{\best{86.02}}{0.09}}{\IFScoreWithSD{84.29}{0.22}} & \IFPair{\IFScoreWithSD{\best{85.62}}{0.09}}{\IFScoreWithSD{82.79}{0.49}}\\
\bottomrule
\end{tabular*}
\end{table}

\noindent \textbf{Method comparisons from matched initializations.}
To compare post-merging optimization from the same initialization, we use the strongest baseline, ReForge~\cite{li2026reforge}. IF-Merge achieves higher accuracy in 17 of the 18 comparisons across 8, 14, and 20 tasks on ViT-B/32, with a mean advantage of 3.32\% on 20 tasks (Tab.~\ref{tab:clip-refinement}). This advantage spans simple parameter combinations, spectral merging, and subspace merging, showing leading post-merging optimization from the same merged models. Results for LiNeS, SVC, and other backbones are in App. Tab.~\ref{tab:clip-refinement-full}.

\begin{table}[!htbp]
\centering
\caption{KD from the same initialization and data on 8 CLIP tasks. Each cell gives IF-Merge / KD Acc. (\%). Columns give the total images per task.}
\label{tab:clip-budget}
\scriptsize
\setlength{\tabcolsep}{0.6pt}
\renewcommand{\arraystretch}{1.08}
\settowidth{\IFPairedScoreWidth}{{\IFTableNumbers\IFScoreWithSD{\best{00.00}}{0.00}}}
\begin{tabular*}{\columnwidth}{@{\extracolsep{\fill}}*{2}{>{\IFTableNumbers}l}*{3}{>{\IFTableNumbers}r@{\kern.65pt{\IFTableNumbers\textcolor{black!55}{/}}\kern.65pt}>{\IFTableNumbers}l}@{}}
\toprule
\multicolumn{1}{@{}l}{\IFTableNumbers Backbone} & Init. & \multicolumn{2}{c}{\IFTableNumbers 128} & \multicolumn{2}{c}{\IFTableNumbers 512} & \multicolumn{2}{c}{\IFTableNumbers 2,048}\\
\midrule
\textbf{B/32} & WA & \IFScoreWithSD{\best{85.05}}{0.15} & \IFScoreWithSD{75.49}{0.48} & \IFScoreWithSD{\best{87.00}}{0.04} & \IFScoreWithSD{80.27}{0.07} & \IFScoreWithSD{\best{88.14}}{0.09} & \IFScoreWithSD{86.14}{0.21}\\
 & Iso-CTS & \IFScoreWithSD{\best{88.17}}{0.10} & \IFScoreWithSD{87.20}{0.18} & \IFScoreWithSD{\best{88.81}}{0.08} & \IFScoreWithSD{88.47}{0.09} & \IFScoreWithSD{89.23}{0.07} & \IFScoreWithSD{\best{89.57}}{0.09}\\
\arrayrulecolor{black!40}\specialrule{0.35pt}{0.85pt}{0.80pt}\arrayrulecolor{black}
\textbf{B/16} & WA & \IFScoreWithSD{\best{87.56}}{0.13} & \IFScoreWithSD{78.87}{0.07} & \IFScoreWithSD{\best{89.38}}{0.13} & \IFScoreWithSD{83.31}{0.10} & \IFScoreWithSD{\best{90.56}}{0.12} & \IFScoreWithSD{88.00}{0.00}\\
 & Iso-CTS & \IFScoreWithSD{\best{91.05}}{0.08} & \IFScoreWithSD{90.41}{0.09} & \IFScoreWithSD{\best{91.40}}{0.06} & \IFScoreWithSD{91.14}{0.10} & \IFScoreWithSD{91.56}{0.16} & \IFScoreWithSD{\best{91.95}}{0.01}\\
\bottomrule
\end{tabular*}
\end{table}

\noindent \textbf{Matched-data KD comparisons.}
We compare sample efficiency with gradient-based KD under the same initialization and data budget. From WA, IF-Merge outperforms KD at all three sample budgets on both backbones in every seed, with its advantage decreasing as the budget grows. From Iso-CTS, both methods retain similarly high accuracy, with IF-Merge leading at smaller budgets and KD slightly ahead at the largest budget (Tab.~\ref{tab:clip-budget}). Higher accuracy and lower $\mathcal L_H$ from WA, TA, and RegMean show improvements in both task capability and alignment with expert predictions (App. Tab.~\ref{tab:clip-distillation}). Fixed expert weights provide a persistent knowledge reference, while a small sample set determines the fitting metric at the current merged model. IF-Merge's advantage is most pronounced when data are scarce and the initialization has a large capability gap.

\begin{table}[!htbp]
\centering
\caption{Average validation scores on 8 language-understanding tasks with Flan-T5. IF-Merge initializations are in parentheses.}
\label{tab:t5-large}
\fontsize{8pt}{9.5pt}\selectfont
\begin{NiceTabularX}{\columnwidth}{X[l]*{2}{>{\IFTableNumbers}r}}
\CodeBefore
  \rowcolor{IFMainOurs}{10-12}
\Body
\toprule
Method & Flan-T5-base & Flan-T5-large\\
\midrule
WA & 78.88 & 86.53\\
TA & 78.89 & 87.30\\
TIES & 80.01 & 86.16\\
Iso-C & 79.64 & 82.42\\
Iso-CTS & 81.03 & 84.13\\
TSV-M & \IFScoreWithSD{83.54}{0.02} & \IFScoreWithSD{87.98}{0.13}\\
RegMean & \IFScoreWithSD{83.82}{0.04} & \IFScoreWithSD{88.22}{0.05}\\
AdaMerging & \IFScoreWithSD{79.66}{0.09} & \IFScoreWithSD{86.11}{0.10}\\
\midrule
\textbf{IF-Merge} (WA) & \IFScoreWithSD{\best{84.86}}{0.03} & \IFScoreWithSD{\second{89.03}}{0.01}\\
\textbf{IF-Merge} (TA) & \IFScoreWithSD{\second{84.84}}{0.05} & \IFScoreWithSD{\best{89.05}}{0.06}\\

\textbf{IF-Merge} (Iso-CTS) & \IFScoreWithSD{84.79}{0.08} & \IFScoreWithSD{\second{89.03}}{0.01}\\
\bottomrule
\end{NiceTabularX}
\end{table}

\noindent \textbf{Text-model merging.}
Relative to the WA, TA, and Iso-CTS baselines in Tab.~\ref{tab:t5-large}, IF-Merge improves Flan-T5-base and Flan-T5-large by 5.23 and 3.05 points on average. The three endpoint means span 0.07 points on base and 0.02 on large. At both sizes, all three endpoints outperform the listed merging baselines, showing that IF-Merge recovers expert capabilities and is insensitive to initialization. Task-level base scores and seed-level large averages are in App. Tabs.~\ref{tab:t5-calibration-seeds} and~\ref{tab:t5-new-seeds}, respectively.

\subsection{Ablation and sensitivity analysis}
\label{sec:mechanism}

\begin{table}[!htbp]
\centering
\caption{Two-sided fitting ablation on CLIP ViT-B/32 (Acc., \%). $I$ denotes the identity matrix.}
\label{tab:clip-components}
\scriptsize
\setlength{\tabcolsep}{3pt}
\renewcommand{\arraystretch}{1.06}
\begin{tabularx}{\columnwidth}{@{}ll*{4}{>{\IFTableNumbers\raggedleft\arraybackslash}X}@{}}
\toprule
\multicolumn{1}{@{}l}{Tasks} & Init. & $(I,I)$ & $(A,I)$ & $(I,G)$ & $(A,G)$\\
\midrule
\textbf{8} & WA & \IFScoreWithSD{65.50}{0.00} & \IFScoreWithSD{\second{85.45}}{0.11} & \IFScoreWithSD{82.46}{0.32} & \IFScoreWithSD{\best{87.00}}{0.04}\\
 & TA & \IFScoreWithSD{73.04}{0.07} & \IFScoreWithSD{\second{85.48}}{0.09} & \IFScoreWithSD{82.47}{0.22} & \IFScoreWithSD{\best{86.96}}{0.01}\\
 & Iso-CTS & \IFScoreWithSD{85.19}{0.06} & \IFScoreWithSD{\second{88.13}}{0.14} & \IFScoreWithSD{87.27}{0.07} & \IFScoreWithSD{\best{88.81}}{0.08}\\
 & Iso-C & \IFScoreWithSD{84.32}{0.01} & \IFScoreWithSD{\second{87.47}}{0.07} & \IFScoreWithSD{86.48}{0.06} & \IFScoreWithSD{\best{88.29}}{0.13}\\
\arrayrulecolor{black!40}\specialrule{0.35pt}{0.85pt}{0.80pt}\arrayrulecolor{black}
\textbf{14} & WA & \IFScoreWithSD{64.22}{0.00} & \IFScoreWithSD{\second{81.01}}{0.09} & \IFScoreWithSD{79.29}{0.13} & \IFScoreWithSD{\best{84.46}}{0.09}\\
 & TA & \IFScoreWithSD{65.88}{0.07} & \IFScoreWithSD{\second{80.99}}{0.14} & \IFScoreWithSD{79.33}{0.16} & \IFScoreWithSD{\best{84.44}}{0.07}\\
 & Iso-CTS & \IFScoreWithSD{81.51}{0.07} & \IFScoreWithSD{\second{84.76}}{0.05} & \IFScoreWithSD{84.00}{0.01} & \IFScoreWithSD{\best{86.02}}{0.09}\\
 & Iso-C & \IFScoreWithSD{80.17}{0.00} & \IFScoreWithSD{\second{83.69}}{0.10} & \IFScoreWithSD{82.95}{0.02} & \IFScoreWithSD{\best{85.46}}{0.06}\\
\arrayrulecolor{black!40}\specialrule{0.35pt}{0.85pt}{0.80pt}\arrayrulecolor{black}
\textbf{20} & WA & \IFScoreWithSD{60.80}{0.01} & \IFScoreWithSD{\second{78.24}}{0.15} & \IFScoreWithSD{76.76}{0.07} & \IFScoreWithSD{\best{84.51}}{0.08}\\
 & TA & \IFScoreWithSD{60.81}{0.00} & \IFScoreWithSD{\second{78.17}}{0.20} & \IFScoreWithSD{76.74}{0.08} & \IFScoreWithSD{\best{84.53}}{0.11}\\
 & Iso-CTS & \IFScoreWithSD{78.66}{0.00} & \IFScoreWithSD{\second{82.15}}{0.01} & \IFScoreWithSD{81.57}{0.05} & \IFScoreWithSD{\best{85.62}}{0.09}\\
 & Iso-C & \IFScoreWithSD{76.42}{0.01} & \IFScoreWithSD{\second{80.80}}{0.03} & \IFScoreWithSD{80.15}{0.04} & \IFScoreWithSD{\best{85.17}}{0.10}\\
\bottomrule
\end{tabularx}
\end{table}

\noindent \textbf{Two-sided fitting.}
Two-sided fitting outperforms both single-factor variants in all 12 settings (Tab.~\ref{tab:clip-components}). Adding $G$ to $A$ raises accuracy and lowers diagnostic KL, supporting the use of predictive effects to weight competing expert requirements. Permuting $G$ across tasks or replacing it with output-activation second moments reduces performance, confirming the role of task-specific feedback (App. Tab.~\ref{tab:g-factor-details}). The default $G$ stays within 0.08--0.42\% of exact predictive Fisher in accuracy and takes about 35\% of its full-pipeline time on 8-task B/32 from Iso-C, retaining output curvature efficiently (App. Tabs.~\ref{tab:g-factor-seeds} and~\ref{tab:g-factor-runtime}).

\begin{table}[!htbp]
\centering
\caption{Inner solves and outer iterations on CLIP ViT-B/32. Results are Acc. (\%).}
\label{tab:iteration-ablation}
\scriptsize
\setlength{\tabcolsep}{3pt}
\renewcommand{\arraystretch}{1.06}
\begin{tabularx}{\columnwidth}{@{}ll*{4}{>{\raggedleft\arraybackslash}X}@{}}
\toprule
\multicolumn{2}{@{}l}{} & \multicolumn{2}{c}{Single round} & \multicolumn{2}{@{}c@{}}{Multi-round {\fontsize{5.5}{6.5}\selectfont (CG100/round)}}\\
\cmidrule(lr){3-4}\cmidrule(lr){5-6}
\multicolumn{1}{@{}l}{Tasks} & Init. & CG100 & CG400 & Fixed & Joint re-est.\\
\midrule
\textbf{8} & TA & \IFScoreWithSD{85.78}{0.18} & \IFScoreWithSD{\second{86.20}}{0.18} & \IFScoreWithSD{86.19}{0.13} & \IFScoreWithSD{\best{86.96}}{0.01}\\
 & Iso-C & \IFScoreWithSD{88.20}{0.09} & \IFScoreWithSD{87.97}{0.08} & \IFScoreWithSD{\second{88.24}}{0.06} & \IFScoreWithSD{\best{88.29}}{0.13}\\
\arrayrulecolor{black!40}\specialrule{0.35pt}{0.85pt}{0.80pt}\arrayrulecolor{black}
\textbf{14} & TA & \IFScoreWithSD{82.28}{0.12} & \IFScoreWithSD{\second{83.08}}{0.13} & \IFScoreWithSD{83.02}{0.13} & \IFScoreWithSD{\best{84.44}}{0.07}\\
 & Iso-C & \IFScoreWithSD{85.04}{0.05} & \IFScoreWithSD{84.81}{0.18} & \IFScoreWithSD{\second{85.17}}{0.08} & \IFScoreWithSD{\best{85.46}}{0.06}\\
\arrayrulecolor{black!40}\specialrule{0.35pt}{0.85pt}{0.80pt}\arrayrulecolor{black}
\textbf{20} & TA & \IFScoreWithSD{79.79}{0.20} & \IFScoreWithSD{\second{81.07}}{0.22} & \IFScoreWithSD{80.88}{0.21} & \IFScoreWithSD{\best{84.53}}{0.11}\\
 & Iso-C & \IFScoreWithSD{83.88}{0.08} & \IFScoreWithSD{83.76}{0.12} & \IFScoreWithSD{\second{83.94}}{0.04} & \IFScoreWithSD{\best{85.17}}{0.10}\\
\bottomrule
\end{tabularx}
\end{table}

\noindent \textbf{Outer iterations and re-estimation.}
With the same total CG step cap, multiple rounds with re-estimation outperform a longer single-round solve and multiple rounds with fixed statistics in all six comparisons (Tab.~\ref{tab:iteration-ablation}). The fixed-statistics branch also repeats solving and step selection, so the additional gains support adapting the fitting objective after model updates. Re-estimation ablations further show that re-estimating either $A$ or $G$ raises mean accuracy in all 12 settings, and re-estimating both yields the largest gain in all eight 14- and 20-task settings (App. Tab.~\ref{tab:reestimation-strategies}). For WA and TA, re-estimating $A$ contributes more on 8 tasks, whereas re-estimating $G$ contributes more on 14 and 20 tasks. Their contributions therefore depend on the task set. Joint re-estimation adapts to changes in both activation statistics and prediction feedback, continually coordinating the current merged model\textquotesingle s fit to the experts.

\noindent \textbf{Solver settings and step-size selection.}
Increasing the CG cap from 100 to 400 or the update budget from four to eight rounds changes accuracy by at most 0.25\%, so the default budget captures most gains (App. Tabs.~\ref{tab:cg-sensitivity} and~\ref{tab:outer-rounds}). Warm-starting from current weights consistently outperforms a zero initial guess. Global KL step selection improves both accuracy and diagnostic KL over full steps ($\omega=1$) in all four endpoint comparisons. Both Iso-C settings benefit further from blockwise step-size selection after the global step size reaches zero (App. Tab.~\ref{tab:step-ablation-details}). Continuing from the current solution and coordinating acceptance across layers thus translate layerwise solutions into improved full-model predictions within a limited budget.

\FloatBarrier
\subsection{Endpoints across initializations}
\label{sec:endpoint-analysis}
We compare endpoint predictions and parameter responses across initializations, and test how retained structure affects task capability.

\noindent \textbf{Prediction behavior.}
Across the 8-, 14-, and 20-task sets for CLIP ViT-B/32, ViT-B/16, and ViT-L/14, IF-Merge raises accuracy from different initializations and brings their predictions closer. Top-1 prediction disagreement among initializations such as WA and TA falls in all nine settings, from 14.8\% to 1.9\% on average. ViT-L/14 averages 1.0\% endpoint disagreement across its three task sets (App. Tab.~\ref{tab:endpoint-prediction-details}). At the distribution level, diagnostic KL, a sample estimate of the function-space objective $\mathcal J/T$, decreases by 64.8\% on average across four comparisons (App. Tab.~\ref{tab:step-ablation-details}). Together with the disagreement results, this shows that IF-Merge brings classification decisions closer across initializations while improving each model\textquotesingle s alignment with the expert distributions.

\noindent \textbf{Parameter distances and input responses.}
Distances and spectral transplants use seeds 0, 1, and 2, with paired statistics computed within each seed and then summarized across seeds. Across the final ten transformer blocks of 8-task ViT-B/32, all six pairs from WA, TA, TIES, and AdaMerging show larger weight distances and smaller input-weighted distances at every seed. The medians of the six normalized pairwise distances rise from 0.80 to $1.14\pm0.03$ and fall from 0.75 to $0.26\pm0.02$, respectively. The latter is below the 0.39 reference from resampling at a fixed initialization (App. Tab.~\ref{tab:endpoint-distance-details}). Larger weight differences thus induce smaller activation changes on common reference inputs, bringing the local layer outputs of different parameter solutions closer in activation space. The spectral analysis below characterizes the parameter differences that remain.

\noindent \textbf{Spectral directions and structural transplants.}
With WA as the common reference, Fig.~\ref{fig:cross-start-endpoints} shows near-zero projections onto the initial difference for TA--WA in all four bands. Coefficients for the other four initializations increase from head to tail. All nine pairs in the appendix also retain larger projections in the tail than in the head (App. Tab.~\ref{tab:spectral-retention-details}). IF-Merge therefore adjusts parameter differences selectively across directions, reducing the original head projections while preserving more initialization structure in the tail. With the smaller input-weighted distance, this shows that task-relevant activation responses converge while initialization differences remain in specific spectral directions.

\begin{table}[!htbp]
\centering
\includegraphics[width=\columnwidth]{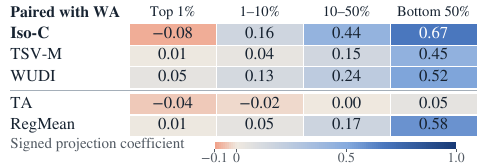}
\captionof{figure}{Spectral projections on 8-task CLIP ViT-B/32. Each row pairs an initialization with WA. Cells give the IF-Merge endpoint projection coefficients along the initial difference in each band. See App. Tab.~\ref{tab:spectral-retention-details} for all pairs.}
\label{fig:cross-start-endpoints}
\end{table}

Adding the Iso-C tail raises accuracy and lowers holdout KL at all three seeds, while removing it worsens both metrics (Tab.~\ref{tab:proxy-interventions}). The energy-matched random flat-spectrum control (Random) at initialization does not reproduce the gain, and transplanting only the tail at the endpoint outperforms transplanting the head or the full endpoint difference (Full). Together, these interventions locate the benefit in the task directions carried by the tail. Tail curvature under the fitting objective is about 1.3\% of head curvature (App.~\ref{sec:endpoint-protocol}). These weakly constrained directions retain useful expert structure, supporting the performance advantage of spectral initializations.
\raggedbottom

\begin{table}[!htbp]
\centering
\caption{Spectral transplant on 8-task CLIP ViT-B/32. H/T denote the leading 10\%/trailing 90\% of directions in descending singular-value order. Blue highlights tail interventions. In (b), $\Delta$ is the change from the same-seed unmodified endpoint, with absolute Acc. changes in \%.}
\label{tab:proxy-interventions}
\footnotesize
\setlength{\tabcolsep}{2pt}
\begin{tabularx}{\columnwidth}{@{}X*{2}{>{\IFTableNumbers}r}@{}}
\toprule
\multicolumn{3}{@{}l}{\textbf{(a) Spectral transplant at initialization}}\\
Init. & Holdout KL $\downarrow$ & Acc. (\%)$\uparrow$\\
\midrule
WA & \IFScoreWithSD{0.1952}{0.0132} & \IFScoreWithSD{87.00}{0.04}\\
Iso-C & \IFScoreWithSD{0.1041}{0.0131} & \IFScoreWithSD{88.29}{0.13}\\
\midrule
\rowcolor{IFMethodFill}
WA-H + Iso-C-T & \IFScoreWithSD{\best{0.1345}}{0.0130} & \IFScoreWithSD{\best{87.69}}{0.11}\\
Iso-C-H + WA-T & \IFScoreWithSD{\second{0.1921}}{0.0142} & \IFScoreWithSD{\second{87.01}}{0.11}\\
\mbox{WA-H + Random} & \IFScoreWithSD{0.1982}{0.0159} & \IFScoreWithSD{86.93}{0.06}\\
\bottomrule
\end{tabularx}
\par\smallskip
\setlength{\tabcolsep}{1.4pt}
\begin{tabularx}{\columnwidth}{@{}X*{4}{>{\IFTableNumbers}r}@{}}
\toprule
\multicolumn{5}{@{}l}{\textbf{(b) Transplants between endpoints}}\\
 & \multicolumn{2}{c}{Add to WA} & \multicolumn{2}{c}{Remove from Iso-C}\\
\cmidrule(lr){2-3}\cmidrule(lr){4-5}
Part & $\Delta$KL & $\Delta$Acc. & $\Delta$KL & $\Delta$Acc.\\
\midrule
Head & \IFScoreWithSD{\textminus{}0.0137}{0.0046} & \IFScoreWithSD{+0.22}{0.08} & \IFScoreWithSD{+0.0096}{0.0013} & \IFScoreWithSD{\textminus{}0.25}{0.05}\\
\rowcolor{IFMethodFill}
Tail & \IFScoreWithSD{\textminus{}0.1038}{0.0034} & \IFScoreWithSD{+1.55}{0.10} & \IFScoreWithSD{+0.1116}{0.0022} & \IFScoreWithSD{\textminus{}1.67}{0.10}\\
\mbox{Full} & \IFScoreWithSD{\textminus{}0.0916}{0.0031} & \IFScoreWithSD{+1.32}{0.11} & \IFScoreWithSD{+0.0917}{0.0029} & \IFScoreWithSD{\textminus{}1.29}{0.10}\\
\bottomrule
\end{tabularx}
\end{table}

\noindent \textbf{Linear mode connectivity among endpoints and to joint training.}
On 8-task ViT-B/32, five linear paths connecting five IF-Merge endpoints and six paths to jointly trained models have zero cross-entropy chord barriers at all 11 sampled points per path. The largest barrier in task-averaged accuracy between IF-Merge endpoints is 0.07\% (App. Tab.~\ref{tab:endpoint-paths-full}). Endpoints with different predictions and spectral structures are therefore connected by low-loss paths, showing that shared task capability can be realized by multiple connected parameter solutions. All six paths to jointly trained models also attain lower teacher--student KL in their interiors than at either endpoint, showing that alignment with expert predictions can improve along these low-loss connections.

\noindent \textbf{Generalization to unseen tasks.}
On the same test samples, the IF-Merge endpoint from Iso-C and a model jointly trained for 2,000 steps both reach 88.6\% accuracy on the 8 merged tasks. IF-Merge scores 4.3\% higher on the 12 unseen tasks (57.6\% versus 53.3\%; App. Tab.~\ref{tab:unseen-task-details}). At matched merged-task performance, IF-Merge retains more of the pretrained model\textquotesingle s cross-task generalization, better combining recovery of expert capability with performance on unseen tasks.
\par
\par\endgroup

\FloatBarrier

\begingroup\raggedbottom
\section{Conclusion}
IF-Merge starts from a simple premise: what merging must preserve is what the experts predict, and weights and activations matter only through their effect on it. It remodels this function-space goal into the kind of problem merging already solves well, a direct fit of each weight matrix to the experts that is renewed as the model changes, using only standard tools. The resulting method achieves SOTA merging performance and approaches labeled joint training with far less data. Our analysis suggests that the function a merged model computes constrains its weights only loosely: equally good solutions differ in structured and still useful ways, leaving room for more deliberate operations in weight space. IF-Merge can also be viewed as distillation through weight space: the knowledge is already in the teachers' weights, so a few unlabeled samples only need to calibrate it against their predictions rather than relearn it. Testing this lightweight route on large language models, where distillation is routine and many experts share one pretrained model, is a promising direction for future work.
\par
\endgroup

\clearpage
\setcounter{topnumber}{4}
\section*{LLM Usage Statement}
We used OpenAI's ChatGPT for language polishing, code review, checking mathematical derivations and equations, and providing feedback on experiments and figures. Its use was limited to reviewing and refining author-developed content. All AI-assisted suggestions were evaluated by the authors, who take full responsibility for the submitted work.

{\small\bibliographystyle{template/ieeenat_fullname}\bibliography{related_refs,supplement_refs}}
\clearpage
\appendix

\onecolumn
\raggedbottom

\makeatletter
\newcommand{\IFAppendixContents}[1]{
  \begingroup\centering\Large\bfseries #1\par\endgroup
  \pdfbookmark[0]{#1}{if-appendix-contents}
  \vskip 18pt
  \begingroup
    \parindent\z@ \parskip\z@
    \renewcommand{\@pnumwidth}{2em}

    \renewcommand*\l@section[2]{\ifnum 1>\c@tocdepth\else\addvspace{14pt plus 3fil}
      {\large\bfseries\@dottedtocline{1}{0em}{1.72em}{##1}{##2}}\fi}
    \renewcommand*\l@subsection[2]{\ifnum 2>\c@tocdepth\else\vskip 6pt plus 1.2fil
      {\fontsize{11pt}{13.5pt}\selectfont\@dottedtocline{2}{1.72em}{2.5em}{##1}{##2}}\fi}
    \renewcommand*\l@subsubsection[2]{\ifnum 3>\c@tocdepth\else\vskip 2.5pt plus .6fil
      {\normalsize\@dottedtocline{3}{4.3em}{0em}{##1}{##2}}\fi}
    \c@tocdepth=-1\relax
    \@starttoc{toc}
  \endgroup}

\newcommand{\IFAppAnchor}{
  \phantomsection
  \ifnum\c@subsection>0\relax
    \protected@edef\@currentlabel{\thesubsection}
  \else
    \protected@edef\@currentlabel{\thesection}
  \fi}
\newcommand{\IFAppHeading}[1]{\subsubsection*{#1}\phantomsection\addcontentsline{toc}{subsubsection}{#1}}
\makeatother
\captionsetup{font=footnotesize,labelfont=bf,justification=raggedright,
  singlelinecheck=false,skip=4pt,hypcap=false}
\captionsetup[table]{name={Table}}
\captionsetup[figure]{name={Figure}}

\setcounter{table}{0}
\setcounter{figure}{0}
\renewcommand{\thetable}{S\arabic{table}}
\renewcommand{\thefigure}{S\arabic{figure}}
\renewcommand{\theHtable}{supp.table.\arabic{table}}
\renewcommand{\theHfigure}{supp.figure.\arabic{figure}}
\makeatletter
\newcommand{\IFAppPanelLabel}[2]{\phantomsection\begingroup\protected@edef\@currentlabel{\thetable(#2)}\label{#1}\endgroup}
\makeatother
\newcommand{\IFAppTableFont}{\fontsize{8pt}{9.6pt}\selectfont}
\newcommand{\IFAppScore}[2]{{\IFTableNumbers#1\kern.5pt{\fontsize{6pt}{7pt}\selectfont\textpm#2}}}
\newcommand{\IFAppTransition}[2]{{\IFTableNumbers#1\,$\rightarrow$\,#2}}
\newcommand{\IFAppBlock}{\par\addvspace{7pt}\noindent}
\newenvironment{IFAppItem}[2][\linewidth]{
  \begin{minipage}[t]{#1}
  \vspace{0pt}
  \centering
  \setlength{\tabcolsep}{3pt}
  \renewcommand{\arraystretch}{1.08}
  \captionsetup{type=#2}
}{\end{minipage}}

\IFAppendixContents{Appendix Contents}
\addtocontents{toc}{\protect\setcounter{tocdepth}{3}}
\clearpage
\raggedbottom

\newcommand{\IFAppFloatBody}{\centering}
\setcounter{topnumber}{4}\setcounter{bottomnumber}{2}\setcounter{totalnumber}{6}
\renewcommand{\topfraction}{0.9}\renewcommand{\bottomfraction}{0.6}
\renewcommand{\textfraction}{0.08}\renewcommand{\floatpagefraction}{0.9}
\setlength{\textfloatsep}{16pt plus 4pt minus 2pt}\setlength{\floatsep}{14pt plus 4pt minus 2pt}
\setlength{\intextsep}{14pt plus 4pt minus 2pt}
\makeatletter\setlength{\@fpsep}{14pt plus 4pt}\setlength{\@fptop}{0pt}\setlength{\@fpbot}{0pt plus 1fil}\makeatother

\setlength{\multicolsep}{7pt}

\raggedcolumns

\begin{multicols}{2}[][50pt]

\section{Proofs and Measurements for Sec.~\ref{sec:analysis}}
\IFAppAnchor\label{sec:theory}
\setcounter{proposition}{0}
\renewcommand{\theproposition}{\thesection.\arabic{proposition}}
\renewcommand{\theHproposition}{app.\arabic{proposition}}
\renewcommand{\thelemma}{\thesection.\arabic{lemma}}
\renewcommand{\theassumption}{\thesection.\arabic{assumption}}
This appendix presents proofs, supplementary propositions, and measurements in the order of Sec.~\ref{sec:analysis}. We use $X,W_t\in\mathbb R^{d_{\mathrm{in}}\times d_{\mathrm{out}}}$, $\mathcal K_t[V]=A_tV\Gamma_t$, $\mathcal M=\sum_t\mathcal K_t$, $B=\sum_t\mathcal K_t[W_t]$, and Frobenius inner products. For $A_t,\Gamma_t\succeq0$, $\mathcal K_t$ is self-adjoint and positive semidefinite, with $\langle V,\mathcal K_t[V]\rangle=\|A_t^{1/2}V\Gamma_t^{1/2}\|_F^2$. The pseudoinverse is $\mathcal M^\dagger$, and $\lambda_{\max}$ and $\lambda^+_{\min}$ are the largest and smallest positive eigenvalues of $\mathcal M$. Apps.~\ref{sec:app-mismatch}--\ref{sec:app-point} require only positive semidefinite output curvature, so their results also hold with $G_t$ replacing $\Gamma_t$.

\subsection{Function-Space Fitting and Suboptimality}

\IFAppHeading{Function-space objective and layerwise objective (Sec.~\ref{sec:objective})}
\IFAppAnchor\label{sec:app-local}
\IFAppAnchor\label{sec:appendix-local-response}
\textbf{Discrepancy between predictive distributions.}
Let $p,q$ be normalized distributions with $q_c>0$, using natural logarithms. Set $S=\{c:p_c>q_c\}$, $a=p(S)$, and $b=q(S)$, so $\|p-q\|_1=2(a-b)$. Aggregating $S$ and its complement, the log-sum inequality gives $D_{\mathrm{KL}}(p\|q)\geq \operatorname{kl}(a,b)$, where $\operatorname{kl}$ is binary KL. For fixed $b\in(0,1)$, its value and first derivative vanish at $a=b$, and its second derivative in $a$ is $1/[a(1-a)]\geq4$. Integration gives $\operatorname{kl}(a,b)\geq2(a-b)^2$, with endpoints obtained by continuity and equality at $p=q$. Jensen's inequality with normalized task and sample weights then yields $\mathbb E\|p-q\|_1\leq\sqrt{2\mathbb E D_{\mathrm{KL}}(p\|q)}$.

\begin{lemma}[KL bound on predicted-probability gaps]
\phantomsection\label{lem:pinsker}
For any class $y$ of task $t$ (which may depend on the sample $x$),
\[
\begin{aligned}
\big|\mathbb E_x[q_{t,\theta}(y\mid x)-p_t(y\mid x)]\big|
&\leq\tfrac12\mathbb E_x\|p_t-q_{t,\theta}\|_1\\
&\leq\sqrt{\tfrac12\mathbb E_xD_{\mathrm{KL}}(p_t\|q_{t,\theta})}.
\end{aligned}
\]
\end{lemma}
\begin{proof}
For a fixed sample, $|q(y)-p(y)|\leq\max_S|q(S)-p(S)|=\tfrac12\|p-q\|_1$. Apply Jensen's inequality to the expectation and use $\mathbb E\|p-q\|_1\leq\sqrt{2\mathbb E D_{\mathrm{KL}}}$ from the preceding paragraph.
\end{proof}
This bound concerns class-probability differences. A change in the top-ranked class is a separate property.

\begin{assumption}[Tangent space at the current point]
\phantomsection\label{ass:tangent}
On task $t$ inputs, approximate the candidate--expert logit difference to first order at the merged model $\theta$: for a candidate $\theta'$, $z_{t,\theta'}-z_{t,\theta_t}\approx J^{\theta}_t(\theta)\,(\theta'-\theta_t)$; and approximate KL to second order in logits with curvature $F(q_t)$, $q_t=q_{t,\theta}$.
\end{assumption}
We also adopt the standard K-FAC approximations by omitting cross-matrix curvature blocks and factorizing input statistics and output curvature within each matrix, $\mathbb E[(J^\top FJ)\otimes hh^\top]\approx\Gamma_t\otimes A_t$~\cite{martens2015kfac,tam2024mats}. Tangent Task Arithmetic uses first-order modeling at the pretrained model~\cite{ortizjimenez2023tangent}. Assumption~\ref{ass:tangent} applies this modeling at the current merged model. Fig.~\ref{fig:a2}(a) examines its validity, Eq.~\eqref{eq:app-factor-error} gives the factorization error, and Tab.~\ref{tab:app-trust} measures omitted cross-layer coupling.

\textbf{Derivation of Eq.~\eqref{eq:regression}.}
The logit Hessian of $D_{\mathrm{KL}}(p\|\mathrm{softmax}(z))$ is $F(\mathrm{softmax}(z))$ with $F(q)=\operatorname{diag}(q)-qq^\top$, independent of $p$. KL and its gradient vanish at $z=z_{\theta_t}$. Expanding there with curvature approximated by $F(q_t)$ gives $D_{\mathrm{KL}}(p_t\|q_{t,\theta'})\approx\tfrac12(z_{\theta'}-z_{\theta_t})^\top F(q_t)(z_{\theta'}-z_{\theta_t})$. Assumption~\ref{ass:tangent} gives $z_{\theta'}-z_{\theta_t}\approx\sum_\ell J_\ell(X_\ell-W_{t,\ell})^\top h_\ell$, with $X_\ell$ the matrices of $\theta'$ and $h_\ell$, $J_\ell$ evaluated at $\theta$. Expanding the square and omitting cross terms with $\ell\neq k$ yields the single-layer term
\[
\tfrac12\mathbb E\,\operatorname{tr}\big[(X-W_t)^\top h h^\top (X-W_t)\,J^\top F J\big],
\]
Substituting $\mathbb E[(J^\top FJ)\otimes hh^\top]\approx\Gamma_t\otimes A_t$ yields Eq.~\eqref{eq:regression}. The five approximations are truncation above second order, curvature evaluated at student predictions, network linearization, omission of cross-layer terms, and Kronecker factorization.

\textbf{A single expansion point.}
Eq.~\eqref{eq:prediction-kl} evaluates all tasks on the current shared model. Computing inputs and downstream maps at the same $\theta$ gives every matrix regression a common reference state. With $\theta=\theta^{(r)}$ and fixed metrics, separability across matrices yields
\begin{equation}
\begin{aligned}
\widehat Q_r(\{X_\ell\})&=\sum_\ell Q_\ell(X_\ell;\theta^{(r)}),\\
\arg\min_{\{X_\ell\}}\widehat Q_r
&=\prod_\ell\arg\min_{X_\ell}Q_\ell(X_\ell;\theta^{(r)}).
\end{aligned}
\label{eq:joint-candidate}
\end{equation}
Independent matrix regressions therefore give the joint minimizer at the same model state.

\textbf{Responses at multiple positions of the same matrix.}
Fix the model $\theta$ and a task sample $x$, and write $\mathcal D_t=D_{\mathrm{KL}}(p_t\|q_{t,\theta})$. Its logit-dependent part is $\log\sum_c\exp(z_c)-p_t^\top z$, giving $\nabla_z\mathcal D_t=q_{t,\theta}-p_t$. Let $\mathcal I_\ell(x)$ index uses of $W_\ell$, and let $g_{\ell,j}=\nabla_{y_{\ell,j}}\mathcal D_t$ be the full-loss gradient at its $j$-th local output. The direct perturbation there is $\Delta W_\ell^\top h_{\ell,j}$. Summing contributions from all uses by the chain rule generalizes the single-use response $h_\ell^\top\Delta W_\ell\,g_{t,\ell}$ to
\begin{equation}
\mathrm d_\theta\mathcal D_t[\Delta W_\ell]
=\sum_{j\in\mathcal I_\ell(x)}
h_{\ell,j}^\top\Delta W_\ell g_{\ell,j}.
\label{eq:app-position-derivative}
\end{equation}
For one use, $\mathcal I_\ell(x)$ has a single element. Replacing this matrix by $Y$ gives the first-order loss $\mathcal D_t+\mathrm d_\theta\mathcal D_t[Y-W_\ell]$. Substituting candidate $X$ and expert $W_{t,\ell}$ and taking their difference yields $\mathrm d_\theta\mathcal D_t[X-W_{t,\ell}]$. This deviation is task-specific. Step selection evaluates the candidate update direction $X-W_\ell^{(r)}$.

\textbf{Upper bound on the joint first-order response.}
Suppose all positions share the per-sample scale $\beta(x)=d_t(x)+\varepsilon$. Let $u_{\ell,j}=-g_{\ell,j}/\sqrt{\beta}$ and define
\[
s_\ell(x)=\sum_{j\in\mathcal I_\ell(x)}
h_{\ell,j}^\top\Delta W_\ell u_{\ell,j}.
\]
For a joint perturbation $\Delta\theta$ of $L$ distinct matrices, the directional derivative is $-\sqrt{\beta}\sum_\ell s_\ell$. Assuming the relevant moments are finite, applying Cauchy--Schwarz over samples and then $(\sum_\ell s_\ell)^2\leq L\sum_\ell s_\ell^2$ gives
\begin{equation}
\mathbb E|\mathrm d_\theta\mathcal D_t[\Delta\theta]|
\leq \sqrt{L\,\mathbb E\beta}\,
\left(\sum_{\ell=1}^{L}\mathbb E s_\ell^2\right)^{1/2}.
\label{eq:app-joint-response}
\end{equation}
Setting $L=1$ gives the single-matrix bound. If $b_j$ denotes the $j$-th projection, then $s_\ell^2=\sum_j b_j^2+2\sum_{j<k}b_j b_k$. The implemented statistics accumulate position-level projections. Eq.~\eqref{eq:app-joint-response} instead squares projections after summing within each sample, and squaring across matrices also introduces $2\sum_{\ell<k}s_\ell s_k$. The following Kronecker approximation applies to position-level joint statistics. Sec.~\ref{sec:appendix-architectures} specifies normalization at each sequence prediction position.

\textbf{Kronecker factorization and approximation error.}\IFAppAnchor\label{sec:appendix-factorization}
Fix a task, a matrix, and the current state. For inputs $h$ and feedback $u$ collected in pairs at the same position, let $H=hh^\top$, $U=uu^\top$, $A=\mathbb E H$, and $G=\mathbb E U$. Let $E$ be any weight deviation and $\xi=\operatorname{vec}(E)$ its column-wise vectorization. Since $\operatorname{vec}(hu^\top)=u\otimes h$,
\begin{equation}
\mathbb E[(h^\top E u)^2]
=\xi^\top K_{\mathrm{joint}}\xi,\qquad
K_{\mathrm{joint}}=\mathbb E[U\otimes H].
\label{eq:app-joint-statistic}
\end{equation}
Replacing $K_{\mathrm{joint}}$ with $G\otimes A$, the quadratic form becomes
\[
\xi^\top(G\otimes A)\xi
=\operatorname{tr}(E^\top A E G)
=\|A^{1/2}E G^{1/2}\|_F^2.
\]
Substituting $U=G+(U-G)$ and $H=A+(H-A)$ into the joint expectation, the two first-order cross terms have zero mean, so
\begin{equation}
\mathcal E:=K_{\mathrm{joint}}-G\otimes A
=\mathbb E[(U-G)\otimes(H-A)].
\label{eq:app-factor-error}
\end{equation}
By the product formula for the Frobenius norm of a Kronecker product and Cauchy--Schwarz, when fourth moments are finite,
\[
\|\mathcal E\|_{\mathrm{op}}\leq\|\mathcal E\|_F
\leq\sqrt{\mathbb E\|U-G\|_F^2\,\mathbb E\|H-A\|_F^2}.
\]
The raw and factorized position-level costs differ by $\xi^\top\mathcal E\xi$, with magnitude bounded by $\|\mathcal E\|_{\mathrm{op}}\|E\|_F^2$. Its sign depends on the joint input--feedback distribution. Comparison with the processed metrics in Eq.~\eqref{eq:regression} also includes $G\otimes A-\widetilde G\otimes\widetilde A$, accounting for scale normalization and shrinkage.

\IFAppHeading{The cost of metric mismatch (Proposition~\ref{prop:mismatch})}
\IFAppAnchor\label{sec:app-mismatch}
\begin{proposition}[Suboptimality gap under metric mismatch]
\phantomsection\label{prop:mismatch}
Suppose a method obtains $X'$ with metric $\mathcal M'_t$, i.e., $\sum_t\mathcal M'_t[X'-W_t]=0$, and let $R=\sum_t(\mathcal K_t-\mathcal M'_t)[X'-W_t]$. Then $R=\nabla Q(X')$, and $\|R\|_F^2/(2\lambda_{\max})\leq Q(X')-Q(X^\star)\leq\|R\|_F^2/(2\lambda^{+}_{\min})$.
\end{proposition}
\textbf{Proof of Proposition~\ref{prop:mismatch}.}
$Q$ is quadratic with $\nabla Q(X)=\sum_t\mathcal K_t[X-W_t]=\mathcal M[X]-B$. Every minimizer $X^\star$ satisfies $\mathcal M[X^\star]=B$, so
\[
\begin{aligned}
Q(X)-Q(X^\star)&=\tfrac12\langle X-X^\star,\mathcal M[X-X^\star]\rangle,\\
\nabla Q(X)&=\mathcal M[X-X^\star].
\end{aligned}
\]
Hence $\nabla Q(X)\in\operatorname{range}(\mathcal M)$ and $Q(X)-Q(X^\star)=\tfrac12\langle\nabla Q(X),\mathcal M^\dagger[\nabla Q(X)]\rangle$. Subtracting $\sum_t\mathcal M'_t[X'-W_t]$, which equals zero, at $X'$ gives $\nabla Q(X')=R$. The eigenvalues of $\mathcal M^\dagger$ on the range lie in $[1/\lambda_{\max},1/\lambda^+_{\min}]$, which gives the two-sided bound.\qed

\textbf{Weight-space methods.}
Setting $\mathcal M'_t=\mathrm{id}$ gives the expert average $X_0$ and $R_0=\sum_tA_t(X_0-W_t)\Gamma_t$, which includes task differences on both sides. Task arithmetic constructs $X_{\mathrm{TA}}=W_0+\sum_s\tau_s$ directly, without solving a common weighted fit. The identity in Proposition~\ref{prop:mismatch}'s proof applies to any $X$. Substituting $\nabla Q(X_{\mathrm{TA}})=\sum_tA_t\big(\sum_{s\neq t}\tau_s\big)\Gamma_t$ gives its excess cost.

\textbf{Other methods in Tab.~\ref{tab:unify}.}\IFAppAnchor\label{sec:app-others}
\begin{proposition}[Metric dependence of weight geometry]
\phantomsection\label{prop:app-geometry}
Let the averaged metrics be $\bar A,\bar\Gamma$. The function-space cost of a rank-one direction $\sigma uv^\top$ is $\sigma^2(u^\top\bar Au)(v^\top\bar\Gamma v)$, and the cross term between two task vectors is $\operatorname{tr}(\bar A\tau_s\bar\Gamma\tau_t^\top)$.
\end{proposition}
\begin{proof}
$\|\bar A^{1/2}\sigma uv^\top\bar\Gamma^{1/2}\|_F^2=\sigma^2\|\bar A^{1/2}u\|^2\|\bar\Gamma^{1/2}v\|^2$; the cross term follows from the polarization identity for quadratic forms.
\end{proof}
Clipping, truncating, or flattening singular values (TIES, TSV, Iso-C) matches the function-space cost only when the gain $(u^\top\bar Au)(v^\top\bar\Gamma v)$ is identical across directions. Frobenius-orthogonal task vectors can produce cross terms under the function-space metric. WUDI approximates input subspaces using $\tau_t\tau_t^\top$~\cite{cheng2025wudi}, giving a data-free input-side metric to which Proposition~\ref{cor:input} applies.

\begin{proposition}[Scalar-coefficient parameterization]
\phantomsection\label{prop:app-scalar}
Let $\mathcal S=\{W_0+\sum_t\lambda_t\tau_t\}$. Then $\min_{X\in\mathcal S}Q(X)=Q(X^\star)+\tfrac12\operatorname{dist}^2_{\mathcal M}(X^\star,\mathcal S)$. If $\mathcal K_t=c_t\mathcal K$ for all $t$ (with $c_t>0$), then $X^\star\in\mathcal S$.
\end{proposition}
\begin{proof}
Minimize the identity $Q(X)=Q(X^\star)+\tfrac12\|X-X^\star\|^2_{\mathcal M}$ from the proof of Proposition~\ref{prop:mismatch} over $X\in\mathcal S$. In the proportional case, the normal equations give $X^\star=\sum_tc_tW_t/\sum_tc_t=W_0+\sum_t(c_t/\sum_sc_s)\tau_t$ (when $\mathcal K$ is invertible).
\end{proof}
AdaMerging and SAMerging optimize prediction objectives over per-layer, per-task coefficients~\cite{yang2024adamerging,dalili2025samerging}. This parameterization incurs the search-space gap $\operatorname{dist}^2_{\mathcal M}(X^\star,\mathcal S)$ even with the correct objective.

\textbf{Representation alignment.}
Euclidean matching of layer outputs uses identity output curvature. A feature deviation $e$ has function-space cost $e^\top\Gamma e\in[\lambda_{\min}(\Gamma),\lambda_{\max}(\Gamma)]\,\|e\|^2$, so a Euclidean-optimal feature mixture can differ by the condition number of $\Gamma$. If $mI\preceq\Gamma_t\preceq MI$ and $m>0$ for every task, its two-sided cost is at most $M/m$ times the two-sided optimum over the same candidate set. Cross-task effects follow Proposition~\ref{cor:input}.

\IFAppHeading{The cost of activation-space fitting alone (Sec.~\ref{sec:fitting})}
\IFAppAnchor\label{sec:app-input}
\textbf{Proof of Proposition~\ref{cor:input}.}
Take $\mathcal M'_t[V]=A_tV$. Since $\sum_tZ_t=0$, we have $\sum_tZ_t\bar\Gamma=0$, and hence $\nabla Q(X_A)=\sum_tA_t(X_A-W_t)\Gamma_t=\sum_tZ_t(\Gamma_t-\bar\Gamma)$. The norm bound follows from the triangle inequality and $\|Z\Gamma\|_F\leq\|Z\|_F\|\Gamma\|_2$.\qed

\textbf{A two-task, one-direction example.}
Let $Q(w)=\tfrac12[g_1(w-w_1)^2+g_2(w-w_2)^2]$ and $\Delta=w_1-w_2$. The optimum is $w^\star=(g_1w_1+g_2w_2)/(g_1+g_2)$ with $Q(w^\star)=\tfrac12g_1g_2\Delta^2/(g_1+g_2)$, whereas the activation-space solution takes the midpoint, with $Q=\tfrac18(g_1+g_2)\Delta^2$. The ratio is $(g_1+g_2)^2/(4g_1g_2)=1+(r-1)^2/(4r)$ with $r=g_1/g_2$: the excess is 178\% at $r=9$ and unbounded as $r\to\infty$.

\begin{proposition}[Lower bound without observing the output side]
\phantomsection\label{prop:app-blind}
Let $\{\Gamma_t\}$ and $\{\Gamma'_t\}$ be two sets of output curvatures compatible with the same $\{W_t,A_t\}$, with optimal solutions $X^\star$ and $X'^\star$, respectively. Any estimator that depends only on $\{W_t,A_t\}$ incurs an excess cost of at least $\tfrac{\lambda}{8}\|X^\star-X'^\star\|_F^2$ on at least one of the two sets, where $\lambda$ is the smaller of the minimum eigenvalues of the two operators $\mathcal M$.
\end{proposition}
\begin{proof}
Let the estimator output $\hat X$. Its excess costs under the two sets of output curvatures are $\tfrac12\|\hat X-X^\star\|^2_{\mathcal M}\geq\tfrac\lambda2\|\hat X-X^\star\|_F^2$ and $\tfrac\lambda2\|\hat X-X'^\star\|_F^2$. By the triangle inequality, $\max(\|\hat X-X^\star\|_F,\|\hat X-X'^\star\|_F)\geq\tfrac12\|X^\star-X'^\star\|_F$.
\end{proof}
By Proposition~\ref{cor:input}, whenever both the fitting residuals and the cross-task differences in output curvature are nonzero, one can construct $\{\Gamma'_t\}$ with $X'^\star\neq X^\star$, for example by swapping the output curvatures of two tasks. This lower bound is independent of the sample size and of the solver.

\textbf{An example that is separable on the output side.}
Take $A_1=A_2=A\succ0$ and let $\Gamma_1=P$ and $\Gamma_2=I-P$ be complementary orthogonal projections: the two tasks read the same input features, but downstream layers read different subspaces of this layer's output. Then $X^\star=W_1P+W_2(I-P)$ satisfies $(X^\star-W_1)P=0$ and $(X^\star-W_2)(I-P)=0$, so its cost is zero. The activation-space solution is $(W_1+W_2)/2$, with cost $\tfrac18\|A^{1/2}(W_1-W_2)\|_F^2>0$; if $W_1P$ and $W_2P$ are linearly independent, every combination $\lambda_1W_1+\lambda_2W_2$ also has positive cost. The two experts make contradictory demands on the shared inputs, yet both can be satisfied when they are separable on the output side, and only a method that observes the output side can find this solution. This complements the result that no feasible merging coefficients exist for conflicting tasks~\cite{li2025taskvector}.

\textbf{When the fitting residuals vanish.}\IFAppAnchor\label{sec:app-conflict}
\begin{proposition}[Conditions for zero fitting residuals]
\phantomsection\label{prop:app-conflict}
(a) All $Z_t=0$ if and only if there exists $X$ with $A_t(X-W_t)=0$ for all $t$. (b) If the subspaces $\operatorname{range}(A_t)$ are pairwise orthogonal, then (a) holds. (c) If $A_s=A_t$, then (a) requires $A_s(W_s-W_t)=0$, i.e., the two experts agree exactly on their shared inputs.
\end{proposition}
\begin{proof}
(a) If all $Z_t=0$, take $X=X_A$. Conversely, if $X$ satisfies $A_t(X-W_t)=0$, then $X$ drives the input-side objective $\tfrac12\sum_t\|A_t^{1/2}(X-W_t)\|_F^2$ to zero and is therefore a minimizer; all minimizers attain the same objective value, so $A_t^{1/2}(X_A-W_t)=0$ and $Z_t=0$. (b) Let $P_t$ be the orthogonal projection onto $\operatorname{range}(A_t)$, so that $A_t=A_tP_t$ and $P_tP_s=0$. Taking $X=\sum_sP_sW_s$ gives $A_t(X-W_t)=A_tP_tW_t-A_tW_t=0$. (c) Subtract $A_s(X-W_s)=0$ from $A_s(X-W_t)=0$.
\end{proof}

\begin{proposition}[Layerwise weight disentanglement makes the metric irrelevant]
\phantomsection\label{prop:app-tangent}
Let $W_t=W_0+\tau_t$ and $X_{\mathrm{TA}}=W_0+\sum_s\tau_s$. If $A_t\sum_{s\neq t}\tau_s=0$ for all $t$, then $X_{\mathrm{TA}}$ is an optimal solution of Eq.~\eqref{eq:regression} for any $\Gamma_t\succeq0$.
\end{proposition}
\begin{proof}
Since $X_{\mathrm{TA}}-W_t=\sum_{s\neq t}\tau_s$, we have $\nabla Q(X_{\mathrm{TA}})=\sum_tA_t(\sum_{s\neq t}\tau_s)\Gamma_t=0$, and $Q$ is convex.
\end{proof}
The condition $A_t\sum_{s\neq t}\tau_s=0$ expresses the weight disentanglement of Ortiz-Jimenez et al.~\cite{ortizjimenez2023tangent} within a layerwise objective. Other tasks' vectors have zero response on task $t$ inputs. Tangent-space fine-tuning and TAK~\cite{porrello2026tak} strengthen this property during training. Our analysis addresses fitting when this condition fails.

\IFAppHeading{Fitting costs and output curvature}
\textbf{Metrics in Fig.~\ref{fig:a1}.}
Figure~\ref{fig:a1} aggregates measurements by block at the TA initialization, with disjoint samples for solving and evaluation. Panels (c) and (d) use the exact output curvature $\Gamma_t$ (one backward pass per class). For each matrix, the cross-task difference of the output curvature is $T^{-1}\sum_t\|\Gamma_t-\bar\Gamma\|_F/\|\bar\Gamma\|_F$, where $\bar\Gamma=T^{-1}\sum_t\Gamma_t$; the same-task reference applies this formula to the two estimates of $\Gamma_t$ from two disjoint sets of 128 images, averaged over tasks, and the blue line applies it to $A_t$. Let $P_t$ project onto the principal input subspace that retains 90\% of the trace of $A_t$, with dimension $k_t$. Pairwise overlap is $\|P_tP_s\|_F^2/\min(k_t,k_s)$, and random subspaces match these dimensions. The fitting residual of $X_A$ is $\sum_t\langle X_A-W_t,Z_t\rangle=\sum_t\|A_t^{1/2}(X_A-W_t)\|_F^2$, reported relative to its value at the pretrained weights $W_0$:
\[
\frac{\sum_t\|A_t^{1/2}(X_A-W_t)\|_F^2}
{\sum_t\|A_t^{1/2}(W_0-W_t)\|_F^2}.
\]

\begin{figure}[!tbp]\IFAppFloatBody
\begin{IFAppItem}[\dimexpr(\linewidth-\columnsep)/2\relax]{table}
\caption{Excess (\%) of the holdout layerwise loss over the two-sided solution, summed over all 74 linear layers of the network, and the cross-task difference in output curvature $\tfrac1T\sum_t\|G_t-\bar G\|_F/\|\bar G\|_F$ (median over layers). Test accuracy of each state is given in parentheses.}
\label{tab:app-hierarchy}
\IFAppTableFont
\begin{tabular*}{\linewidth}{@{\extracolsep{\fill}}lrrrr@{}}
\toprule
State & WA & Opt.\ scalar & Input-only & Curv.\ diff.\\
\midrule
TA init.\ (69.98) & 348 & 234 & 27 & 1.08\\
Iso-CTS init.\ (83.40) & 397 & 251 & 24 & 1.16\\
IF endpoint (86.95) & 263 & 199 & 7 & 1.30\\
\bottomrule
\end{tabular*}
\par\medskip\raggedright\normalsize
Figure~\ref{fig:app-overlap} varies only cross-task output curvature and measures its effect on holdout KL. Figure~\ref{fig:app-hetero} relates the mismatch term in Proposition~\ref{cor:input} to the measured layerwise excess. The relative numerical error of the decomposition identity is below $10^{-3}$.
\end{IFAppItem}\hfill
\begin{IFAppItem}[\dimexpr(\linewidth-\columnsep)/2\relax]{figure}
\includegraphics[width=0.95\linewidth]{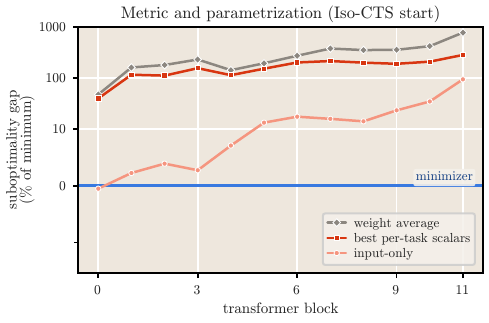}
\caption{Proposition~\ref{prop:app-scalar} and Proposition~\ref{cor:input}: holdout excess of each method over the two-sided solution at the Iso-CTS initialization (median per block, symmetric-log vertical axis). The optimal scalar coefficients are an upper bound for AdaMerging-style parameterizations.}
\label{fig:app-hierarchy}
\end{IFAppItem}
\end{figure}

\textbf{Measurement setup and results.}\IFAppAnchor\label{sec:app-measure}
Table~\ref{tab:app-hierarchy} compares the TA and Iso-CTS initializations and the IF-Merge endpoint from TA on eight-task ViT-B/32. Per task, 128 images estimate $A_t,G_t$ and generate candidates, and another 128 re-estimate statistics for evaluating layerwise loss. The two-sided solve uses 300 PCG steps, the activation-space solve is exact, and the optimal scalar coefficients come from a $T\times T$ linear system per layer under the two-sided metric.

\end{multicols}

\begin{figure}[!tbp]\IFAppFloatBody
\begin{IFAppItem}[\dimexpr(\linewidth-\columnsep)/2\relax]{figure}
\includegraphics[width=0.58\linewidth]{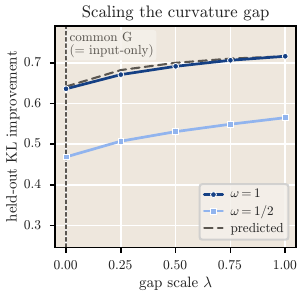}
\caption{Varying only the cross-task difference in output curvature (TA initialization). With $A_t$ and the experts fixed, the output curvature is set to $\bar G+\lambda(G_t-\bar G)$, all matrices are solved, and the solutions are written in jointly; $\lambda=0$ recovers the activation-space solution. The vertical axis is the reduction in holdout KL; the dashed line is the reduction predicted by the layerwise loss.}
\label{fig:app-overlap}
\end{IFAppItem}\hfill
\begin{IFAppItem}[\dimexpr(\linewidth-\columnsep)/2\relax]{figure}
\includegraphics[width=0.93\linewidth]{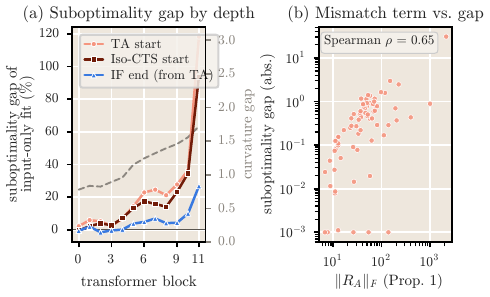}
\caption{Correlation test of Proposition~\ref{cor:input}. (a) Holdout excess of the activation-space solution over the two-sided solution (median per block) at three model states; the gray dashed line is the cross-task difference in output curvature at the TA initialization (right axis). (b) One point per linear layer (TA initialization): norm of the mismatch term in Proposition~\ref{cor:input} versus the measured holdout excess, with rank correlation 0.65.}
\label{fig:app-hetero}
\end{IFAppItem}
\end{figure}

\begin{figure}[!tbp]\IFAppFloatBody
\begin{IFAppItem}[\dimexpr(\linewidth-\columnsep)/2\relax]{figure}
\includegraphics[width=0.96\linewidth]{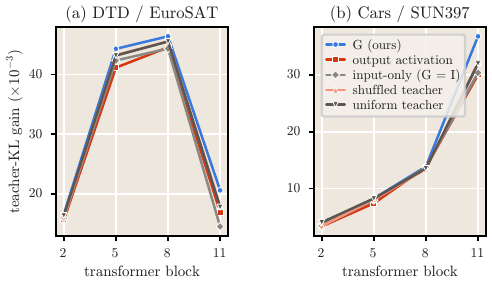}
\caption{Output curvature cannot be replaced by forward statistics. The student, $A$, the experts and the shrinkage strength are fixed, and only the source of the output curvature changes: the original $G$, the second moment of the layer's output activations, input only ($G=I$), a shuffled teacher, and a uniform teacher. The vertical axis is the improvement in holdout teacher--student KL after fitting. ViT-B/32, two task pairs, four blocks.}
\label{fig:app-forward}
\end{IFAppItem}\hfill
\begin{IFAppItem}[\dimexpr(\linewidth-\columnsep)/2\relax]{figure}
\includegraphics[width=0.96\linewidth]{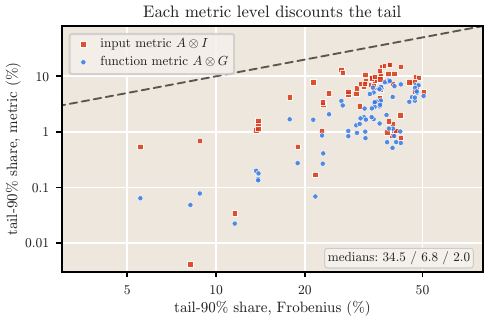}
\caption{Proposition~\ref{prop:app-geometry}. One point per linear layer (TA initialization): share of energy in the trailing 90\% of singular directions of the task sum, under the Frobenius norm (horizontal axis) and under the input metric $A\otimes I$ and the function-space metric $A\otimes G$ (vertical axes); the dashed line is $y=x$. Medians are 34.5\%, 6.8\% and 2.0\%.}
\label{fig:app-tail}
\end{IFAppItem}
\end{figure}

\begin{multicols}{2}[][50pt]

\subsection{Full-Model Updates and Re-estimation}
\IFAppHeading{The exact solution of the layerwise objective (Sec.~\ref{sec:trust})}
\IFAppAnchor\label{sec:app-trust}
\textbf{Under-determination.}
Once the metric is fixed, the optimal solutions of Eq.~\eqref{eq:regression} form the set $X^\star+\ker\mathcal M$ (App.~\ref{sec:appendix-pcg}). Weight components associated with input directions that no task's inputs excite, or with output directions that affect no task's predictions, lie in $\ker\mathcal M$. Eq.~\eqref{eq:regression} places no constraint on these components, so the values the exact solution takes there are determined by the solver's initial point.

\textbf{Closed-form solutions and damping.}
When samples are fewer than dimensions, RegMean's Gram matrix is rank-deficient and uses off-diagonal shrinkage~\cite{jin2023regmean}, a fixed damping independent of the objective. ReForge adds an initialization-centered prior to input-side regression~\cite{li2026reforge}. Bayesian optimization on labeled validation data selects the prior strength and assembly scale offline, using statistics measured once at the experts. IF-Merge sets damping through selection-set KL and re-estimates statistics each round. At an IF endpoint, an exact solve on half the statistics samples gives a layerwise loss of 221 on the other half, compared with 179 for the endpoint itself, reflecting the exact solution's fit to the estimation samples.

\textbf{Connection to TRPO.}
TRPO constructs a surrogate objective at the current policy and lower-bounds the true objective by that surrogate minus a step-dependent KL penalty. It uses the Fisher metric for the direction and a KL constraint with line search for the step size, obtaining monotonic improvement~\cite{schulman2015trpo}. IF-Merge's layerwise objective, $G\otimes A$, and $\omega$ play the corresponding roles of surrogate, metric, and step size. The merging objective is directly measurable on unlabeled selection data, enabling empirical evaluation in place of a penalty bound. K-FAC adjusts damping using the actual-to-predicted reduction ratio~\cite{martens2015kfac}, which Fig.~\ref{fig:a2}(a) measures.

\IFAppHeading{Where the metric is measured (Sec.~\ref{sec:state})}
\IFAppAnchor\label{sec:app-point}
\textbf{Proof of Proposition~\ref{cor:stale}.}
Since $\sum_tA'_tE_t\Gamma'_t=0$, $\nabla Q(X')=\sum_t(A_tE_t\Gamma_t-A'_tE_t\Gamma'_t)$; add and subtract $A'_tE_t\Gamma_t$ and sum over $t$.\qed

\textbf{Measuring at the experts.}
Taking $A'_t,\Gamma'_t$ to be the statistics at the expert $\theta_t$ gives Fisher Merging and MaTS~\cite{matena2022fisher,tam2024mats}; additionally setting $\Gamma'_t$ to the identity gives RegMean, in which case the second term of Eq.~\eqref{eq:stale} is exactly the mismatch term of Proposition~\ref{cor:input}. On an expert network the teacher--student KL has zero gradient, so the output curvature can only be taken from the gradient of the cross-entropy with ground-truth labels. MaTS improves further when it runs one more round on top of the RegMean solution~\cite{tam2024mats}, which is consistent with the measurement-point drift explanation.

\textbf{Reusing statistics from before the update.}
Let $A'_t,\Gamma'_t$ be round-$r$ statistics and the current model be $\theta^{(r+1)}$. Upstream updates change $h_\ell$, downstream updates change $J_\ell$, and prediction changes alter $q-p$. All enter the drift in Eq.~\eqref{eq:stale}. For an exact solution $X$ of the old equations, this drift is its gradient under the new objective, $\Delta\mathcal M[X]-\Delta B$ (Eqs.~\eqref{eq:state-dependence} and~\eqref{eq:app-factor-drift}).

\par\addvspace{8pt}\noindent\begin{IFAppItem}[\linewidth]{figure}
\includegraphics[width=\linewidth]{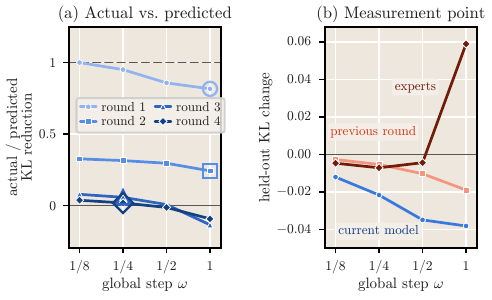}
\caption{Full-model update and source of statistics (CLIP ViT-B/32, eight tasks, TA initialization). (a) Actual-to-predicted reduction ratio, normalized to 1 at $\omega=1/8$ in the first round; hollow markers: the $\omega$ with the lowest $\mathcal L_H$ per round. (b) Change in $\mathcal L_H$ at the same updated model with statistics from the current merged model, the previous round, or the experts (negative: decrease). Definitions: App.~\ref{sec:app-trust}.}
\label{fig:a2}
\end{IFAppItem}\par\addvspace{8pt}
\textbf{Residual of the old candidate in the new equations.}
Omit matrix indices and let $X=X^{(r)}$, $Q_+=Q(\cdot;\theta^{(r+1)})$. The new operator and right-hand side are $\mathcal M_+,B_+$, with changes $\Delta\mathcal M=\mathcal M_+-\mathcal M^{(r)}$ and $\Delta B=B_+-B^{(r)}$. Write the old gradient residual as $R^{(r)}=\mathcal M^{(r)}[X]-B^{(r)}$. Adding and subtracting the old terms in $\mathcal M_+[X]-B_+$ gives
\begin{equation}
\nabla Q_+(X)=R^{(r)}+\Delta\mathcal M[X]-\Delta B.
\label{eq:state-dependence}
\end{equation}
For the exact solution of the old equations, $R^{(r)}=0$, and the gradient of the new objective is just $\Delta\mathcal M[X]-\Delta B$ (Proposition~\ref{cor:stale}). Letting $E_t=X-W_t$, writing each new factor as the old factor plus an increment, and expanding $\mathcal M_+[X]-B_+$ gives
\begin{equation}
\begin{aligned}
\Delta\mathcal M[X]-\Delta B
=\sum_t\big[&
\Delta\widetilde A_t E_t\widetilde G_t^{(r)}\\
&+\widetilde A_t^{(r)}E_t\Delta\widetilde G_t\\
&+\Delta\widetilde A_t E_t\Delta\widetilde G_t\big].
\end{aligned}
\label{eq:app-factor-drift}
\end{equation}
Changes in the statistics enter the new gradient through the remaining expert deviations $E_t$. Since $Q_+$ is a convex quadratic, the exact solution of the old equations remains optimal for the new objective if and only if Eq.~\eqref{eq:app-factor-drift} vanishes.

\IFAppHeading{Full-model updates and step sizes}
\textbf{Reduction ratios in Fig.~\ref{fig:a2}(a).}
Let $\theta_\omega^{(r)}$ combine the candidates in round $r$ at global step size $\omega$. The predicted layerwise reduction is
\[
\begin{aligned}
\Delta Q_r(\omega)=\sum_\ell\big[&Q_\ell(W_\ell^{(r)})\\
&-Q_\ell(W_\ell^{(r)}+\omega(X_\ell^{(r)}-W_\ell^{(r)}))\big].
\end{aligned}
\]
\par\addvspace{8pt}\noindent\begin{IFAppItem}[\linewidth]{table}
\caption{Ratio of the actual reduction to the reduction predicted by the layerwise loss, $\rho(1)/\rho(1/8)$, and the cross-layer coupling ratio (sum of the KL changes from updating each block alone, divided by the KL change from updating all blocks together). ``All neg.'' means the KL rises at every step size, and the recipe accordingly selects $\omega=0$.}
\label{tab:app-trust}
\IFAppTableFont
\begin{tabular*}{\linewidth}{@{\extracolsep{\fill}}lrrrr@{}}
\toprule
& \multicolumn{2}{c}{TA init.} & \multicolumn{2}{c}{Iso-CTS init.}\\
\cmidrule(lr){2-3}\cmidrule(lr){4-5}
Round & $\rho(1)/\rho(\frac18)$ & Coupling & $\rho(1)/\rho(\frac18)$ & Coupling\\
\midrule
1 & 0.82 & 1.96 & 0.30 & 4.54\\
2 & 0.74 & 2.01 & $<0$ & 0.26\\
3 & $<0$ & $-0.43$ & All neg. & 0.42\\
4 & $<0$ & 0.11 & All neg. & 0.42\\
\bottomrule
\end{tabular*}
\end{IFAppItem}\par\addvspace{8pt}
The ratio of the actual holdout KL reduction to the predicted reduction is $\rho_r(\omega)=[\mathcal L_H(\theta^{(r)})-\mathcal L_H(\theta_\omega^{(r)})]/\Delta Q_r(\omega)$. Figure~\ref{fig:a2}(a) reports $\rho_r(\omega)/\rho_1(1/8)$ to cancel the overall scale. Hollow markers indicate the step selected by holdout KL. Table~\ref{tab:app-trust} compares the full-step and $1/8$-step ratios within each round and reports cross-layer coupling.

\end{multicols}

\begin{figure}[!tbp]\IFAppFloatBody
\begin{IFAppItem}[\dimexpr(\linewidth-\columnsep)/2\relax]{figure}
\includegraphics[width=\linewidth]{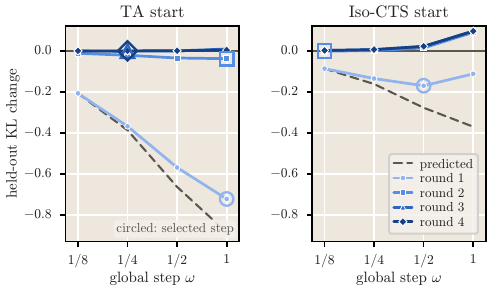}
\caption{Holdout teacher--student KL versus global step size for the two initializations. Dashed lines are the predictions of the layerwise loss (aligned at $\omega=1/8$); large hollow markers are the step sizes selected in each round. From the Iso-CTS initialization, a full step lowers holdout KL in round 1 and raises it from round 2 onward.}
\label{fig:app-main2}
\end{IFAppItem}\hfill
\begin{IFAppItem}[\dimexpr(\linewidth-\columnsep)/2\relax]{figure}
\includegraphics[width=\linewidth]{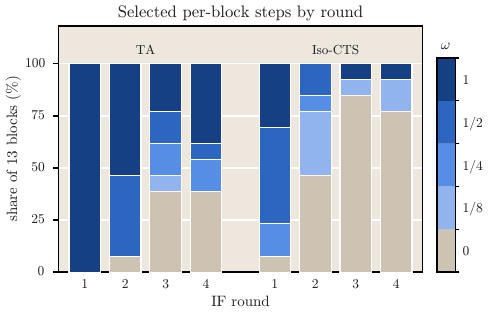}
\caption{Distribution of the step sizes selected by holdout KL for the 13 blocks in each round of the full runs; beige denotes a zero step. From the Iso-CTS initialization, 77\%--85\% of blocks select a zero step in rounds 3 and 4.}
\label{fig:app-steps}
\end{IFAppItem}
\end{figure}

\begin{multicols}{2}[][50pt]

\begin{figure}[!tbp]\IFAppFloatBody
\begin{IFAppItem}[\dimexpr(\linewidth-\columnsep)/2\relax]{table}
\caption{Changing only the source of statistics at the same model state (CLIP ViT-B/32, eight tasks, TA initialization). Holdout KL at the start of each round is 0.982, 0.260, 0.217 and 0.212. Top: excess (\%) of the holdout layerwise loss over the default candidate, summed over all matrices. Bottom: largest holdout KL reduction ($\times10^{-3}$); a negative value means every step size increases the KL, and the entry is the smallest increase. $\star$ and $\dagger$ mark the highest and second-highest entries in each column of the bottom half.}
\label{tab:app-stale}
\IFAppTableFont
\begin{tabular*}{\linewidth}{@{\extracolsep{\fill}}lrrrr@{}}
\toprule
Statistics source & \shortstack{Round\\1} & \shortstack{Round\\2} & \shortstack{Round\\3} & \shortstack{Round\\4}\\
\midrule
\multicolumn{5}{@{}l}{Holdout layerwise loss excess (\%)}\\
Current model (default) & 0 & 0 & 0 & 0\\
At the experts & 228 & 63 & 46 & 42\\
Round 1, $A$ and $G$ & -- & 56 & 46 & 44\\
Round-1 $A$, current $G$ & -- & 37 & 37 & 36\\
Current $A$, round-1 $G$ & -- & 19 & 8 & 10\\
\midrule
\multicolumn{5}{@{}l}{Largest holdout KL reduction ($\times10^{-3}$)}\\
Current model (default) & $721.9^{\star}$ & $38.1^{\dagger}$ & $1.6^{\dagger}$ & 0.3\\
At the experts & $623.8^{\dagger}$ & 7.1 & $-3.4$ & $-4.8$\\
Round 1, $A$ and $G$ & -- & 19.0 & 1.4 & $1.2^{\dagger}$\\
Round-1 $A$, current $G$ & -- & 19.7 & $-0.1$ & $-0.9$\\
Current $A$, round-1 $G$ & -- & $42.3^{\star}$ & $7.6^{\star}$ & $5.6^{\star}$\\
\bottomrule
\end{tabular*}
\end{IFAppItem}\hfill
\begin{IFAppItem}[\dimexpr(\linewidth-\columnsep)/2\relax]{figure}
\includegraphics[width=\linewidth]{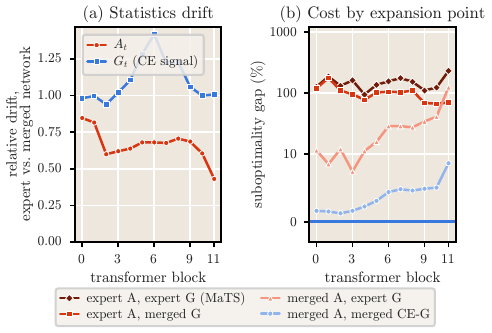}
\caption{Proposition~\ref{cor:stale}: measuring statistics at the experts (TA initialization, 128 + 128 images, 300 PCG steps). (a) Relative difference in $A_t$ and in the second moment of the cross-entropy gradient for the same task, between the expert network and the current merged model (averaged over tasks, then median per block); at the experts the teacher--student KL gradient is nearly zero (trace ratio $0.003$). (b) Holdout excess of two-sided solutions from four statistics sources over the two-sided solution with merged-model statistics: both sides at the experts, $+232\%$; only $A$ from the experts, $+158\%$; only the output curvature from the experts, $+40\%$; both sides at the merged model but with output curvature from the cross-entropy signal, $+2.9\%$ (summed over the whole network).}
\label{fig:app-drift}
\end{IFAppItem}
\end{figure}

\IFAppHeading{Metric measurement points and same-state comparisons}
\textbf{Changing only the source of statistics at a fixed state.}
We run eight-task ViT-B/32 from TA with 256 statistics and 256 selection images per task, 100 PCG steps, and current-weight warm starts. Table~\ref{tab:app-stale} keeps each round's model fixed and varies the source of one or both statistics factors, using the current model, the round-1 model, or the experts. Layerwise loss uses statistics independently estimated on the selection images. For each candidate, we report the largest holdout KL reduction over global steps $\omega\in\{\tfrac18,\tfrac14,\tfrac12,1\}$.

\end{multicols}

\begin{multicols}{2}[][50pt]

At a fixed model, expert statistics give a substantial KL reduction in the first round. From round 3 on, KL rises at every tested nonzero step. In round 2, reusing both first-round factors gives about half the reduction of joint re-estimation. In this eight-task trajectory, updating the input statistics accounts for most of the effect: retaining only the first-round $G$ gives the largest holdout KL reduction in rounds 2--4. Figure~\ref{fig:app-drift} compares the expert and merged-model measurement points at the TA initialization. Table~\ref{tab:ablation-seed-zero} reports the endpoints over the full trajectories.

\end{multicols}

\begin{figure}[t]\IFAppFloatBody
\begin{IFAppItem}{figure}
\includegraphics[width=\linewidth]{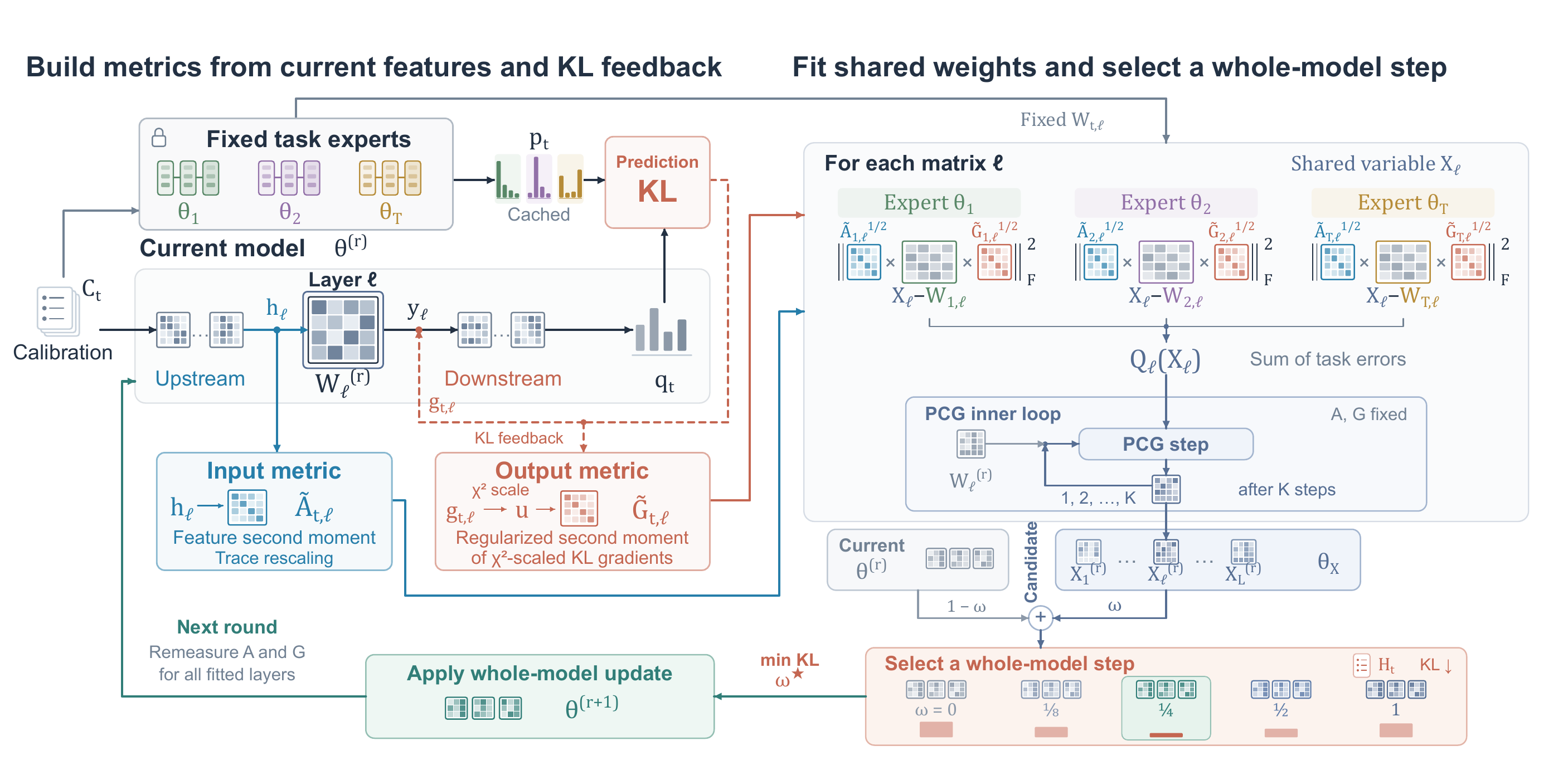}
\caption{Two-sided fitting and network-level iteration in IF-Merge. Local inputs and teacher--student KL feedback at the current model define the two metrics. Each matrix fits all experts jointly under fixed statistics (Joint CG), with candidates sharing one model state. The independent selection sets $H_t$ evaluate network-level updates and determine step sizes, including a zero step that retains current parameters. Both factors are re-estimated after acceptance.}
\label{fig:method}
\end{IFAppItem}
\end{figure}

\begin{multicols}{2}[][145pt]

\section{Implementation Details for Sec.~\ref{sec:method}}
\IFAppAnchor\label{sec:implementation}

\subsection{Constructing the Fitting Metric}
\IFAppAnchor\label{sec:app-G}
\IFAppAnchor\label{sec:fisher-retention}
\IFAppAnchor\label{sec:appendix-fisher}
\textbf{Fisher dual norm of the residual.}
At one prediction position with a full distribution, let $e=q-p$, $D_q=\operatorname{diag}(q)$, and $F(q)=D_q-qq^\top$. For $q_c>0$, $a^\top F(q)a$ is the variance of $a_c$ under $q$, so $F(q)$ is positive semidefinite with null space $\operatorname{span}\{\mathbf 1\}$. Since $\mathbf 1^\top e=0$, $F(q)D_q^{-1}e=e$. Thus $D_q^{-1}e$ and the Moore--Penrose solution $F(q)^\dagger e$ differ only by a null-space vector, giving
\begin{equation}
d_t=e^\top D_q^{-1}e=e^\top F(q)^\dagger e.
\label{eq:app-fisher-dual}
\end{equation}
For any local output direction $v$, set $a=Jv$ and $\mu=q^\top a$. Using $a^\top e=\sum_c e_c(a_c-\mu)$ and the weighted Cauchy--Schwarz inequality,
\[
(a^\top e)^2
\leq (e^\top D_q^{-1}e)
\sum_c q_c(a_c-\mu)^2
=d_t\,a^\top F(q)a.
\]
Consequently, the outer product of $u=-J^\top e/\sqrt{d_t+\varepsilon}$ in Eq.~\eqref{eq:output-moment} satisfies
\begin{equation}
0\preceq uu^\top
\preceq \frac{d_t}{d_t+\varepsilon}\,J^\top F(q)J.
\label{eq:app-fisher-bound}
\end{equation}
For $Y\sim q$, the logit score is $\nabla_z\log q_Y=\mathbf e_Y-q$, with one-hot vector $\mathbf e_Y$. Its second moment is the predictive Fisher $F(q)$, mapped to local output space by $J^\top F(q)J$. Eq.~\eqref{eq:app-fisher-bound} bounds the residual-induced feedback outer product at a single position before matrix-level normalization and shrinkage.

\textbf{Fisher projection identity.}
For one sample, let $q=q_t$, let $v$ be a layer-output direction, and write its centered logit change as $\delta z^\circ=Jv-\mathbb E_q[Jv]\mathbf 1$. Define the teacher--student disagreement $s_c=(q_c-p_c)/q_c$ and inner product $\langle a,b\rangle_q=\sum_c q_c a_c b_c$. Since $\mathbb E_q[s]=0$, $d_t=\|s\|_q^2$ and $u^\top v=-\langle\delta z^\circ,s\rangle_q/\sqrt{d_t+\varepsilon}$, while $v^\top J^\top F(q)Jv=\|\delta z^\circ\|_q^2$. For the weighted orthogonal projection $\Pi_s^q$ onto $\operatorname{span}(s)$ and $d_t>0$,
\begin{equation}
\begin{aligned}
v^\top uu^\top v
&=\frac{\langle\delta z^\circ,s\rangle_q^2}{d_t+\varepsilon}
=\frac{d_t}{d_t+\varepsilon}\|\Pi_s^q\delta z^\circ\|_q^2\\
&=\frac{d_t}{d_t+\varepsilon}\cos_q^2(\delta z^\circ,s)\;v^\top J^\top F(q)Jv .
\end{aligned}
\label{eq:app-fisher-projection}
\end{equation}
Directions orthogonal to the disagreement have zero cost. Under perfect alignment, $\varepsilon\to0$ recovers the full directional Fisher cost. The norm-decreasing projection gives the per-sample positive semidefinite ordering. Averaging yields $0\preceq G_{t,\ell}\preceq\Gamma_{t,\ell}$ before normalization and shrinkage (Eq.~\eqref{eq:app-fisher-bound}). Thus $G_t$ retains the component of $\Gamma_t$ along disagreement directions, with a quadratic form equal to the squared normalized first-order KL change. Omitting chi-square normalization multiplies the upper bound by $d_t$, removing the guarantee that $G$ is a conservative curvature approximation.

\textbf{Curvature retention along relevant merge directions.}
Fix a matrix $\ell$ and take a local output subspace $\mathcal V_t$ for task $t$. Whenever the denominator is positive, the ratio $v^\top G_{t,\ell}v/(v^\top\Gamma_{t,\ell}v)$ is the average of the retained fraction in Eq.~\eqref{eq:app-fisher-projection}, weighted by the per-sample Fisher cost. If these subspaces admit a common lower bound $\rho>0$ across tasks, then
\[
\rho\,v^\top\Gamma_{t,\ell}v
\le v^\top G_{t,\ell}v
\le v^\top\Gamma_{t,\ell}v,\qquad v\in\mathcal V_t .
\]
If, for every $X$ in the candidate set, the output directions corresponding to the rows of $A_{t,\ell}^{1/2}(X-W_{t,\ell})$ all lie in $\mathcal V_t$, then applying this bound row by row and summing over tasks gives
\begin{equation}
\rho Q_{\Gamma,\ell}(X)\le Q_{G,\ell}(X)\le Q_{\Gamma,\ell}(X),
\label{eq:app-curvature-retention}
\end{equation}
where $Q_{\Gamma,\ell}$ is Eq.~\eqref{eq:regression} and $Q_{G,\ell}$ replaces $\Gamma$ there with the raw $G$. For the minimizers $X_G^\star,X_\Gamma^\star$ over the same candidate set, Eq.~\eqref{eq:app-curvature-retention} implies $Q_{\Gamma,\ell}(X_G^\star)\le\rho^{-1}Q_{\Gamma,\ell}(X_\Gamma^\star)$. Whether $\rho$ is positive depends on the alignment within the specified subspaces. At a fixed model state, measuring $Q_{G,\ell}(X)/Q_{\Gamma,\ell}(X)$ along the same set of actual candidates estimates the curvature retained for those candidates.

\textbf{Scale and shrinkage of the statistics.}
The main configuration holds the normalization denominator fixed during backpropagation and uses $\varepsilon=10^{-8}$. Let $s(M)=\operatorname{tr}(M)/d$ be the mean diagonal entry of a $d\times d$ matrix. Active statistics are processed as
\begin{equation}
\begin{aligned}
\widetilde A_{t,\ell}&=A_{t,\ell}/s(A_{t,\ell}),\\
\widetilde G_{t,\ell}
&=(1-\lambda_{t,\ell})G_{t,\ell}/s(G_{t,\ell})+\lambda_{t,\ell}I.
\end{aligned}
\label{eq:shrinkage}
\end{equation}
The input-side shrinkage coefficient is zero. On the output side, a Ledoit--Wolf shrinkage coefficient is estimated per task and per matrix. Let $u_i$ be the collected output feedback vectors and $M=n^{-1}\sum_i u_i u_i^\top$. Expanding the square and substituting $\sum_i u_i u_i^\top=nM$ gives
\[
\sum_i\|u_i u_i^\top-M\|_F^2
=\sum_i\|u_i\|_2^4-n\|M\|_F^2.
\]
The implementation divides the left-hand side by $n^2d$ to estimate noise and uses $\|M-s(M)I\|_F^2/d$ for the distance to the shrinkage target. Their ratio is clipped to $[0,1]$, with $\lambda=1$ for fewer than two samples or zero target distance. The estimator uses uncentered second moments. Factors with a non-finite mean diagonal or absolute mean diagonal at most $10^{-30}$ are zeroed. A matrix retains its current weights if its output curvature is inactive for all tasks.

\subsection{Solving and Selecting Model Updates}
\IFAppAnchor\label{sec:appendix-pcg}

\textbf{Convexity, consistency, and uniqueness.}
Fix the statistics of the current round and drop the layer and round indices. Let $L_t[V]=\widetilde A_t^{1/2}V\widetilde G_t^{1/2}$. Differentiating Eq.~\eqref{eq:regression} gives
\[
\begin{aligned}
\nabla Q(X)&=\sum_t L_t^*L_t[X-W_t]=\mathcal M[X]-B,\\
\mathcal M&=\sum_t L_t^*L_t,\qquad
B=\sum_t L_t^*L_t[W_t],
\end{aligned}
\]
where $L_t^*$ is the adjoint with respect to the Frobenius inner product. Since $\langle V,\mathcal M[V]\rangle_F=\sum_t\|L_t[V]\|_F^2$, $\mathcal M$ is self-adjoint and positive semidefinite. If $V\in\ker\mathcal M$, then $L_t[V]=0$ for all $t$, and hence $\langle V,B\rangle_F=\sum_t\langle L_t[V],L_t[W_t]\rangle_F=0$. Thus $B$ lies in the range of $\mathcal M$, and Eq.~\eqref{eq:normal} remains consistent even when the operator is singular. For any solution $X_*$, expanding the squares in $Z=X-X_*$ makes the linear term $\langle Z,\mathcal M[X_*]-B\rangle_F$ vanish, so
\[
Q(X)-Q(X_*)=\tfrac12\sum_t\|L_t[Z]\|_F^2.
\]
All minimizers form $X_*+\ker\mathcal M$, and uniqueness holds exactly when $\ker\mathcal M=\{0\}$. With fixed statistics, the total objective separates over disjoint parameter matrices, enabling independent solves.

Suppose common orthonormal bases $U_A$ and $U_G$ diagonalize all $\widetilde A_t$ and $\widetilde G_t$, respectively, with eigenvalues $a_{t,i}$ and $g_{t,j}$. Set $Y=U_A^\top X U_G$ and $Z_t=U_A^\top W_t U_G$. The normal equations become $\sum_t a_{t,i}g_{t,j}(Y_{ij}-(Z_t)_{ij})=0$ entrywise. For $\sum_t a_{t,i}g_{t,j}>0$,
\[
Y_{ij}^*=\frac{\sum_t a_{t,i}g_{t,j}(Z_t)_{ij}}{\sum_t a_{t,i}g_{t,j}}.
\]
When the denominator is zero, the coordinate is left free by the current round's proxy objective.

\textbf{Dependence of exact PCG on its initial guess.}
After column-wise vectorization, let $K=\sum_t\widetilde G_t\otimes\widetilde A_t$, $b=\operatorname{vec}(B)$, and $x_0=\operatorname{vec}(W^{(r)})$. The default diagonal preconditioner $P$ has diagonal entries
\[
p_{ij}=\max\!\left\{10^{-20},
\sum_t(\widetilde A_t)_{ii}(\widetilde G_t)_{jj}\right\},
\]
where $(i,j)$ indexes the parameter coordinates before vectorization, and preconditioning multiplies by $P^{-1}$. For a fixed positive definite $P$, set $z=P^{1/2}(x-x_0)$; then $Kx=b$ is equivalent to
\[
\widehat Kz=\widehat b,\quad
\widehat K=P^{-1/2}KP^{-1/2},\quad
\widehat b=P^{-1/2}(b-Kx_0).
\]
Consistency places $\widehat b$ in the range of $\widehat K$. Symmetrically preconditioned CG starts at $z=0$, so its Krylov space, spanned by $\widehat b,\widehat K\widehat b,\ldots$, lies in this range. The operator is positive definite there. In exact arithmetic, its nonzero conjugate search directions are linearly independent. Within $\operatorname{rank}(\widehat K)$ steps, the residual belongs to the range and is orthogonal to the spanned range, hence vanishes. Other solutions add orthogonal null-space components, so the range solution has minimum Euclidean norm. Mapping back to $x$, fully solved PCG returns
\[
x_*=\arg\min_{Kx=b}(x-x_0)^\top P(x-x_0).
\]
A finite number of iterations only seeks an approximate solution within the corresponding Krylov subspace.

\textbf{Implementation and cost.}
The main configuration initializes at the current weights, runs at most $100$ iterations, and monitors the relative size of the recursively updated residual,
\begin{equation}
\frac{\|B-\mathcal M[X]\|_F}{\max(\|B\|_F,10^{-30})}\leq 10^{-6}.
\label{eq:cg-tolerance}
\end{equation}
The solver also returns an approximate solution at the iteration limit or when a near-zero inner-product safeguard triggers. ~\ref{sec:evidence-details}. Each operator application computes $AV$ then $(AV)G$ at cost $\mathcal O(Td_{\rm in}d_{\rm out}(d_{\rm in}+d_{\rm out}))$. Expert predictions are cached. Each round collects statistics, solves matrices, and performs network-level step selection.

\IFAppHeading{Accepted step size, step selection, and termination}
\IFAppAnchor\label{sec:appendix-acceptance}

\textbf{The weights actually accepted.}
Let $W^+=W^{(r+1)}$. The gradient of the new objective is affine, so $\nabla Q_+(W^+)-\nabla Q_+(X)=\mathcal M_+[W^+-X]$. Substituting Eq.~\eqref{eq:state-dependence} gives
\begin{equation}
\begin{aligned}
\nabla Q_+(W^+)={}&R^{(r)}+\Delta\mathcal M[X]-\Delta B\\
&+\mathcal M_+[W^+-X].
\end{aligned}
\label{eq:accepted-residual}
\end{equation}
The terms represent the old equations' solver residual, statistical re-estimation, and the accepted step size. Under Eq.~\eqref{eq:interpolation}, the last term is $(1-\omega^{(r)})\mathcal M_+[W^{(r)}-X]$. Partial acceptance can retain this term even with fixed statistics and an exact solve.

\textbf{Monotonicity of step selection.}
Let $\mathcal S_H$ be the deterministic network-level score on the fixed selection set, defined for each architecture in Sec.~\ref{sec:appendix-architectures}. The global step candidates include zero, representing the current state, so the selected score is at most $\mathcal S_H(\theta^{(r)})$. Each blockwise refinement fixes the other blocks and retains the block's current step size among its candidates, preserving a non-increasing score. Hence
\[
\mathcal S_H(\theta^{(r+1)})\leq\mathcal S_H(\theta^{(r)}).
\]
If all final step sizes are zero, the enumerated candidates provide no lower score on $H$. CLIP and T5 compare the initial and accepted states, returning the lowest-scoring state and favoring the earlier round on ties.

\textbf{Relative update and termination.}
Let $\mathcal U_r$ be the set of matrices used in the current round's termination test, and define
\begin{equation}
\delta_r=
\left[
\frac{\sum_{\ell\in\mathcal U_r}
\|W_\ell^{(r+1)}-W_\ell^{(r)}\|_F^2}
{\max\!\left(\sum_{\ell\in\mathcal U_r}\|W_\ell^{(r)}\|_F^2,10^{-30}\right)}
\right]^{1/2}.
\label{eq:relative-update}
\end{equation}
The main configuration stops when all final step sizes are zero, when $\delta_r<10^{-8}$, or when the four-round budget is reached. CLIP accumulates over the candidate matrices with their final block-level coefficients, and T5 accumulates over the current round's candidate matrices.

\subsection{Adapting IF-Merge to CLIP and T5}
\IFAppAnchor\label{sec:appendix-architectures}

\textbf{Full classification distributions in CLIP.}
Each image has one classification distribution. The selection score averages KL within tasks, then equally across tasks. Statistics accumulate over matrix-use positions, with visual tokens sharing the image's backpropagation normalization scale. Before collection, packed QKV matrices are split into Q, K, and V projections. Blockwise step selection shares a coefficient within each block. Parameter-structure analyses separately specify the original checkpoint layout.

\textbf{Per-prediction-position normalization in T5.}
On the set $\mathcal V(x)$ of valid positions of the expert-generated answer, teacher forcing is applied with the same prefix. Let $z_i$, $e_i=q_i-p_i$, and $d_i$ be the logits, teacher--student residual, and chi-square scale at prediction position $i$. The statistics backpropagate $\sum_{i\in\mathcal V(x)}D_{\mathrm{KL}}(p_i\|q_i)/\sqrt{d_i+\varepsilon}$, with every denominator held fixed during backpropagation. Writing $J_{i;\ell,j}=\partial z_i/\partial y_{\ell,j}$ for the Jacobian from one use of a matrix to that prediction position, the chain rule gives
\begin{equation}
u_{\ell,j}
=-\sum_{i\in\mathcal V(x)}
\frac{J_{i;\ell,j}^\top e_i}{\sqrt{d_i+\varepsilon}}.
\label{eq:app-token-feedback}
\end{equation}
An encoder position can aggregate feedback from several decoder prediction positions. We accumulate $hh^\top$ and $uu^\top$ over valid encoder or decoder positions, using encoder masks for cross-attention K and V projections. Gradient outer products cancel the overall sign. Encoder and decoder input embeddings remain shared. The separate vocabulary output head uses input-side fitting with $G=I$ by default and may be frozen. Selection averages raw KL over valid prediction positions within each task, then equally across tasks.

\end{multicols}

\begin{multicols}{2}[][50pt]

\section{Supplementary Experiments and Analyses}
\IFAppAnchor\label{sec:evidence-details}

\subsection{Detailed Experimental Settings}
\IFAppAnchor\label{sec:planned-controls}
Appendix~\ref{sec:task-results} reports main-result details by backbone, task set, initialization, and calibration protocol. In the main CLIP experiments, IF-Merge uses QuickGELU and selects steps and rounds by holdout teacher KL and measures independent diagnostic KL on separate validation images. The Flan-T5 tables give the task metrics and calibration protocols.

\textbf{CLIP MTL reference.}
We re-evaluate MTL checkpoints on the same CLIP test sets with the same classification heads as the merging methods in Tab.~\ref{tab:clip-main}. Our checkpoints use 3,000 steps of joint training on labeled data.

\end{multicols}

\begin{figure}[!tbp]\IFAppFloatBody
\begin{IFAppItem}{table}
\caption{Additional jointly trained CLIP references used in Tab.~\ref{tab:clip-main}. Training starts from pretrained weights with task-balanced labeled sampling; accuracy (\%) uses the same test sets and classification heads as the merging comparison.}
\label{tab:mtl-reference-details}
\IFAppTableFont
\begin{tabular*}{\linewidth}{@{\extracolsep{\fill}}lrrrr@{}}
\toprule
Backbone & Tasks & Accuracy (\%) & Steps & Seed\\
\midrule
ViT-B/32 & 14 & 88.28 & 3,000 & 0\\
ViT-B/32 & 20 & 88.35 & 3,000 & 0\\
ViT-B/16 & 8 & 91.94 & 3,000 & 0\\
ViT-B/16 & 14 & 90.40 & 3,000 & 0\\
ViT-B/16 & 20 & 90.58 & 3,000 & 0\\
ViT-L/14 & 14 & 92.59 & 3,000 & 0\\
ViT-L/14 & 20 & 93.13 & 3,000 & 0\\
\bottomrule
\end{tabular*}
\end{IFAppItem}
\end{figure}

\begin{multicols}{2}[][50pt]
\subsection{Full and Additional Main Results}
\IFAppAnchor\label{sec:task-results}

\IFAppHeading{CLIP calibration reproducibility, matched-initialization method comparison, and distillation}
Tab.~\ref{tab:clip-calibration-seeds} reports results for three calibration seeds. Tab.~\ref{tab:clip-refinement-full} gives the matched-initialization comparison of four post-merging optimization methods, and Tab.~\ref{tab:clip-additional-starts} adds results when continuing from other merged models.

Tab.~\ref{tab:clip-refinement-seeds} adds all 24 completed IF-Merge/ReForge seed triples; Tab.~\ref{tab:clip-kd-seeds} reports the raw paired KD records. The initializations and each method\textquotesingle s original data budget remain fixed within a comparison.

\end{multicols}

\begin{figure}[!tbp]\IFAppFloatBody
\begin{IFAppItem}{table}
\caption{Macro-averaged test accuracy (\%) of CLIP under three calibration seeds. Each seed redraws the statistics set and the step-selection set, while the experts, initializations, budget, and test set are fixed. The last row of each group gives the mean and sample standard deviation.}
\label{tab:clip-calibration-seeds}
\IFAppTableFont
\setlength{\tabcolsep}{1.75pt}
\begin{tabular*}{\linewidth}{@{\extracolsep{\fill}}l*{9}{r}@{}}
\toprule
 & \multicolumn{3}{c}{ViT-B/32} & \multicolumn{3}{c}{ViT-B/16} & \multicolumn{3}{c}{ViT-L/14}\\
\cmidrule(lr){2-4}\cmidrule(lr){5-7}\cmidrule(lr){8-10}
Calibration seed & 8 & 14 & 20 & 8 & 14 & 20 & 8 & 14 & 20\\
\midrule
\multicolumn{10}{@{}l}{\textbf{WA}}\\
0 & 87.02 & 84.56 & 84.55 & 89.24 & 86.97 & 86.51 & 92.02 & 90.13 & 90.01\\
1 & 87.02 & 84.39 & 84.57 & 89.50 & 86.98 & 86.30 & 92.08 & 90.11 & 90.00\\
2 & 86.95 & 84.42 & 84.43 & 89.39 & 86.97 & 86.39 & 92.03 & 90.14 & 90.04\\
Mean $\pm$ std. & \IFAppScore{87.00}{0.04} & \IFAppScore{84.46}{0.09} & \IFAppScore{84.51}{0.08} & \IFAppScore{89.38}{0.13} & \IFAppScore{86.97}{0.00} & \IFAppScore{86.40}{0.10} & \IFAppScore{92.04}{0.03} & \IFAppScore{90.13}{0.02} & \IFAppScore{90.02}{0.02}\\
\addlinespace[2pt]
\multicolumn{10}{@{}l}{\textbf{TA}}\\
0 & 86.95 & 84.51 & 84.56 & 89.28 & 86.90 & 86.46 & 92.04 & 90.07 & 90.02\\
1 & 86.96 & 84.37 & 84.62 & 89.41 & 87.09 & 86.39 & 92.05 & 90.04 & 90.11\\
2 & 86.97 & 84.44 & 84.40 & 89.47 & 86.88 & 86.50 & 92.09 & 90.12 & 89.92\\
Mean $\pm$ std. & \IFAppScore{86.96}{0.01} & \IFAppScore{84.44}{0.07} & \IFAppScore{84.53}{0.11} & \IFAppScore{89.38}{0.10} & \IFAppScore{86.96}{0.11} & \IFAppScore{86.45}{0.06} & \IFAppScore{92.06}{0.03} & \IFAppScore{90.08}{0.04} & \IFAppScore{90.02}{0.10}\\
\addlinespace[2pt]
\multicolumn{10}{@{}l}{\textbf{Iso-CTS}}\\
0 & 88.72 & 86.11 & 85.54 & 91.33 & 88.83 & 88.25 & 93.73 & 91.87 & 91.98\\
1 & 88.89 & 86.02 & 85.58 & 91.44 & 88.83 & 88.37 & 93.77 & 91.84 & 91.86\\
2 & 88.81 & 85.93 & 85.72 & 91.43 & 88.59 & 88.25 & 93.75 & 91.89 & 91.92\\
Mean $\pm$ std. & \IFAppScore{88.81}{0.08} & \IFAppScore{86.02}{0.09} & \IFAppScore{85.62}{0.09} & \IFAppScore{91.40}{0.06} & \IFAppScore{88.75}{0.14} & \IFAppScore{88.29}{0.07} & \IFAppScore{93.75}{0.02} & \IFAppScore{91.87}{0.03} & \IFAppScore{91.92}{0.06}\\
\bottomrule
\end{tabular*}
\end{IFAppItem}
\end{figure}

\begin{multicols}{2}[][50pt]

\textbf{Expert-gap recovery.} Using three-seed means, we divide the IF-Merge gain by the accuracy gap from the initialization to the individual experts for each configuration and then average with equal weight over the nine configurations; WA and Iso-CTS recover about 82\% and 64\% of the initial expert gap, respectively.
Additional weight-space baselines reach 69.59\% and 75.32\% for DARE on eight-task ViT-B/32 and ViT-B/16, respectively, and 74.41\% for Consensus on eight-task ViT-B/32.

\end{multicols}

\begin{figure}[!tbp]\IFAppFloatBody
\begin{IFAppItem}{table}
\caption{Macro-averaged test accuracy of the CLIP matched-initialization method comparison (\%, calibration seed 0). All rows in a column share the initialization shown; TSV and CTS denote TSV-M and Iso-CTS. Light blue marks IF-Merge; bold and underline mark the best and second-best endpoint score in each column. ReForge denotes our reproduction. For ViT-B/32 with twenty tasks, WA and TA share the same initial weights.}
\label{tab:clip-refinement-full}
\scriptsize
\setlength{\tabcolsep}{0.75pt}
\begin{NiceTabularX}{\linewidth}{l*{18}{X[r]}}
\CodeBefore
  \rowcolor{IFMainOurs}{7}
\Body
\toprule
 & \multicolumn{6}{c}{ViT-B/32, 8 tasks} & \multicolumn{6}{c}{ViT-B/32, 20 tasks} & \multicolumn{6}{c}{ViT-B/16, 8 tasks}\\
\cmidrule(lr){2-7}\cmidrule(lr){8-13}\cmidrule(lr){14-19}
Method & WA & TA & TIES & TSV & WUDI & CTS & WA & TA & TIES & TSV & WUDI & CTS & WA & TA & TIES & TSV & WUDI & CTS\\
\midrule
Initialization & 65.49 & 69.98 & 72.40 & 83.72 & 84.66 & 83.40 & 60.80 & 60.81 & 63.02 & 76.57 & 69.03 & 77.28 & 71.81 & 75.63 & 77.60 & 87.15 & 87.51 & 89.04\\
\midrule
+ LiNeS & 73.29 & 73.04 & 75.29 & 84.80 & 85.71 & 85.25 & 62.57 & 62.53 & 64.95 & 78.56 & 73.25 & 79.55 & 77.34 & 76.88 & 78.94 & 87.98 & 88.68 & 89.75\\
+ SVC & 82.31 & 81.19 & 81.95 & 84.61 & 85.11 & 84.47 & 71.01 & 68.00 & 70.65 & 76.94 & 74.92 & 77.46 & 86.57 & 86.27 & 86.60 & 88.22 & 88.19 & 89.13\\
+ ReForge & \second{84.70} & \second{86.02} & \second{85.42} & \second{87.39} & \second{87.85} & \second{87.72} & \second{78.06} & \second{80.57} & \second{80.86} & \second{83.13} & \second{83.21} & \second{82.98} & \second{87.60} & \second{88.42} & \second{88.06} & \second{90.05} & \best{90.53} & \second{90.34}\\
\textbf{+ IF-Merge} & \best{87.02} & \best{86.95} & \best{87.11} & \best{87.80} & \best{88.01} & \best{88.72} & \best{84.55} & \best{84.56} & \best{84.47} & \best{84.88} & \best{84.65} & \best{85.54} & \best{89.24} & \best{89.28} & \best{89.41} & \best{90.25} & \second{90.52} & \best{91.33}\\
\bottomrule
\end{NiceTabularX}
\end{IFAppItem}
\end{figure}

\begin{figure}[!tbp]\IFAppFloatBody
\begin{IFAppItem}{table}
\caption{Matched-initialization IF-Merge / ReForge accuracy (\%) for seeds 0--2. Each seed column lists IF-Merge / ReForge. The last three columns give means and sample SDs; $\Delta$ is the within-seed difference, summarized across seeds. Bold and underline identify the higher method mean.}
\label{tab:clip-refinement-seeds}
\IFAppTableFont\renewcommand{\arraystretch}{0.98}
\begin{tabular*}{\linewidth}{@{\extracolsep{\fill}}llrrrrrr@{}}
\toprule
Config. & Init. & Seed 0 & Seed 1 & Seed 2 & IF-Merge & ReForge & $\Delta$\\
\midrule
B/32$\cdot$8 & WA & 87.02 / 84.70 & 87.02 / 84.47 & 86.95 / 84.64 & \IFAppScore{\best{87.00}}{0.04} & \IFAppScore{84.60}{0.12} & \IFAppScore{+2.39}{0.14}\\
B/32$\cdot$8 & TA & 86.95 / 86.02 & 86.96 / 85.90 & 86.97 / 85.58 & \IFAppScore{\best{86.96}}{0.01} & \IFAppScore{85.83}{0.23} & \IFAppScore{+1.13}{0.24}\\
B/32$\cdot$8 & TIES & 87.11 / 85.42 & 87.07 / 86.14 & 86.87 / 86.20 & \IFAppScore{\best{87.02}}{0.13} & \IFAppScore{85.92}{0.43} & \IFAppScore{+1.10}{0.53}\\
B/32$\cdot$8 & TSV-M & 87.80 / 87.39 & 87.99 / 87.46 & 87.69 / 87.35 & \IFAppScore{\best{87.83}}{0.15} & \IFAppScore{87.40}{0.06} & \IFAppScore{+0.43}{0.10}\\
B/32$\cdot$8 & WUDI & 88.01 / 87.85 & 88.09 / 88.19 & 87.81 / 88.00 & \IFAppScore{87.97}{0.14} & \IFAppScore{\best{88.01}}{0.17} & \IFAppScore{-0.04}{0.18}\\
B/32$\cdot$8 & Iso-CTS & 88.72 / 87.72 & 88.89 / 87.49 & 88.81 / 87.53 & \IFAppScore{\best{88.81}}{0.08} & \IFAppScore{87.58}{0.12} & \IFAppScore{+1.23}{0.21}\\
\addlinespace[3pt]
B/32$\cdot$14 & WA & 84.56 / 80.23 & 84.39 / 80.00 & 84.42 / 80.19 & \IFAppScore{\best{84.46}}{0.09} & \IFAppScore{80.14}{0.12} & \IFAppScore{+4.32}{0.08}\\
B/32$\cdot$14 & TA & 84.51 / 83.19 & 84.37 / 82.37 & 84.44 / 82.70 & \IFAppScore{\best{84.44}}{0.07} & \IFAppScore{82.75}{0.41} & \IFAppScore{+1.69}{0.34}\\
B/32$\cdot$14 & TIES & 84.59 / 82.98 & 84.50 / 82.54 & 84.43 / 82.91 & \IFAppScore{\best{84.51}}{0.08} & \IFAppScore{82.81}{0.24} & \IFAppScore{+1.70}{0.23}\\
B/32$\cdot$14 & TSV-M & 85.03 / 84.06 & 85.09 / 84.16 & 85.09 / 84.11 & \IFAppScore{\best{85.07}}{0.03} & \IFAppScore{84.11}{0.05} & \IFAppScore{+0.96}{0.03}\\
B/32$\cdot$14 & WUDI & 85.04 / 84.47 & 85.12 / 84.83 & 85.00 / 84.99 & \IFAppScore{\best{85.05}}{0.06} & \IFAppScore{84.76}{0.27} & \IFAppScore{+0.29}{0.28}\\
B/32$\cdot$14 & Iso-CTS & 86.11 / 84.04 & 86.02 / 84.41 & 85.93 / 84.42 & \IFAppScore{\best{86.02}}{0.09} & \IFAppScore{84.29}{0.22} & \IFAppScore{+1.73}{0.30}\\
\addlinespace[3pt]
B/32$\cdot$20 & WA & 84.55 / 78.06 & 84.57 / 77.80 & 84.43 / 77.92 & \IFAppScore{\best{84.51}}{0.08} & \IFAppScore{77.93}{0.13} & \IFAppScore{+6.59}{0.16}\\
B/32$\cdot$20 & TA & 84.56 / 80.57 & 84.62 / 80.88 & 84.40 / 80.57 & \IFAppScore{\best{84.53}}{0.11} & \IFAppScore{80.67}{0.18} & \IFAppScore{+3.85}{0.13}\\
B/32$\cdot$20 & TIES & 84.47 / 80.86 & 84.32 / 80.76 & 84.52 / 80.72 & \IFAppScore{\best{84.44}}{0.10} & \IFAppScore{80.78}{0.07} & \IFAppScore{+3.66}{0.13}\\
B/32$\cdot$20 & TSV-M & 84.88 / 83.13 & 84.42 / 83.00 & 84.72 / 83.11 & \IFAppScore{\best{84.67}}{0.23} & \IFAppScore{83.08}{0.07} & \IFAppScore{+1.59}{0.17}\\
B/32$\cdot$20 & WUDI & 84.65 / 83.21 & 84.88 / 83.36 & 84.43 / 83.22 & \IFAppScore{\best{84.65}}{0.23} & \IFAppScore{83.26}{0.08} & \IFAppScore{+1.39}{0.16}\\
B/32$\cdot$20 & Iso-CTS & 85.54 / 82.98 & 85.58 / 83.15 & 85.72 / 82.23 & \IFAppScore{\best{85.62}}{0.09} & \IFAppScore{82.79}{0.49} & \IFAppScore{+2.83}{0.58}\\
\addlinespace[3pt]
B/16$\cdot$8 & WA & 89.24 / 87.60 & 89.50 / 87.42 & 89.39 / 87.94 & \IFAppScore{\best{89.38}}{0.13} & \IFAppScore{87.65}{0.26} & \IFAppScore{+1.72}{0.32}\\
B/16$\cdot$8 & TA & 89.28 / 88.42 & 89.41 / 88.46 & 89.47 / 88.86 & \IFAppScore{\best{89.38}}{0.10} & \IFAppScore{88.58}{0.24} & \IFAppScore{+0.81}{0.18}\\
B/16$\cdot$8 & TIES & 89.41 / 88.06 & 89.32 / 88.32 & 89.46 / 88.28 & \IFAppScore{\best{89.40}}{0.07} & \IFAppScore{88.22}{0.14} & \IFAppScore{+1.18}{0.18}\\
B/16$\cdot$8 & TSV-M & 90.25 / 90.05 & 90.31 / 89.91 & 90.18 / 90.02 & \IFAppScore{\best{90.25}}{0.07} & \IFAppScore{89.99}{0.07} & \IFAppScore{+0.25}{0.13}\\
B/16$\cdot$8 & WUDI & 90.52 / 90.53 & 90.69 / 90.65 & 90.51 / 90.44 & \IFAppScore{\best{90.57}}{0.10} & \IFAppScore{90.54}{0.11} & \IFAppScore{+0.03}{0.04}\\
B/16$\cdot$8 & Iso-CTS & 91.33 / 90.34 & 91.44 / 90.38 & 91.43 / 90.21 & \IFAppScore{\best{91.40}}{0.06} & \IFAppScore{90.31}{0.09} & \IFAppScore{+1.09}{0.12}\\
\bottomrule
\end{tabular*}
\end{IFAppItem}
\end{figure}

\begin{figure}[!tbp]\IFAppFloatBody
\begin{IFAppItem}{table}
\caption{CLIP distillation details (seed 0). (a) Accuracy (\%) for each initialization; the budget includes fitting and holdout images. (b) Matched-data comparison at 256 fitting plus 256 holdout images; each cell gives IF-Merge / KD. Pretrained-weight runs in (a) are separate initialization references.}
\label{tab:clip-distillation}
\IFAppTableFont\renewcommand{\arraystretch}{0.96}
\textbf{(a) Accuracy (\%) across per-task image budgets}\par\smallskip
\begin{tabular*}{\linewidth}{@{\extracolsep{\fill}}llrrr@{}}
\toprule
Backbone & Method / init. & 128 & 512 & 2,048\\
\midrule
B/32 & IF-Merge (WA) & 84.96 & 87.02 & 88.14\\
B/32 & IF-Merge (Iso-CTS) & 88.06 & 88.72 & 89.16\\
B/32 & IF-Merge (pretrained) & -- & 87.03 & 88.12\\
B/32 & KD (pretrained) & 65.49 & 76.33 & 84.96\\
B/32 & KD (WA) & 75.83 & 80.30 & 85.92\\
B/32 & KD (Iso-CTS) & 87.36 & 88.49 & 89.50\\
\addlinespace[3pt]
B/16 & IF-Merge (WA) & 87.46 & 89.24 & 90.44\\
B/16 & IF-Merge (Iso-CTS) & 91.11 & 91.33 & 91.52\\
B/16 & IF-Merge (pretrained) & -- & 89.27 & --\\
B/16 & KD (pretrained) & 70.89 & 79.95 & 87.49\\
B/16 & KD (WA) & 78.84 & 83.37 & 88.00\\
B/16 & KD (Iso-CTS) & 90.40 & 91.18 & 91.94\\
\addlinespace[3pt]
L/14 & IF-Merge (WA) & -- & 92.02 & --\\
L/14 & IF-Merge (Iso-CTS) & -- & 93.73 & --\\
L/14 & KD (pretrained) & -- & -- & 89.91\\
\bottomrule
\end{tabular*}
\end{IFAppItem}
\end{figure}
\begin{figure}[!tbp]\IFAppFloatBody
\begin{IFAppItem}{table}\ContinuedFloat\caption[]{(Continued)}\IFAppTableFont
\par\smallskip
\begin{tabular*}{\linewidth}{@{\extracolsep{\fill}}llrr@{}}
\toprule
\multicolumn{4}{@{}l}{\textbf{(b) 512 images per task}}\\
Backbone & Init. & Test accuracy (\%) $\uparrow$ & Holdout KL $\downarrow$\\
\midrule
B/32 & WA & \best{87.02} / 80.30 & \best{0.206} / 0.559\\
B/32 & TA & \best{86.95} / 83.04 & \best{0.210} / 0.408\\
B/32 & RegMean & \best{86.91} / 86.15 & \best{0.208} / 0.235\\
B/32 & TSV-M & 87.80 / \best{87.90} & 0.174 / 0.174\\
B/32 & WUDI & 88.01 / \best{88.37} & 0.147 / \best{0.140}\\
B/32 & Iso-C & 88.26 / \best{88.35} & 0.112 / \best{0.101}\\
\addlinespace[2pt]
B/16 & Iso-C & 90.99 / \best{91.10} & 0.064 / \best{0.062}\\
\bottomrule
\end{tabular*}
\par\smallskip\raggedright
For B/32 with 2,048 images per task, KD from pretrained weights scores 85.21\% when all parameters are trainable, versus 84.96\% when only linear-layer weights are trainable.
\end{IFAppItem}
\end{figure}

\begin{figure}[!tbp]\IFAppFloatBody
\begin{IFAppItem}{table}
\caption{Seed-level matched-data KD comparisons (accuracy, \%). Seed columns list IF-Merge / KD; $\Delta$ is the paired difference. Means use seeds 0--2.}
\label{tab:clip-kd-seeds}
\IFAppTableFont
\begin{tabular*}{\linewidth}{@{\extracolsep{\fill}}llrrrrrrr@{}}
\toprule
Backbone & Init. & Images & Seed 0 & Seed 1 & Seed 2 & IF-Merge & KD & $\Delta$\\
\midrule
B/32 & WA & 128 & 84.96 / 75.83 & 85.22 / 75.70 & 84.96 / 74.95 & \IFAppScore{85.05}{0.15} & \IFAppScore{75.49}{0.48} & \IFAppScore{+9.55}{0.44}\\
B/32 & WA & 512 & 87.02 / 80.30 & 87.02 / 80.33 & 86.95 / 80.19 & \IFAppScore{87.00}{0.04} & \IFAppScore{80.27}{0.07} & \IFAppScore{+6.72}{0.04}\\
B/32 & WA & 2,048 & 88.14 / 85.92 & 88.23 / 86.33 & 88.06 / 86.17 & \IFAppScore{88.14}{0.09} & \IFAppScore{86.14}{0.21} & \IFAppScore{+2.00}{0.19}\\
\addlinespace[3pt]
B/32 & Iso-CTS & 128 & 88.06 / 87.36 & 88.23 / 87.01 & 88.23 / 87.23 & \IFAppScore{88.17}{0.10} & \IFAppScore{87.20}{0.18} & \IFAppScore{+0.97}{0.26}\\
B/32 & Iso-CTS & 512 & 88.72 / 88.49 & 88.89 / 88.55 & 88.81 / 88.37 & \IFAppScore{88.81}{0.08} & \IFAppScore{88.47}{0.09} & \IFAppScore{+0.34}{0.11}\\
B/32 & Iso-CTS & 2,048 & 89.16 / 89.50 & 89.29 / 89.53 & 89.23 / 89.67 & \IFAppScore{89.23}{0.07} & \IFAppScore{89.57}{0.09} & \IFAppScore{-0.34}{0.10}\\
\addlinespace[3pt]
B/16 & WA & 128 & 87.46 / 78.84 & 87.71 / 78.82 & 87.52 / 78.95 & \IFAppScore{87.56}{0.13} & \IFAppScore{78.87}{0.07} & \IFAppScore{+8.69}{0.17}\\
B/16 & WA & 512 & 89.24 / 83.37 & 89.50 / 83.37 & 89.39 / 83.19 & \IFAppScore{89.38}{0.13} & \IFAppScore{83.31}{0.10} & \IFAppScore{+6.07}{0.17}\\
B/16 & WA & 2,048 & 90.44 / 88.00 & 90.68 / 88.00 & 90.56 / 88.00 & \IFAppScore{90.56}{0.12} & \IFAppScore{88.00}{0.00} & \IFAppScore{+2.56}{0.12}\\
\addlinespace[3pt]
B/16 & Iso-CTS & 128 & 91.11 / 90.40 & 90.96 / 90.51 & 91.08 / 90.33 & \IFAppScore{91.05}{0.08} & \IFAppScore{90.41}{0.09} & \IFAppScore{+0.64}{0.16}\\
B/16 & Iso-CTS & 512 & 91.33 / 91.18 & 91.44 / 91.21 & 91.43 / 91.03 & \IFAppScore{91.40}{0.06} & \IFAppScore{91.14}{0.10} & \IFAppScore{+0.26}{0.13}\\
B/16 & Iso-CTS & 2,048 & 91.52 / 91.94 & 91.42 / 91.96 & 91.74 / 91.96 & \IFAppScore{91.56}{0.16} & \IFAppScore{91.95}{0.01} & \IFAppScore{-0.39}{0.16}\\
\bottomrule
\end{tabular*}
\end{IFAppItem}
\end{figure}

\begin{multicols}{2}[][50pt]

Joint distillation from pretrained weights with 2,048 images per task reaches 84.96\% on B/32 and 87.49\% on B/16.

\end{multicols}

\begin{figure}[!tbp]\IFAppFloatBody
\begin{IFAppItem}{table}
\caption{Paired initialization and IF-Merge endpoint accuracies on CLIP (Acc., \%; seed 0). Each cell reports initialization $\rightarrow$ endpoint.}
\label{tab:clip-additional-starts}
\IFAppTableFont
\begin{tabular*}{\linewidth}{@{\extracolsep{\fill}}lrrr@{}}
\toprule
Initialization & B/32$\cdot$8 & B/32$\cdot$20 & B/16$\cdot$8\\
\midrule
WA & \IFAppTransition{65.50}{87.02} & \IFAppTransition{60.80}{84.55} & \IFAppTransition{71.81}{89.24}\\
TA & \IFAppTransition{69.98}{86.95} & \IFAppTransition{60.81}{84.56} & \IFAppTransition{75.63}{89.28}\\
TIES & \IFAppTransition{72.40}{87.11} & \IFAppTransition{63.02}{84.47} & \IFAppTransition{77.60}{89.41}\\
TSV-M & \IFAppTransition{83.71}{87.80} & \IFAppTransition{76.57}{84.88} & \IFAppTransition{87.15}{90.25}\\
WUDI & \IFAppTransition{84.66}{88.01} & \IFAppTransition{69.03}{84.65} & \IFAppTransition{87.51}{90.52}\\
Iso-C & \IFAppTransition{83.82}{88.26} & \IFAppTransition{74.63}{85.15} & \IFAppTransition{88.49}{90.99}\\
Iso-CTS & \IFAppTransition{83.40}{88.72} & \IFAppTransition{77.28}{85.54} & \IFAppTransition{89.04}{91.33}\\
Fisher Merging & \IFAppTransition{68.29}{87.03} & \IFAppTransition{62.88}{84.58} & \IFAppTransition{75.89}{89.04}\\
RegMean & \IFAppTransition{83.51}{86.91} & \IFAppTransition{75.33}{84.65} & \IFAppTransition{86.29}{89.53}\\
MaTS & \IFAppTransition{82.67}{87.01} & \IFAppTransition{75.47}{84.71} & \IFAppTransition{86.01}{89.57}\\
AdaMerging & \IFAppTransition{80.06}{87.15} & \IFAppTransition{68.10}{84.77} & \IFAppTransition{83.40}{89.19}\\
RegMean++ & \IFAppTransition{85.10}{87.07} & \IFAppTransition{77.50}{84.69} & \IFAppTransition{87.41}{89.27}\\
\bottomrule
\end{tabular*}
\par\smallskip\raggedright
These experiments were conducted separately from those in Table~\ref{tab:clip-main} under the same protocol, with minor run-to-run variation in baseline (initialization) accuracy.
Figure~\ref{fig:teaser}(b) is plotted from these seed-0 results.
\end{IFAppItem}
\end{figure}

\FloatBarrier
\begin{multicols}{2}[][115pt]

\IFAppHeading{T5 Validation Results Across Protocols}
Tabs.~\ref{tab:t5-main} and~\ref{tab:t5-large-tasks} report task-level scores for the base and large default pipelines. Tabs.~\ref{tab:t5-matched-tasks} and~\ref{tab:t5-calibration-seeds} give the baselines and per-seed results for the three-initialization experiment on base.

IF-Merge uses 256 unlabeled samples per task for statistics and 256 separate samples for step selection.
Tab.~\ref{tab:t5-new-seeds} adds baseline seeds at both scales and the three matched large initializations; Tab.~\ref{tab:t5-large-isoc-seeds} gives per-task repeats of the large Iso-C branch.

\end{multicols}

\begin{figure}[!tbp]\IFAppFloatBody
\begin{IFAppItem}{table}
\caption{Flan-T5-base validation scores on eight tasks (100-point scale). STS-B uses Spearman correlation, and the other tasks use generated-answer accuracy. IF-Merge reports per-task means over five calibration seeds and sample standard deviations for the macro-averaged score. Other entries are single runs. TSV-M uses 256 labeled training examples per task for hyperparameter selection. Delta is IF-Merge minus the expert reference. Ranks are among merging methods, with ties marked alike.}
\label{tab:t5-main}
\IFAppTableFont
\begin{tabular*}{\linewidth}{@{\extracolsep{\fill}}lrrrrrrrrr@{}}
\toprule
Method & CoLA & MNLI & MRPC & QNLI & QQP & RTE & SST-2 & STS-B & Avg.\\
\midrule
Individual FT & 74.98 & 83.41 & 87.50 & 91.49 & 85.37 & 85.92 & 93.58 & 88.70 & 86.37\\
Zero-shot & 69.13 & 56.45 & 76.23 & 88.45 & 82.12 & 80.14 & 91.17 & 62.19 & 75.74\\
\midrule
WA & 69.13 & 62.65 & 79.41 & 89.80 & 83.86 & 81.23 & 91.74 & 73.21 & 78.88\\
TA & 70.47 & 57.77 & 78.43 & 90.21 & 83.62 & 80.51 & 92.32 & 77.82 & 78.89\\
TIES & 70.09 & 66.25 & 78.43 & 90.12 & 83.62 & 81.59 & 91.74 & 78.24 & 80.01\\
Iso-C (1.3) & 69.51 & 67.27 & 78.43 & 90.17 & 84.38 & 81.23 & 92.20 & 73.96 & 79.64\\
TSV-M & \best{\second{74.02}} & 81.22 & \second{80.15} & 90.79 & 83.44 & 79.42 & \best{\second{93.58}} & \second{85.81} & 83.55\\
RegMean (0.9) & 69.80 & \second{83.32} & 79.66 & \second{90.90} & \second{84.51} & \best{\second{83.39}} & 93.12 & 85.71 & \second{83.80}\\
\rowcolor{IFMethodFill}
IF-Merge (Iso-C) & \second{71.91} & \best{\second{83.38}} & \best{\second{84.26}} & \best{\second{91.22}} & \best{\second{84.79}} & \second{83.18} & \second{93.21} & \best{\second{87.38}} & \IFAppScore{\best{\second{84.92}}}{0.05}\\
Delta vs. FT & -3.07 & -0.03 & -3.24 & -0.27 & -0.58 & -2.74 & -0.37 & -1.32 & -1.45\\
\bottomrule
\end{tabular*}
\end{IFAppItem}\end{figure}

\begin{figure}[!tbp]\IFAppFloatBody
\begin{IFAppItem}{table}
\caption{Flan-T5-large validation scores on eight tasks. Baselines report the original single-run protocol; the Iso-C IF-Merge branch adds seeds 1 and 2 and their three-seed mean. STS-B uses Spearman correlation; other tasks use generated-answer accuracy.}
\label{tab:t5-large-tasks}\label{tab:t5-large-isoc-seeds}
\IFAppTableFont
\begin{tabular*}{\linewidth}{@{\extracolsep{\fill}}l*{9}{r}@{}}
\toprule
Method & CoLA & MNLI & MRPC & QNLI & QQP & RTE & SST-2 & STS-B & Macro avg.\\
\midrule
WA & 74.59 & 84.29 & 84.07 & 92.81 & 86.28 & 87.36 & 94.84 & 87.98 & 86.53\\
TA & 76.89 & 85.44 & 85.29 & 93.92 & 85.84 & 88.09 & 95.18 & 87.75 & 87.30\\
TIES & 77.47 & 79.83 & 85.29 & 93.79 & 85.51 & 87.73 & 95.18 & 84.49 & 86.16\\
Iso-C & 73.92 & 58.54 & 82.35 & 91.20 & 85.53 & 85.92 & 94.38 & 87.53 & 82.42\\
TSV-M & 77.95 & 88.37 & 86.27 & 93.87 & 86.05 & 87.73 & 95.30 & 89.20 & 88.09\\
RegMean & 75.84 & 88.68 & 86.52 & 93.87 & 86.80 & 88.81 & 94.95 & 90.42 & 88.24\\
\midrule
\rowcolor{IFMethodFill}
\textbf{IF-Merge} (Iso-C, seed 0) & 79.10 & 88.35 & 87.99 & 94.00 & 86.96 & 89.53 & 95.41 & 90.54 & 88.99\\
IF-Merge (Iso-C, seed 1) & 79.10 & 88.37 & 87.99 & 93.89 & 86.99 & 88.81 & 95.53 & 90.61 & 88.91\\
IF-Merge (Iso-C, seed 2) & 79.39 & 88.24 & 89.22 & 93.92 & 86.96 & 89.53 & 95.41 & 90.55 & 89.15\\
IF-Merge mean & \IFAppScore{79.20}{0.17} & \IFAppScore{88.32}{0.07} & \IFAppScore{88.40}{0.71} & \IFAppScore{93.94}{0.06} & \IFAppScore{86.97}{0.02} & \IFAppScore{89.29}{0.42} & \IFAppScore{95.45}{0.07} & \IFAppScore{90.57}{0.04} & \IFAppScore{89.02}{0.12}\\
\bottomrule
\end{tabular*}
\end{IFAppItem}
\end{figure}

\begin{figure}[!tbp]\IFAppFloatBody
\begin{IFAppItem}{table}
\caption{Flan-T5-base GLUE baseline scores and recorded IF-Merge continuations (100-point scale, single runs). Baseline rows follow the main-table protocol. STS-B uses Spearman correlation; all other tasks use generated-answer accuracy. V denotes hyperparameter selection on 256 labeled training examples per task, U denotes unlabeled calibration, and the arrow separates the initialization from IF-Merge. Light blue marks IF-Merge; bold and underline mark the best and second-best scores among merging methods.}
\label{tab:t5-matched-tasks}
\IFAppTableFont
\begin{NiceTabularX}{\linewidth}{lc*{9}{X[r]}}
\CodeBefore
  \rowcolor{IFMainOurs}{16-18}
\Body
\toprule
Method & Data & CoLA & MNLI & MRPC & QNLI & QQP & RTE & SST-2 & STS-B & Avg.\\
\midrule
Individual FT & -- & 74.98 & 83.41 & 87.50 & 91.49 & 85.37 & 85.92 & 93.58 & 88.70 & 86.37\\
Zero-shot & -- & 69.13 & 56.45 & 76.23 & 88.45 & 82.12 & 80.14 & 91.17 & 62.19 & 75.74\\
\midrule
WA & None & 69.13 & 62.65 & 79.41 & 89.80 & 83.86 & 81.23 & 91.74 & 73.21 & 78.88\\
TA & V & 70.47 & 57.77 & 78.43 & 90.21 & 83.62 & 80.51 & 92.32 & 77.82 & 78.89\\
TIES & V & 70.09 & 66.25 & 78.43 & 90.12 & 83.62 & 81.59 & 91.74 & 78.24 & 80.01\\
TSV-M & V & \best{74.02} & 81.22 & 80.15 & 90.79 & 83.44 & 79.42 & \best{93.58} & 85.81 & 83.55\\
WUDI & V & \second{72.29} & 82.03 & 79.90 & 90.39 & 83.15 & 79.78 & 92.89 & 86.96 & 83.42\\
Iso-C & V & 69.51 & 67.27 & 78.43 & 90.17 & 84.38 & 81.23 & 92.20 & 73.96 & 79.64\\
Iso-CTS & V & 70.18 & 69.47 & 78.19 & 90.66 & \best{84.84} & \best{83.75} & \second{93.23} & 77.91 & 81.03\\
Fisher Merging & U & 69.32 & 68.64 & 80.15 & 89.64 & 83.71 & 80.51 & 91.86 & 73.31 & 79.64\\
RegMean & U+V & 69.80 & 83.32 & 79.66 & 90.90 & 84.51 & \second{83.39} & 93.12 & 85.71 & 83.80\\
MaTS & U+V & 69.99 & \second{83.47} & 79.90 & 91.07 & 84.51 & 82.67 & \second{93.23} & 85.65 & 83.81\\
AdaMerging & U & 69.70 & 76.94 & 79.90 & 89.84 & 81.78 & 79.06 & 91.28 & 69.18 & 79.71\\
RegMean++ & U+V & 69.51 & 83.41 & 79.90 & 90.99 & 84.53 & \second{83.39} & 93.12 & 85.58 & 83.81\\
\midrule
\textbf{IF-Merge} (WA) & U & 71.43 & 83.37 & \best{84.56} & \second{91.16} & 84.75 & 82.67 & \second{93.23} & \best{87.43} & \best{84.83}\\
\textbf{IF-Merge} (TA) & V$\to$U & 71.33 & \best{83.52} & \second{84.07} & \best{91.23} & 84.71 & 83.03 & 93.12 & \second{87.33} & \second{84.79}\\
\textbf{IF-Merge} (Iso-CTS) & V$\to$U & 71.33 & 83.33 & 83.33 & 91.12 & \second{84.82} & \best{83.75} & 93.12 & 86.98 & 84.72\\
\bottomrule
\end{NiceTabularX}
\end{IFAppItem}
\end{figure}

\begin{figure}[!tbp]\IFAppFloatBody
\begin{IFAppItem}{table}
\caption{Flan-T5-base GLUE validation results for the three initializations under three calibration seeds (100-point scale). STS-B uses Spearman correlation; all other tasks use generated-answer accuracy. The macro-averaged score weights the eight tasks equally. The last row of each group gives the mean and sample standard deviation.}
\label{tab:t5-calibration-seeds}
\IFAppTableFont\renewcommand{\arraystretch}{1.0}
\setlength{\tabcolsep}{1.75pt}
\begin{tabular*}{\linewidth}{@{\extracolsep{\fill}}l*{9}{r}@{}}
\toprule
Calibration seed & CoLA & MNLI & MRPC & QNLI & QQP & RTE & SST-2 & STS-B & Macro avg.\\
\midrule
\multicolumn{10}{@{}l}{\textbf{WA}}\\
0 & 71.43 & 83.37 & 84.56 & 91.16 & 84.75 & 82.67 & 93.23 & 87.43 & 84.83\\
1 & 72.00 & 83.38 & 84.07 & 91.20 & 84.78 & 83.39 & 93.00 & 87.14 & 84.87\\
2 & 72.00 & 83.39 & 84.31 & 91.16 & 84.84 & 82.67 & 93.46 & 87.31 & 84.89\\
Mean $\pm$ SD & \IFAppScore{71.81}{0.33} & \IFAppScore{83.38}{0.01} & \IFAppScore{84.31}{0.25} & \IFAppScore{91.17}{0.02} & \IFAppScore{84.79}{0.05} & \IFAppScore{82.91}{0.42} & \IFAppScore{93.23}{0.23} & \IFAppScore{87.29}{0.15} & \IFAppScore{84.86}{0.03}\\
\addlinespace[2pt]
\multicolumn{10}{@{}l}{\textbf{TA}}\\
0 & 71.33 & 83.52 & 84.07 & 91.23 & 84.71 & 83.03 & 93.12 & 87.33 & 84.79\\
1 & 71.81 & 83.57 & 84.07 & 91.20 & 84.73 & 83.39 & 93.12 & 87.24 & 84.89\\
2 & 72.00 & 83.49 & 84.07 & 91.14 & 84.78 & 82.67 & 93.46 & 87.17 & 84.85\\
Mean $\pm$ SD & \IFAppScore{71.72}{0.35} & \IFAppScore{83.53}{0.04} & \IFAppScore{84.07}{0.00} & \IFAppScore{91.19}{0.05} & \IFAppScore{84.74}{0.03} & \IFAppScore{83.03}{0.36} & \IFAppScore{93.23}{0.20} & \IFAppScore{87.25}{0.08} & \IFAppScore{84.84}{0.05}\\
\addlinespace[2pt]
\multicolumn{10}{@{}l}{\textbf{Iso-CTS}}\\
0 & 71.33 & 83.33 & 83.33 & 91.12 & 84.82 & 83.75 & 93.12 & 86.98 & 84.72\\
1 & 71.52 & 83.38 & 84.07 & 91.12 & 84.89 & 84.12 & 93.12 & 85.91 & 84.77\\
2 & 71.91 & 83.34 & 84.31 & 91.27 & 84.88 & 82.67 & 93.46 & 87.15 & 84.87\\
Mean $\pm$ SD & \IFAppScore{71.59}{0.29} & \IFAppScore{83.35}{0.03} & \IFAppScore{83.91}{0.51} & \IFAppScore{91.17}{0.08} & \IFAppScore{84.86}{0.04} & \IFAppScore{83.51}{0.75} & \IFAppScore{93.23}{0.20} & \IFAppScore{86.68}{0.67} & \IFAppScore{84.79}{0.08}\\
\bottomrule
\end{tabular*}
\end{IFAppItem}
\end{figure}

\begin{figure}[!tbp]\IFAppFloatBody
\begin{IFAppItem}{table}
\caption{Flan-T5 seed-level validation averages. Baseline repeats retain their original sampling and hyperparameter-selection rules. Large TSV-M selects its coefficient independently at each seed; the fixed-$\alpha=1$ score 88.09 remains in Tab.~\ref{tab:t5-large-tasks}. Gain for the three-seed IF-Merge rows is relative to the fixed matched initialization (WA 86.53, TA 87.30, Iso-CTS 84.13). Additional seed-0 continuations use their listed initial scores; large TSV-M uses fixed $\alpha=1$. Reported source summaries are retained.}
\label{tab:t5-new-seeds}
\IFAppTableFont\renewcommand{\arraystretch}{1.0}
\begin{tabular*}{\linewidth}{@{\extracolsep{\fill}}llrrrrr@{}}
\toprule
Scale & Method & Seed 0 & Seed 1 & Seed 2 & Mean $\pm$ SD & Gain\\
\midrule
base & TSV-M & 83.55 & 83.55 & 83.52 & \IFAppScore{83.54}{0.02} & --\\
base & RegMean & 83.80 & 83.80 & 83.87 & \IFAppScore{83.82}{0.04} & --\\
base & AdaMerging & 79.71 & 79.55 & 79.71 & \IFAppScore{79.66}{0.09} & --\\
\addlinespace[3pt]
large & TSV-M & 87.83 & 88.01 & 88.09 & \IFAppScore{87.98}{0.13} & --\\
large & RegMean & 88.24 & 88.25 & 88.15 & \IFAppScore{88.22}{0.05} & --\\
large & AdaMerging & 86.01 & 86.10 & 86.20 & \IFAppScore{86.11}{0.10} & --\\
\addlinespace[3pt]
large & IF-Merge (WA) & 89.04 & 89.02 & 89.04 & \IFAppScore{89.03}{0.01} & +2.50\\
large & IF-Merge (TA) & 89.02 & 89.02 & 89.12 & \IFAppScore{89.05}{0.06} & +1.75\\
large & IF-Merge (Iso-CTS) & 89.02 & 89.04 & 89.04 & \IFAppScore{89.03}{0.01} & +4.90\\
\bottomrule
\end{tabular*}
\par\smallskip\textbf{Additional matched-initialization continuations (seed 0)}\par\smallskip
\begin{tabular*}{\linewidth}{@{\extracolsep{\fill}}llrrr@{}}
\toprule
Scale & Initialization & Initial score & IF-Merge & Gain\\
\midrule
base & RegMean (0.9) & 83.80 & 84.78 & +0.98\\
large & TSV-M (fixed $\alpha=1$) & 88.09 & 89.07 & +0.98\\
\bottomrule
\end{tabular*}
\end{IFAppItem}
\end{figure}

\begin{multicols}{2}[][50pt]

\textbf{Single-GPU resources.}
Tab.~\ref{tab:clip-resource-details} lists the wall-clock time, peak GPU memory, and data usage of each method. For methods that involve post-merging optimization, the table indicates the merging initialization.

\end{multicols}
\begin{figure}[!tbp]\IFAppFloatBody
\begin{IFAppItem}{table}
\caption{Single-GPU cost on eight-task CLIP ViT-B/32. U denotes unlabeled data, with the number giving images per task; V denotes labeled validation data for hyperparameter selection. Wall time includes each method's hyperparameter selection and one test evaluation. KD time is the dedicated per-step time multiplied by the actual number of search steps, plus one test evaluation.}
\label{tab:clip-resource-details}
\IFAppTableFont
\begin{tabularx}{\linewidth}{@{}>{\raggedright\arraybackslash}Xrrr@{}}
\toprule
Method & Minutes & \shortstack{Peak mem.\\(GB)} & Data\\
\midrule
TA & 1.6 & 4.7 & V\\
TIES & 1.8 & 4.7 & V\\
TSV-M & 2.2 & 4.5 & V\\
WUDI & 3.0 & 5.6 & V\\
Iso-CTS & 2.4 & 4.7 & V\\
\midrule
Fisher Merging & 1.4 & 5.2 & 256 U\\
RegMean & 4.7 & 5.0 & 256 U+V\\
MaTS & 1.5 & 4.5 & 256 U+V\\
RegMean++ & 7.1 & 6.5 & 256 U+V\\
AdaMerging & 5.9 & 10.1 & U\\
\midrule
ReForge (Iso-CTS) & 25.5 & 5.0 & 128 U+V\\
IF-Merge (WA) & 11.9 & 4.1 & 512 U\\
KD (pretrained) & 9.1 & 5.8 & 512 U\\
KD (pretrained) & 30.5 & 5.8 & 2,048 U\\
KD (Iso-CTS) & 31.5 & 5.8 & 512 U\\
\bottomrule
\end{tabularx}
\end{IFAppItem}
\end{figure}

\begin{multicols}{2}[][50pt]

\subsection{Ablations and Sensitivity Analyses}

\IFAppHeading{Fitting factors, re-estimation, and step selection}
Table~\ref{tab:ablation-seed-zero} gives the seed-level fitting and re-estimation comparisons from matched initializations. At seed 0 from TA on eight tasks, re-estimating only $A$ and re-estimating both factors reach the same accuracy of 86.95\%, with final holdout KL of 0.203 and 0.210, respectively. On twenty tasks, re-estimating either factor alone improves on fixed statistics, and joint re-estimation attains the highest accuracy. Per-seed single-round and multiround results are reported in Tab.~\ref{tab:iteration-seeds}. Diagnostic KL covers the four seed-0 settings in Tab.~\ref{tab:g-factor-details} and seeds 1--2 of 20-task ViT-B/32 TA and 8-task ViT-B/32 Iso-C in Tab.~\ref{tab:ablation-diagnostic-seeds}.

\end{multicols}

\begin{figure}[!tbp]\IFAppFloatBody
\begin{IFAppItem}{table}
\caption{Seed-level fitting-factor and re-estimation results on ViT-B/32 (accuracy, \%). Each three-row group uses the same initialization and seeds 0--2. $(A,G)$ jointly re-estimates both factors; Fixed, Only $A$, and Only $G$ use two-sided fitting with the indicated statistics source.}
\label{tab:ablation-seed-zero}
\IFAppTableFont\renewcommand{\arraystretch}{0.99}
\begin{tabular*}{\linewidth}{@{\extracolsep{\fill}}llrrrrrrrr@{}}
\toprule
Tasks & Init. & Seed & $(I,I)$ & $(A,I)$ & $(I,G)$ & $(A,G)$ & Fixed & Only $A$ & Only $G$\\
\midrule
8 & WA & 0 & 65.50 & 85.55 & 82.09 & 87.02 & 86.38 & 86.86 & 86.71\\
 &  & 1 & 65.50 & 85.33 & 82.67 & 87.02 & 86.30 & 86.81 & 86.81\\
 &  & 2 & 65.50 & 85.47 & 82.62 & 86.95 & 86.21 & 86.83 & 86.67\\
\addlinespace[3pt]
 & TA & 0 & 73.11 & 85.58 & 82.22 & 86.95 & 86.32 & 86.95 & 86.62\\
 &  & 1 & 73.05 & 85.40 & 82.62 & 86.96 & 86.20 & 86.96 & 86.62\\
 &  & 2 & 72.97 & 85.46 & 82.57 & 86.97 & 86.06 & 87.04 & 86.55\\
\addlinespace[3pt]
 & Iso-CTS & 0 & 85.15 & 88.28 & 87.19 & 88.72 & 88.64 & 88.72 & 88.66\\
 &  & 1 & 85.26 & 88.01 & 87.33 & 88.89 & 88.79 & 88.92 & 88.78\\
 &  & 2 & 85.16 & 88.09 & 87.29 & 88.81 & 88.71 & 88.85 & 88.84\\
\addlinespace[3pt]
 & Iso-C & 0 & 84.32 & 87.55 & 86.42 & 88.26 & 88.20 & 88.21 & 88.20\\
 &  & 1 & 84.33 & 87.44 & 86.53 & 88.43 & 88.30 & 88.41 & 88.41\\
 &  & 2 & 84.31 & 87.42 & 86.49 & 88.17 & 88.21 & 88.19 & 88.25\\

\addlinespace[3pt]
14 & WA & 0 & 64.22 & 81.11 & 79.42 & 84.56 & 83.06 & 83.67 & 83.99\\
 &  & 1 & 64.22 & 80.98 & 79.30 & 84.39 & 82.85 & 83.59 & 84.08\\
 &  & 2 & 64.22 & 80.95 & 79.16 & 84.42 & 82.91 & 83.51 & 84.16\\
\addlinespace[3pt]
 & TA & 0 & 65.92 & 81.14 & 79.44 & 84.51 & 83.16 & 83.75 & 83.95\\
 &  & 1 & 65.80 & 80.96 & 79.39 & 84.37 & 82.97 & 83.73 & 83.95\\
 &  & 2 & 65.92 & 80.86 & 79.15 & 84.44 & 82.92 & 83.71 & 84.05\\
\addlinespace[3pt]
 & Iso-CTS & 0 & 81.53 & 84.78 & 83.99 & 86.11 & 85.87 & 86.06 & 85.93\\
 &  & 1 & 81.44 & 84.80 & 84.01 & 86.02 & 85.77 & 85.90 & 85.84\\
 &  & 2 & 81.57 & 84.71 & 84.00 & 85.93 & 85.72 & 85.87 & 85.81\\
\addlinespace[3pt]
 & Iso-C & 0 & 80.17 & 83.79 & 82.93 & 85.52 & 85.24 & 85.47 & 85.36\\
 &  & 1 & 80.17 & 83.67 & 82.97 & 85.45 & 85.18 & 85.41 & 85.28\\
 &  & 2 & 80.17 & 83.60 & 82.94 & 85.41 & 85.09 & 85.30 & 85.23\\
\addlinespace[3pt]
20 & WA & 0 & 60.80 & 78.39 & 76.83 & 84.55 & 81.08 & 82.26 & 83.61\\
 &  & 1 & 60.80 & 78.10 & 76.75 & 84.57 & 80.94 & 82.33 & 83.80\\
 &  & 2 & 60.81 & 78.22 & 76.69 & 84.43 & 80.65 & 82.36 & 83.76\\
\addlinespace[3pt]
 & TA & 0 & 60.81 & 78.40 & 76.84 & 84.56 & 81.07 & 82.27 & 83.64\\
 &  & 1 & 60.81 & 78.11 & 76.70 & 84.62 & 80.92 & 82.34 & 83.81\\
 &  & 2 & 60.81 & 78.01 & 76.69 & 84.40 & 80.66 & 82.03 & 83.79\\
\addlinespace[3pt]
 & Iso-CTS & 0 & 78.66 & 82.15 & 81.52 & 85.54 & 84.89 & 85.18 & 85.34\\
 &  & 1 & 78.66 & 82.16 & 81.62 & 85.58 & 84.90 & 85.22 & 85.24\\
 &  & 2 & 78.66 & 82.15 & 81.56 & 85.72 & 84.89 & 85.24 & 85.32\\
\addlinespace[3pt]
 & Iso-C & 0 & 76.43 & 80.82 & 80.19 & 85.15 & 83.90 & 84.58 & 84.63\\
 &  & 1 & 76.42 & 80.77 & 80.15 & 85.08 & 83.95 & 84.60 & 84.76\\
 &  & 2 & 76.42 & 80.81 & 80.11 & 85.27 & 83.97 & 84.51 & 84.66\\
\bottomrule\end{tabular*}\end{IFAppItem}
\end{figure}

\begin{figure}[!tbp]\IFAppFloatBody
\begin{IFAppItem}{table}
\caption{Single-round and multiround solutions on ViT-B/32: per-seed accuracy (\%). Multiround runs use at most four rounds with CG100 per round and select the endpoint by holdout KL. Fixed and Joint entries reuse the same-seed runs in Tab.~\ref{tab:ablation-seed-zero}.}
\label{tab:iteration-seeds}
\IFAppTableFont\renewcommand{\arraystretch}{1.0}
\begin{tabular*}{\linewidth}{@{\extracolsep{\fill}}llrrrrr@{}}
\toprule
Tasks & Init. & Seed & Single CG100 & Single CG400 & Multi-round fixed & Joint re-est.\\
\midrule
8 & TA & 0 & 85.96 & 86.38 & 86.32 & 86.95\\
 &  & 1 & 85.76 & 86.19 & 86.20 & 86.96\\
 &  & 2 & 85.61 & 86.03 & 86.06 & 86.97\\
\addlinespace[3pt]
 & Iso-C & 0 & 88.11 & 87.90 & 88.20 & 88.26\\
 &  & 1 & 88.28 & 88.05 & 88.30 & 88.43\\
 &  & 2 & 88.21 & 87.97 & 88.21 & 88.17\\
\addlinespace[3pt]
14 & TA & 0 & 82.42 & 83.22 & 83.16 & 84.51\\
 &  & 1 & 82.22 & 83.05 & 82.97 & 84.37\\
 &  & 2 & 82.20 & 82.97 & 82.92 & 84.44\\
\addlinespace[3pt]
 & Iso-C & 0 & 85.07 & 84.78 & 85.24 & 85.52\\
 &  & 1 & 84.99 & 84.64 & 85.18 & 85.45\\
 &  & 2 & 85.07 & 85.00 & 85.09 & 85.41\\
\addlinespace[3pt]
20 & TA & 0 & 79.98 & 81.28 & 81.07 & 84.56\\
 &  & 1 & 79.81 & 81.08 & 80.92 & 84.62\\
 &  & 2 & 79.59 & 80.85 & 80.66 & 84.40\\
\addlinespace[3pt]
 & Iso-C & 0 & 83.79 & 83.69 & 83.90 & 85.15\\
 &  & 1 & 83.91 & 83.68 & 83.95 & 85.08\\
 &  & 2 & 83.93 & 83.90 & 83.97 & 85.27\\
\bottomrule
\end{tabular*}
\end{IFAppItem}
\end{figure}

\begin{figure}[!tbp]\IFAppFloatBody
\begin{IFAppItem}{table}
\caption{Diagnostic KL for the supplementary fitting, re-estimation, and single-round controls (lower is better). Columns reuse the same seed and initialization as Tabs.~\ref{tab:ablation-seed-zero} and~\ref{tab:iteration-seeds}; no held-out selection metric is substituted for diagnostic KL.}
\label{tab:ablation-diagnostic-seeds}
\IFAppTableFont
\begin{tabular*}{\linewidth}{@{\extracolsep{\fill}}lrrrrrrrrrr@{}}
\toprule
Config. & Seed & $(I,I)$ & $(A,I)$ & $(I,G)$ & $(A,G)$ & Fixed & Only $A$ & Only $G$ & Single 100 & Single 400\\
\midrule
B/32$\cdot$20 TA & 1 & 1.1342 & 0.5484 & 0.6610 & 0.3238 & 0.4618 & 0.4063 & 0.3509 & 0.5155 & 0.4536\\
B/32$\cdot$20 TA & 2 & 1.1342 & 0.5445 & 0.6599 & 0.3222 & 0.4616 & 0.4065 & 0.3510 & 0.5163 & 0.4566\\
\addlinespace[3pt]
B/32$\cdot$8 Iso-C & 1 & 0.2688 & 0.1562 & 0.2026 & 0.1130 & 0.1224 & 0.1187 & 0.1206 & 0.1241 & 0.1325\\
B/32$\cdot$8 Iso-C & 2 & 0.2717 & 0.1540 & 0.2109 & 0.1220 & 0.1255 & 0.1243 & 0.1246 & 0.1265 & 0.1379\\
\bottomrule
\end{tabular*}
\end{IFAppItem}
\end{figure}

\begin{figure}[!tbp]\IFAppFloatBody
\begin{IFAppItem}{table}
\caption{Re-estimation strategies with two-sided fitting on CLIP ViT-B/32. $\Delta$ is the paired accuracy gain (\%) over fixed first-round statistics at the same seed.}
\label{tab:reestimation-strategies}
\IFAppTableFont
\renewcommand{\arraystretch}{1.06}
\begin{tabularx}{\linewidth}{@{}ll*{4}{>{\IFTableNumbers\raggedleft\arraybackslash}X}@{}}
\toprule
\multicolumn{1}{@{}l}{Tasks} & Init. & Fixed (\%) & $\Delta A$ & $\Delta G$ & $\Delta$ Joint\\
\midrule
\textbf{8} & WA & \IFScoreWithSD{86.30}{0.09} & \IFScoreWithSD{\second{+0.54}}{0.07} & \IFScoreWithSD{+0.43}{0.09} & \IFScoreWithSD{\best{+0.70}}{0.05}\\
 & TA & \IFScoreWithSD{86.19}{0.13} & \IFScoreWithSD{\best{+0.79}}{0.18} & \IFScoreWithSD{+0.40}{0.10} & \IFScoreWithSD{\second{+0.77}}{0.14}\\
 & Iso-CTS & \IFScoreWithSD{88.71}{0.08} & \IFScoreWithSD{\best{+0.12}}{0.03} & \IFScoreWithSD{+0.05}{0.07} & \IFScoreWithSD{\second{+0.09}}{0.01}\\
 & Iso-C & \IFScoreWithSD{88.24}{0.06} & \IFScoreWithSD{\second{+0.03}}{0.07} & \IFScoreWithSD{\best{+0.05}}{0.06} & \IFScoreWithSD{\best{+0.05}}{0.09}\\
\arrayrulecolor{black!40}\specialrule{0.35pt}{0.85pt}{0.80pt}\arrayrulecolor{black}
\textbf{14} & WA & \IFScoreWithSD{82.94}{0.11} & \IFScoreWithSD{+0.65}{0.08} & \IFScoreWithSD{\second{+1.14}}{0.18} & \IFScoreWithSD{\best{+1.52}}{0.02}\\
 & TA & \IFScoreWithSD{83.02}{0.13} & \IFScoreWithSD{+0.71}{0.11} & \IFScoreWithSD{\second{+0.97}}{0.17} & \IFScoreWithSD{\best{+1.42}}{0.09}\\
 & Iso-CTS & \IFScoreWithSD{85.79}{0.08} & \IFScoreWithSD{\second{+0.16}}{0.03} & \IFScoreWithSD{+0.07}{0.02} & \IFScoreWithSD{\best{+0.23}}{0.02}\\
 & Iso-C & \IFScoreWithSD{85.17}{0.08} & \IFScoreWithSD{\second{+0.22}}{0.01} & \IFScoreWithSD{+0.12}{0.02} & \IFScoreWithSD{\best{+0.29}}{0.03}\\
\arrayrulecolor{black!40}\specialrule{0.35pt}{0.85pt}{0.80pt}\arrayrulecolor{black}
\textbf{20} & WA & \IFScoreWithSD{80.89}{0.22} & \IFScoreWithSD{+1.43}{0.27} & \IFScoreWithSD{\second{+2.83}}{0.29} & \IFScoreWithSD{\best{+3.63}}{0.16}\\
 & TA & \IFScoreWithSD{80.88}{0.21} & \IFScoreWithSD{+1.33}{0.12} & \IFScoreWithSD{\second{+2.86}}{0.28} & \IFScoreWithSD{\best{+3.64}}{0.13}\\
 & Iso-CTS & \IFScoreWithSD{84.89}{0.01} & \IFScoreWithSD{+0.32}{0.03} & \IFScoreWithSD{\second{+0.41}}{0.06} & \IFScoreWithSD{\best{+0.72}}{0.10}\\
 & Iso-C & \IFScoreWithSD{83.94}{0.04} & \IFScoreWithSD{+0.62}{0.07} & \IFScoreWithSD{\second{+0.74}}{0.06} & \IFScoreWithSD{\best{+1.23}}{0.09}\\
\bottomrule
\end{tabularx}
\end{IFAppItem}
\end{figure}

\begin{multicols}{2}[][50pt]

\textbf{CLIP update scales.}
Table~\ref{tab:step-ablation-details} compares fixed steps, global step selection, and blockwise refinement in four configurations. Steps and rounds are selected on 256 holdout training images per task, and independent diagnostic KL uses validation images. In both Iso-C configurations, global selection chooses round 2, while blockwise refinement chooses round 4, with positive steps in some blocks even after the global steps become zero in rounds 3 and 4. In eight-task TA, blockwise refinement gives lower holdout KL, while global selection gives the best diagnostic KL and test accuracy.

In Table~\ref{tab:step-ablation}, E2-b and the per-round full-step run share the Iso-C initialization and calibration samples and take a full first step. E2-b resumes adaptive selection after round 1 and selects round 3, while the per-round full-step run selects round 1.

\end{multicols}

\begin{figure}[!tbp]\IFAppFloatBody
\begin{IFAppItem}{table}
\caption{Update-scale controls on CLIP (calibration seed 0). (a) Each cell gives macro-averaged test accuracy (\%), selection-set KL, and independent diagnostic KL, with the selected round in parentheses. All strategies select the round by selection-set KL. The independent diagnostic set takes the first 256 validation images of each task (all 102 for Flowers102). (b) Per-round scales are listed up to the selected round; for the full strategy, each pair gives the global scale and the mean block scale.}
\label{tab:step-ablation-details}
\IFAppTableFont
\begin{tabular*}{\linewidth}{@{\extracolsep{\fill}}lrrrr@{}}
\toprule
\multicolumn{5}{@{}l}{\textbf{(a) Accuracy, selection-set KL, independent diagnostic KL, and selected round}}\\
Update rule & B/32$\cdot$8 TA & B/32$\cdot$8 Iso-C & B/32$\cdot$20 TA & B/16$\cdot$8 Iso-C\\
\midrule
Init. & 69.98 / 0.9816 / 0.9620 (0) & 83.82 / 0.2630 / 0.2802 (0) & 60.81 / 1.1625 / 1.1342 (0) & 88.49 / 0.1674 / 0.1860 (0)\\
Fixed $\omega=1/8$ & 82.60 / 0.4508 / 0.4369 (4) & 87.82 / 0.1354 / 0.1392 (4) & 75.74 / 0.6918 / 0.6753 (4) & 90.62 / 0.0861 / 0.1092 (4)\\
Fixed $\omega=1/4$ & 85.44 / 0.3017 / 0.2934 (4) & 88.06 / 0.1304 / 0.1303 (3) & 80.67 / 0.4938 / 0.4840 (4) & 90.70 / 0.0813 / 0.1023 (3)\\
Fixed $\omega=1/2$ & 86.92 / 0.2239 / 0.2222 (4) & 88.05 / 0.1266 / 0.1296 (1) & 83.73 / 0.3701 / 0.3624 (4) & 90.65 / 0.0825 / 0.1021 (1)\\
Fixed $\omega=1$ & 86.93 / 0.2122 / 0.2094 (4) & 87.14 / 0.1738 / 0.1714 (1) & 83.54 / 0.3706 / 0.3723 (4) & 89.64 / 0.1284 / 0.1275 (1)\\
Global only & 87.16 / 0.2102 / 0.2084 (4) & 88.09 / 0.1266 / 0.1279 (2) & 84.51 / 0.3416 / 0.3380 (4) & 90.66 / 0.0818 / 0.1009 (2)\\
Global + blockwise & 86.95 / 0.2099 / 0.2119 (4) & 88.26 / 0.1124 / 0.1204 (4) & 84.56 / 0.3382 / 0.3343 (4) & 90.99 / 0.0644 / 0.0862 (4)\\
\bottomrule
\end{tabular*}
\par\smallskip
\begin{tabular*}{\linewidth}{@{\extracolsep{\fill}}lll@{}}
\toprule
\multicolumn{3}{@{}l}{\textbf{(b) Accepted scale in each round}}\\
Config.\ and init. & Global only & Global + blockwise\\
\midrule
B/32$\cdot$8 TA & 1, 1, 0.5, 1 & 1/1.00, 1/0.73, 0.25/0.36, 0.25/0.46\\
B/32$\cdot$8 Iso-C & 0.5, 0.125 & 0.5/0.60, 0.125/0.21, 0/0.12, 0/0.08\\
B/32$\cdot$20 TA & 1, 1, 0.5, 0.5 & 1/0.90, 1/0.71, 0.5/0.54, 0.25/0.51\\
B/16$\cdot$8 Iso-C & 0.5, 0.125 & 0.5/0.56, 0.125/0.33, 0/0.05, 0/0.08\\
\bottomrule
\end{tabular*}
\end{IFAppItem}
\end{figure}

\begin{multicols}{2}[][145pt]

\begin{figure*}[!tbp]\IFAppFloatBody
\begin{IFAppItem}{table}
\caption{Warm-start controls from the Iso-C initialization on eight-task ViT-B/32 (calibration seed 0, CG cap 100). E2-b forces a full step only in the first round, resumes global and blockwise refinement from round 2, and finally selects round 3.}
\label{tab:step-ablation}
\IFAppTableFont
\begin{tabularx}{\linewidth}{@{}>{\raggedright\arraybackslash}Xcrr@{}}
\toprule
Run & \shortstack{CG warm\\start} & \shortstack{Selection-set\\KL} & \shortstack{Accuracy\\(\%)}\\
\midrule
Full pipeline & On & 0.1124 & 88.26\\
E2-a (adaptive step selection) & Off & 0.1320 & 87.92\\
E2-b (full step in first round only) & On & 0.1663 & 87.43\\
E2-c & Off & 0.2252 & 86.65\\
\bottomrule
\end{tabularx}
\end{IFAppItem}
\end{figure*}

\textbf{Local objective and network-level response.}
Tab.~\ref{tab:local-global-diagnostics} summarizes the diagnostics of single-block and network-level joint candidates; for both Iso-C groups, the diagnostic KL of the joint candidate rises under a full step and falls after step selection. This table reports candidate-level changes, whereas Tab.~\ref{tab:step-ablation-details} reports the endpoints selected by selection-set KL.

\end{multicols}

\begin{figure}[!tbp]\IFAppFloatBody
\begin{IFAppItem}{table}
\caption{Candidate-level CLIP diagnostics of local fitting and network-level KL. Sign agreement, the worsening fraction, and the rank correlation between $\Delta Q$ and $-\Delta\mathrm{KL}$ are taken from candidate summaries. The last two columns give the change in diagnostic KL under a fixed full step and after network-level step selection; negative values indicate improvement.}
\label{tab:local-global-diagnostics}
\IFAppTableFont
\begin{tabular*}{\linewidth}{@{\extracolsep{\fill}}llrrrrr@{}}
\toprule
Config.\ and init. & Candidate & Sign agreement & $Q$ down, KL up & Rank corr. & Full-step $\Delta$KL & Selected-step $\Delta$KL\\
\midrule
B/32$\cdot$8 TA & Single block & $87.0\%$ & $13.0\%$ & $+0.70$ & $-0.0286$ & $-0.0286$\\
B/32$\cdot$8 TA & Network-level joint & $93.8\%$ & $6.2\%$ & $+0.83$ & $-0.1848$ & $-0.1875$\\
B/32$\cdot$8 Iso-C & Single block & $55.8\%$ & $44.2\%$ & $+0.36$ & $-0.0065$ & $-0.0081$\\
B/32$\cdot$8 Iso-C & Network-level joint & $37.5\%$ & $62.5\%$ & $+0.14$ & $+0.0164$ & $-0.0399$\\
B/32$\cdot$20 TA & Single block & $90.9\%$ & $9.1\%$ & $+0.56$ & $-0.0266$ & $-0.0268$\\
B/32$\cdot$20 TA & Network-level joint & $87.5\%$ & $12.5\%$ & $+0.77$ & $-0.1826$ & $-0.2000$\\
B/16$\cdot$8 Iso-C & Single block & $58.2\%$ & $41.8\%$ & $+0.08$ & $-0.0032$ & $-0.0043$\\
B/16$\cdot$8 Iso-C & Network-level joint & $37.5\%$ & $62.5\%$ & $+0.21$ & $+0.0248$ & $-0.0250$\\
\bottomrule
\end{tabular*}
\end{IFAppItem}
\end{figure}

\begin{multicols}{2}[][50pt]

\IFAppHeading{Output factors and task correspondence}
\textbf{Output factors and task correspondence.}
Tab.~\ref{tab:g-factor-details} compares output-factor constructions, the selected rounds, and the KL on the two sample sets. Per-sample $\chi^2$ normalization and normalizing each matrix by its mean diagonal entry are two separate processing steps. In Tab.~\ref{tab:g-task-interventions}, with a shared $G$, accuracy in all four groups stays within 0.11 percentage points of using $A$ alone, and partially restoring the differences between tasks raises all four. After the task correspondence is permuted, all four groups score below $A$ alone and have higher independent diagnostic KL. For twenty-task B/32 TA, the independent diagnostic KL with $A$ alone, the original task $G$, and the permuted $G$ is 0.5378, 0.3343, and 0.7486, respectively. The task correspondence changes how two-sided fitting weights the remaining task residuals (Proposition~\ref{cor:input}).

\end{multicols}

\begin{figure}[!tbp]\IFAppFloatBody
\begin{IFAppItem}{table}
\caption{Output-factor constructions on CLIP (calibration seed 0). All groups use the same initialization, data, solver budget, and step-selection rule. Each cell gives macro-averaged test accuracy (\%), selection-set KL, and independent diagnostic KL, with the selected round in parentheses. The removed normalization is the per-sample $\chi^2$ normalization.}
\label{tab:g-factor-details}
\scriptsize
\setlength{\tabcolsep}{2pt}
\begin{tabular*}{\linewidth}{@{\extracolsep{\fill}}lrrrr@{}}
\toprule
Output factor & B/32$\cdot$8 TA & B/32$\cdot$8 Iso-C & B/32$\cdot$20 TA & B/16$\cdot$8 Iso-C\\
\midrule
Normalized residual $G$ & 86.95 / 0.2099 / 0.2119 (4) & 88.26 / 0.1124 / 0.1204 (4) & 84.56 / 0.3382 / 0.3343 (4) & 90.99 / 0.0644 / 0.0862 (4)\\
$G=I$ & 85.58 / 0.2736 / 0.2785 (4) & 87.55 / 0.1534 / 0.1549 (4) & 78.40 / 0.5480 / 0.5378 (4) & 90.71 / 0.0876 / 0.1014 (3)\\
Without $\chi^2$ normalization & 86.63 / 0.2241 / 0.2270 (4) & 87.96 / 0.1232 / 0.1302 (4) & 83.51 / 0.3606 / 0.3688 (4) & 90.90 / 0.0721 / 0.0924 (3)\\
Exact predictive Fisher & 87.21 / 0.1887 / 0.1924 (4) & 88.37 / 0.1039 / 0.1130 (4) & 84.92 / 0.3104 / 0.3121 (4) & 91.07 / 0.0607 / 0.0812 (3)\\
Monte Carlo Fisher & 86.90 / 0.2046 / 0.2115 (4) & 88.34 / 0.1074 / 0.1203 (3) & 84.30 / 0.3340 / 0.3330 (4) & 90.98 / 0.0624 / 0.0873 (3)\\
Empirical Fisher & 86.55 / 0.2242 / 0.2243 (4) & 87.95 / 0.1238 / 0.1305 (4) & 83.36 / 0.3625 / 0.3739 (4) & 90.86 / 0.0704 / 0.0900 (2)\\
Layer-output activation second moment & 77.69 / 0.5940 / 0.6013 (4) & 85.57 / 0.1973 / 0.2116 (4) & 67.68 / 0.9265 / 0.9025 (4) & 89.69 / 0.1139 / 0.1434 (4)\\
Cross-task permuted $G$ & 81.88 / 0.4052 / 0.4135 (4) & 86.55 / 0.1753 / 0.1957 (4) & 72.96 / 0.7666 / 0.7486 (4) & 90.23 / 0.1025 / 0.1165 (4)\\
\bottomrule
\end{tabular*}
\end{IFAppItem}
\end{figure}

\begin{figure}[!tbp]\IFAppFloatBody
\begin{IFAppItem}{table}
\caption{Network-level interventions on CLIP task output factors (calibration seed 0). $\eta$ is the fraction of the difference between each task's $G_t$ and the within-layer mean that is retained. The diagnostic KL reduction is the endpoint diagnostic KL with $A$ only minus that with the correctly paired $G$; positive values indicate improvement.}
\label{tab:g-task-interventions}
\IFAppTableFont
\begin{tabular*}{\linewidth}{@{\extracolsep{\fill}}lrrrrrrrr@{}}
\toprule
 & & & & \multicolumn{5}{c}{Test accuracy (\%)}\\
\cmidrule(lr){5-9}
Config.\ and init. & $G$ heterogeneity & Input overlap & Diagnostic KL reduction & $A$ only & Shared $G$ & $\eta=0.5$ & Original task $G$ & Permuted $G$\\
\midrule
B/32$\cdot$8 TA & 0.552 & 0.782 & $+0.0666$ & 85.58 & 85.47 & 86.54 & 86.95 & 81.88\\
B/32$\cdot$8 Iso-C & 0.571 & 0.755 & $+0.0345$ & 87.55 & 87.59 & 88.08 & 88.26 & 86.55\\
B/32$\cdot$20 TA & 0.729 & 0.732 & $+0.2035$ & 78.40 & 78.32 & 83.45 & 84.56 & 72.96\\
B/16$\cdot$8 Iso-C & 0.658 & 0.793 & $+0.0152$ & 90.71 & 90.76 & 90.85 & 90.99 & 90.23\\
\bottomrule
\end{tabular*}
\end{IFAppItem}
\end{figure}

\begin{multicols}{2}[][50pt]

\textbf{Reproducibility, shrinkage, and runtime of output factors.}
Tab.~\ref{tab:g-factor-seeds} reports paired results for four estimators. Exact predictive Fisher yields higher accuracy in all 12 seed pairs across the four groups, and at calibration seed 0 its independent diagnostic KL is also lower than that of the default residual $G$ in all four groups. Tab.~\ref{tab:g-shrinkage} gives a single-run shrinkage sweep for the residual $G$, in which a fixed $\lambda=0.25$ scores 0.14--0.32 percentage points higher than Ledoit--Wolf.

\end{multicols}

\begin{figure}[!tbp]\IFAppFloatBody
\begin{IFAppItem}{table}
\caption{CLIP macro-averaged test accuracy (\%) of four output factors over three paired calibration seeds. The last row of each group gives the mean and sample standard deviation.}
\label{tab:g-factor-seeds}
\IFAppTableFont
\begin{tabular*}{\linewidth}{@{\extracolsep{\fill}}llrrrr@{}}
\toprule
Output factor & Seed & \shortstack{B/32$\cdot$8\\TA} & \shortstack{B/32$\cdot$8\\Iso-C} & \shortstack{B/32$\cdot$20\\TA} & \shortstack{B/16$\cdot$8\\Iso-C}\\
\midrule
Normalized residual $G$ & 0 & 86.95 & 88.26 & 84.56 & 90.99\\
 & 1 & 86.96 & 88.43 & 84.62 & 91.16\\
 & 2 & 86.97 & 88.17 & 84.40 & 91.16\\
 & Mean $\pm$ SD & \IFAppScore{86.96}{0.01} & \IFAppScore{88.29}{0.13} & \IFAppScore{84.53}{0.11} & \IFAppScore{91.10}{0.10}\\
\addlinespace[3pt]
Exact predictive Fisher & 0 & 87.21 & 88.37 & 84.92 & 91.07\\
 & 1 & 87.26 & 88.52 & 84.95 & 91.27\\
 & 2 & 87.32 & 88.35 & 84.97 & 91.20\\
 & Mean $\pm$ SD & \IFAppScore{87.26}{0.05} & \IFAppScore{88.41}{0.10} & \IFAppScore{84.95}{0.03} & \IFAppScore{91.18}{0.10}\\
\addlinespace[3pt]
Monte Carlo Fisher & 0 & 86.90 & 88.34 & 84.30 & 90.98\\
 & 1 & 86.88 & 88.40 & 84.38 & 91.09\\
 & 2 & 86.82 & 88.13 & 84.43 & 91.08\\
 & Mean $\pm$ SD & \IFAppScore{86.87}{0.04} & \IFAppScore{88.29}{0.14} & \IFAppScore{84.37}{0.06} & \IFAppScore{91.05}{0.06}\\
\addlinespace[3pt]
Empirical Fisher & 0 & 86.55 & 87.95 & 83.36 & 90.86\\
 & 1 & 86.53 & 88.16 & 83.70 & 90.97\\
 & 2 & 86.56 & 87.98 & 83.60 & 90.95\\
 & Mean $\pm$ SD & \IFAppScore{86.55}{0.02} & \IFAppScore{88.03}{0.11} & \IFAppScore{83.55}{0.17} & \IFAppScore{90.93}{0.06}\\
\bottomrule
\end{tabular*}
\end{IFAppItem}
\end{figure}

\begin{multicols}{2}[][145pt]

\begin{figure*}[!tbp]\IFAppFloatBody
\begin{IFAppItem}{table}
\caption{Shrinkage-strength sweep for the normalized residual $G$ (calibration seed 0, macro-averaged test accuracy, \%). The fixed coefficient $\lambda$ controls the degree of shrinkage toward the identity matrix; Ledoit--Wolf estimates the shrinkage coefficient automatically.}
\label{tab:g-shrinkage}
\IFAppTableFont
\begin{tabular*}{\linewidth}{@{\extracolsep{\fill}}lrrrr@{}}
\toprule
Shrinkage & \shortstack{B/32$\cdot$8\\TA} & \shortstack{B/32$\cdot$8\\Iso-C} & \shortstack{B/32$\cdot$20\\TA} & \shortstack{B/16$\cdot$8\\Iso-C}\\
\midrule
Ledoit--Wolf & 86.95 & 88.26 & 84.56 & 90.99\\
$\lambda=0$ & 87.06 & 88.54 & 84.77 & 91.29\\
$\lambda=0.25$ & 87.27 & 88.40 & 84.78 & 91.23\\
$\lambda=0.5$ & 87.03 & 88.27 & 84.22 & 91.13\\
$\lambda=0.75$ & 86.75 & 88.05 & 83.34 & 90.87\\
$\lambda=1$ & 85.58 & 87.55 & 78.40 & 90.71\\
\bottomrule
\end{tabular*}
\end{IFAppItem}
\end{figure*}

\IFAppHeading{Solver budgets and computation}
\textbf{CLIP solver budget and calibration seeds.}
Tab.~\ref{tab:cg-sensitivity} varies the CG cap and initial guess. Increasing CG25 to CG100 improves eight-task WA and twenty-task TA by 1.23 and 2.58 percentage points, while reducing the two Iso-C scores by 0.22 and 0.24. At CG100, current-weight warm starts outperform zero initialization by 1.76--12.93 points. Increasing CG100 to CG400 changes holdout KL from 0.1124 to 0.1223 for eight-task B/32 Iso-C and from 0.2063 to 0.1902 for WA. Extending four rounds to eight changes accuracy by 0--0.20 points; four settings select round eight and two select round four (Tab.~\ref{tab:outer-rounds}). Across seeds 0--2, Iso-C scores 88.26\%, 88.43\%, and 88.17\%, versus WA scores of 87.02\%, 87.02\%, and 86.95\%, giving paired gains of 1.22--1.41 points.

\end{multicols}

\begin{figure}[!tbp]\IFAppFloatBody
\begin{IFAppItem}{table}
\caption{Sensitivity to numerical budgets on CLIP (seed 0, accuracy in \%). (a) Per-round CG cap and initial guess; ranks are within each column. (b) Round cap; parentheses give the selected round. Endpoints are selected by holdout KL.}
\label{tab:solver-sensitivity}
\IFAppTableFont
\begin{minipage}[t]{0.53\linewidth}\vspace{0pt}\IFAppPanelLabel{tab:cg-sensitivity}{a}\textbf{(a) CG cap and initial guess}\par\smallskip
\begin{tabular*}{\linewidth}{@{\extracolsep{\fill}}lrrrr@{}}
\toprule
CG cap / initial guess & \shortstack{B/32$\cdot$8\\Iso-C} & \shortstack{B/32$\cdot$8\\WA} & \shortstack{B/32$\cdot$20\\TA} & \shortstack{B/16$\cdot$8\\Iso-C}\\
\midrule
25 / current weights & \best{88.48} & 85.79 & 81.98 & \best{91.23}\\
50 / current weights & \second{88.44} & 86.58 & 83.81 & \second{91.09}\\
100 / current weights & 88.26 & 87.02 & 84.56 & 90.99\\
200 / current weights & 88.25 & 87.16 & \second{84.79} & 90.92\\
400 / current weights & 88.23 & \best{87.23} & \best{84.81} & 90.92\\
100 / expert-weight mean & 87.92 & 86.86 & 84.23 & 90.78\\
100 / zero & 86.20 & 77.99 & 71.63 & 89.23\\
400 / expert-weight mean & 88.16 & \second{87.22} & 84.75 & 90.94\\
\bottomrule
\end{tabular*}
\end{minipage}\hfill\begin{minipage}[t]{0.44\linewidth}\vspace{0pt}\IFAppPanelLabel{tab:outer-rounds}{b}\textbf{(b) Round cap}\par\smallskip
\begin{tabular*}{\linewidth}{@{\extracolsep{\fill}}lrr@{}}
\toprule
Config. / Init. & \shortstack{Up to four\\rounds} & \shortstack{Up to eight rounds\\(selected round)}\\
\midrule
B/32$\cdot$8 Iso-C & 88.26 & 88.27 (8)\\
B/32$\cdot$8 TSV-M & 87.80 & 87.82 (8)\\
B/32$\cdot$8 TA & 86.95 & 87.09 (8)\\
B/32$\cdot$20 Iso-C & 85.15 & 85.15 (4)\\
B/32$\cdot$20 TA & 84.56 & 84.76 (8)\\
B/16$\cdot$8 Iso-C & 90.99 & 90.99 (4)\\
\bottomrule
\end{tabular*}
\end{minipage}
\end{IFAppItem}
\end{figure}

\begin{multicols}{2}[][50pt]

The collection timings in Tab.~\ref{tab:g-factor-runtime} use the same model state and 256 statistics images per task, and cover all linear layers. Exact predictive Fisher backpropagates every class weighted by its predicted probability, and Monte Carlo Fisher samples four labels per image. The timing of the layer-output second moment includes the default backpropagation of the original implementation. The pure-$A$ reference takes 6.4 seconds in the first timing batch and 6.5 seconds in the second. A single total collection with the default residual $G$ takes 13.9 and 14.2 seconds in the two batches, respectively. The IF-Merge pipeline with exact predictive Fisher takes 18.8 minutes longer than four rounds with the residual $G$, 18.7 minutes of which are spent on statistics collection. The eight-round residual-$G$ pipeline and the exact-Fisher pipeline take 20.0 and 29.1 minutes, respectively.

\end{multicols}

\begin{figure}[!tbp]\IFAppFloatBody
\begin{IFAppItem}{table}
\caption{Same-GPU runtime on eight-task ViT-B/32 from the Iso-C initialization (RTX 4090, batch 32, FP32). Collection times are medians of three runs, and the $G$ time is obtained by subtracting the pure-$A$ collection time from the same timing batch. Memory is the additional peak during statistics collection. Timing of the full IF-Merge pipeline stops at the selected endpoint; accuracy is evaluated separately on the test set.}
\label{tab:g-factor-runtime}
\IFAppTableFont
\begin{tabular*}{\linewidth}{@{\extracolsep{\fill}}lrrrrrrrrr@{}}
\toprule
 & \multicolumn{4}{c}{Single statistics collection} & \multicolumn{5}{c}{IF-Merge pipeline}\\
\cmidrule(lr){2-5}\cmidrule(lr){6-10}
Output factor & \shortstack{Total\\(s)} & \shortstack{$G$\\(s)} & \shortstack{Extra mem.\\(GiB)} & \shortstack{Timing\\batch} & \shortstack{Total\\(min)} & \shortstack{Stats.\\(min)} & Round & Selection-set KL & Accuracy (\%)\\
\midrule
Normalized residual $G$ (four rounds) & 13.9 & 7.5 & 3.08 & 1 & 10.3 & 1.0 & 4 & 0.1124 & 88.26\\
$G=I$ & 6.4 & -- & 3.25 & 1 & 9.2 & 0.5 & 4 & 0.1534 & 87.55\\
Without $\chi^2$ normalization & 14.1 & 7.6 & 3.07 & 2 & 10.4 & 1.0 & 4 & 0.1232 & 87.96\\
Exact predictive Fisher & 294.7 & 288.3 & 3.07 & 1 & 29.1 & 19.7 & 4 & 0.1039 & 88.37\\
Monte Carlo Fisher & 22.4 & 16.0 & 3.07 & 1 & 11.0 & 1.6 & 3 & 0.1074 & 88.34\\
Empirical Fisher & 13.8 & 7.4 & 3.07 & 1 & 10.1 & 1.0 & 4 & 0.1238 & 87.95\\
Layer-output activation second moment & 14.5 & 8.1 & 2.52 & 2 & 10.2 & 1.0 & 4 & 0.1973 & 85.57\\
Cross-task permuted $G$ & 14.1 & 7.6 & 3.07 & 2 & 10.3 & 1.0 & 4 & 0.1753 & 86.55\\
Normalized residual $G$ (eight rounds) & -- & -- & -- & -- & 20.0 & 2.0 & 8 & 0.1119 & 88.27\\
\bottomrule
\end{tabular*}
\end{IFAppItem}
\end{figure}

\FloatBarrier

\par\addvspace{7pt}\begin{multicols}{2}[][100pt]

\subsection{Endpoint Analyses}

\IFAppHeading{Prediction agreement and activation-space distances}
\IFAppAnchor\label{sec:endpoint-protocol}

\textbf{CLIP endpoint comparison protocol.}
All endpoints are selected by each run's holdout teacher KL. Tab.~\ref{tab:endpoint-prediction-details} reports top-1 prediction disagreement on a common set of 1,024 test images per task, averaging first with equal weight over tasks and then over the designated initialization pairs within each setting. The overall value across the nine settings weights the settings equally. Ordinary initializations comprise WA, TA, TIES, RegMean, AdaMerging, and RegMean++; spectral initializations are Iso-C and Iso-CTS; and subspace initializations are TSV-M and WUDI. Eight-task B/32 and eight-task B/16 cover ten initializations; on 20-task B/32, TA with coefficient $1/20$ yields the same model as WA and is counted as a single initialization. The remaining six settings cover WA, TA, and Iso-CTS.

\end{multicols}

\begin{figure}[!tbp]\IFAppFloatBody
\begin{IFAppItem}{table}
\caption{Full prediction disagreement (\%) of CLIP endpoints on 1,024 test images per task, averaged over initialization pairs within each group. Ordinary initializations are WA, TA, TIES, RegMean, AdaMerging, and RegMean++; spectral initializations are Iso-C and Iso-CTS; subspace initializations are TSV-M and WUDI. Each setting uses its existing runs. Dashes denote unreported pairs.}
\label{tab:endpoint-prediction-details}
\IFAppTableFont
\begin{tabular*}{\linewidth}{@{\extracolsep{\fill}}lrrrrrrr@{}}
\toprule
Setting & Initializations & Ordinary, initial & Ordinary, final & Ordinary--spectral & Iso-C--Iso-CTS & Ordinary--subspace & Subspace--spectral\\
\midrule
B/32 $\cdot$ 8 & 10 & 19.4 & 3.0 & 5.7 & 2.8 & 4.0 & 4.5\\
B/32 $\cdot$ 14 & 3 & 7.5 & 2.0 & 7.7 & -- & -- & --\\
B/32 $\cdot$ 20 & 9 & 22.5 & 3.2 & 5.7 & 3.7 & 3.5 & 5.0\\
B/16 $\cdot$ 8 & 10 & 15.4 & 2.1 & 4.6 & 2.0 & 3.5 & 3.3\\
B/16 $\cdot$ 14 & 3 & 14.5 & 1.7 & 7.1 & -- & -- & --\\
B/16 $\cdot$ 20 & 3 & 14.0 & 2.3 & 6.4 & -- & -- & --\\
L/14 $\cdot$ 8 & 3 & 13.0 & 0.9 & 4.2 & -- & -- & --\\
L/14 $\cdot$ 14 & 3 & 14.5 & 1.1 & 5.0 & -- & -- & --\\
L/14 $\cdot$ 20 & 3 & 12.2 & 1.1 & 5.0 & -- & -- & --\\
\bottomrule
\end{tabular*}
\end{IFAppItem}
\end{figure}

\begin{multicols}{2}[][50pt]

\textbf{CLIP endpoint distances and directions.}
Table~\ref{tab:endpoint-distance-details} measures distances in the shared parameter coordinates of blocks 2--11. The input-weighted metric applies each weight difference to common reference inputs, with per-layer activation-response energy $\mathbb E\|(\Delta W)^\top h^{\rm ref}\|_2^2$. Both distances are normalized by the mean pretrained-to-expert distance under the corresponding metric. Six pairs among WA, TA, TIES, and AdaMerging compare initial states and endpoints at seed 0, and four same-initialization pairs with resampled calibration images provide a calibration reference. The table also gives pairs involving RegMean, spectral, or subspace initializations, distances between experts, and joint-training references.
Tab.~\ref{tab:distance-seeds} gives the pairwise results for seeds 1 and 2 and the three-seed summaries. All 18 within-seed pairs have larger raw distances and smaller input-weighted distances.

\end{multicols}

\begin{figure}[!tbp]\IFAppFloatBody
\begin{IFAppItem}{table}
\caption{CLIP distance analysis for transformer blocks 2--11. (a) Distance references: medians (ranges). (b) Pairwise distances for seeds 1 and 2. (c) Medians over six pairs at each seed, with the mean and sample SD over seeds 0--2. Each distance is normalized by the mean pretrained-to-expert distance under the same metric. The ordinary four initializations are WA, TA, TIES, and AdaMerging; the RegMean family comprises RegMean and RegMean++. Gray shading marks the same-initialization reference with different calibration images. Panels (b) and (c) use the same reference inputs and normalization as (a), with 64 test images per task drawn using seed 7.}
\label{tab:endpoint-distance-details}
\IFAppTableFont\renewcommand{\arraystretch}{1.0}
\textbf{(a) Distance references}\par\smallskip
\begin{NiceTabularX}{\linewidth}{lX[l]rrr}
\CodeBefore
  \rowcolor{IFCategoryFill}{8}
\Body
\toprule
Setting & Pair type & \# & Raw weights & Input-weighted\\
\midrule
B/32 $\cdot$ 8 & Between experts & 28 & 1.41 (1.24--1.59) & 1.40 (1.24--1.50)\\
B/32 $\cdot$ 8 & Ordinary four, initial states & 6 & 0.80 (0.38--0.94) & 0.75 (0.39--1.17)\\
B/32 $\cdot$ 8 & Ordinary four, endpoints & 6 & 1.14 (1.04--1.34) & 0.24 (0.22--0.29)\\
B/32 $\cdot$ 8 & With spectral or subspace init., endpoints & 22 & 2.28 (1.74--3.20) & 0.90 (0.69--1.35)\\
B/32 $\cdot$ 8 & With RegMean family, initial states & 17 & 7.58 (4.89--8.36) & 0.98 (0.29--1.75)\\
B/32 $\cdot$ 8 & With RegMean family, endpoints & 17 & 7.07 (4.59--7.74) & 0.36 (0.26--1.30)\\
B/32 $\cdot$ 8 & Same init., different calibration images & 4 & 1.66 (1.30--1.86) & 0.39 (0.37--0.42)\\
\midrule
B/32 $\cdot$ 8 & Initialization to its IF endpoint & 10 & 2.20 (1.42--2.62) & 0.70 (0.31--1.26)\\
B/32 $\cdot$ 8 & Initialization to its KD endpoint & 6 & 0.17 (0.12--0.37) & 0.20 (0.14--0.43)\\
B/32 $\cdot$ 8 & IF endpoints vs.\ joint training seed 0 (excl.\ RegMean family) & 8 & 2.73 (2.57--3.20) & 1.47 (1.45--1.75)\\
B/32 $\cdot$ 8 & Joint training vs.\ pretrained & 3 & 1.28 (1.28) & 1.31 (1.31)\\
\midrule
B/32 $\cdot$ 20 & Between experts & 190 & 1.41 (1.07--1.67) & 1.40 (1.09--1.67)\\
B/16 $\cdot$ 8 & Between experts & 28 & 1.41 (1.21--1.62) & 1.40 (1.20--1.52)\\
\bottomrule
\end{NiceTabularX}
\par\medskip
\label{tab:distance-seeds}
\IFAppTableFont
\textbf{(b) Pairwise distances}\par\smallskip
\begin{tabular*}{\linewidth}{@{\extracolsep{\fill}}lrrrrrr@{}}
\toprule
Pair & Raw init. & Raw s1 & Raw s2 & Input init. & Input s1 & Input s2\\
\midrule
WA / TA & 0.38 & 1.03 & 1.17 & 0.39 & 0.25 & 0.26\\
WA / TIES & 0.94 & 1.01 & 1.20 & 0.73 & 0.21 & 0.25\\
WA / AdaMerging & 0.84 & 1.05 & 0.99 & 1.17 & 0.29 & 0.22\\
TA / TIES & 0.76 & 1.17 & 0.97 & 0.46 & 0.27 & 0.20\\
TA / AdaMerging & 0.63 & 1.19 & 1.17 & 0.84 & 0.31 & 0.25\\
TIES / AdaMerging & 0.90 & 1.27 & 1.22 & 0.76 & 0.31 & 0.25\\
Median & 0.80 & 1.11 & 1.17 & 0.75 & 0.28 & 0.25\\
\bottomrule
\end{tabular*}
\par\smallskip\textbf{(c) Per-seed summaries}\par\smallskip
\begin{tabular*}{\linewidth}{@{\extracolsep{\fill}}lrrr@{}}
\toprule
Seed & Raw median (range) & Input median (range) & Raw up / input down\\
\midrule
0 & 1.14 (1.04--1.34) & 0.24 (0.22--0.29) & 6/6\\
1 & 1.11 (1.01--1.27) & 0.28 (0.21--0.31) & 6/6\\
2 & 1.17 (0.97--1.22) & 0.25 (0.20--0.26) & 6/6\\
Mean $\pm$ SD & \IFAppScore{1.14}{0.03} & \IFAppScore{0.26}{0.02} & 18/18\\
\bottomrule
\end{tabular*}
\end{IFAppItem}
\end{figure}

\begin{multicols}{2}[][50pt]

\IFAppHeading{Spectral bands and transplants}
\textbf{Spectral bands and transplant details.}
For each matrix, we apply SVD to the sum of the expert task increments and partition the spectrum into bands by singular value. Denoting the initialization difference and the endpoint difference within band $S$ by $\Delta^0_S$ and $\Delta^{\rm end}_S$, we compute
\begin{equation}
\rho_S=\frac{\langle\Delta^{\rm end}_S,\Delta^0_S\rangle}
{\|\Delta^0_S\|_F^2}.
\label{eq:endpoint-retention}
\end{equation}
A coefficient of $1$ means the projection along the original initialization-difference direction is fully retained, and $0$ means this projection vanishes. Tab.~\ref{tab:spectral-retention-details} reports medians over 74 matrices for four bands: the top 1\%, 1--10\%, 10--50\%, and bottom 50\%. KD uses the control branch of this banding experiment, and the random reference permutes the same set of singular directions with matched bandwidths 20 times. Across the nine initialization pairs, the coefficient of the bottom-half band exceeds that of the top-1\% band by 0.09--0.75. Tab.~\ref{tab:spectral-scale-spread} further gives the band magnitude spread ratios for different settings.
Tab.~\ref{tab:spectral-transplant-seeds} adds the three-seed transplant records and summarizes interventions relative to the same-seed unmodified endpoints.

Tab.~\ref{tab:proxy-interventions}a first constructs mixed initializations and then runs the full IF-Merge, whereas Tab.~\ref{tab:proxy-interventions}b directly modifies the selected endpoints. For transplants, the head and tail are the top 10\% and bottom 90\%, respectively; endpoint transplants are measured in units of each component's original magnitude and exclude nine amplified matrices. The full frozen-parameter swaps, bidirectional initialization combinations, and whole-block replacements are given in Tab.~\ref{tab:start-transfer-details}. Raw parameter distance, common-input response, and spectral band location characterize the magnitude, local effect, and structure of the differences, respectively.

\textbf{Proxy constraints and accepted updates.}
At the WA endpoint, the directional derivatives of holdout KL along the tail and head are $-0.167$ and $-0.032$, respectively, in units of each component's original magnitude. The corresponding tail-to-head ratio of proxy curvature is 0.0128, or 0.0132 after excluding the nine amplified matrices. The smaller proxy curvature of the tail, together with the network-level gain after transplantation, indicates that the strength of local constraints and the behavioral role of the retained components should be examined jointly. The bottom-half coefficients of the first-round candidates are 0.44 under CG100 and 0.01 under CG400; in blocks that accept a full step, the endpoint coefficients are 0.36 and 0.06, with final accuracies of 88.26\% and 88.23\%. This comparison separately records the changes in the solve, the accepted update, and the final performance.

\end{multicols}

\begin{figure}[!tbp]\IFAppFloatBody
\begin{IFAppItem}{table}
\caption{Full band projection coefficients on eight-task CLIP ViT-B/32. Each coefficient is computed along the initialization-difference direction and is the median over 74 matrices. The last two rows are joint-training and random-band references; random bands use 20 permutations. The KD columns reuse the distillation control of this band experiment.}
\label{tab:spectral-retention-details}
\IFAppTableFont
\begin{tabular*}{\linewidth}{@{\extracolsep{\fill}}lrrrrrr@{}}
\toprule
 & \multicolumn{4}{c}{IF-Merge or reference} & \multicolumn{2}{c}{KD}\\
\cmidrule(lr){2-5}\cmidrule(lr){6-7}
Init.\ pair & Top 1\% & 1--10\% & 10--50\% & Bottom 50\% & Top 1\% & Bottom 50\%\\
\midrule
Iso-C--WA & $-0.08$ & 0.16 & 0.44 & 0.67 & 0.92 & 1.00\\
Iso-C--TA & 0.09 & 0.26 & 0.50 & 0.68 & 0.97 & 1.00\\
Iso-C--TIES & 0.18 & 0.39 & 0.51 & 0.68 & -- & --\\
Iso-C--RegMean & 0.56 & 0.52 & 0.58 & 0.77 & 0.99 & 1.00\\
WUDI--WA & 0.05 & 0.13 & 0.24 & 0.52 & 0.93 & 1.00\\
TSV-M--WA & 0.01 & 0.04 & 0.15 & 0.45 & 0.92 & 1.00\\
WA--TA & $-0.04$ & $-0.02$ & 0.00 & 0.05 & 0.86 & 0.98\\
WA--RegMean & 0.01 & 0.05 & 0.17 & 0.58 & 0.91 & 1.00\\
TA--RegMean & 0.11 & 0.12 & 0.23 & 0.59 & 0.98 & 1.00\\
\midrule
Joint training (Iso-C vs.\ averaged init.) & 0.58 & 0.82 & 0.94 & 0.99 & -- & --\\
Iso-C--WA (random bands) & 0.49 & 0.49 & 0.50 & 0.50 & -- & --\\
\bottomrule
\end{tabular*}
\end{IFAppItem}
\end{figure}

\begin{figure}[!tbp]\IFAppFloatBody
\begin{IFAppItem}{table}
\caption{Band magnitude spread ratios across nine CLIP configurations. For each ordinary initialization, we take the median magnitude of its displacement from the pretrained model within the band, then compute the ratio of the maximum to the minimum across initializations. Six-initialization groups comprise WA, TA, TIES, RegMean, AdaMerging, and RegMean++; two-initialization groups comprise WA and TA.}
\label{tab:spectral-scale-spread}
\IFAppTableFont
\begin{tabular*}{\linewidth}{@{\extracolsep{\fill}}lrrrrr@{}}
\toprule
 & & \multicolumn{2}{c}{Initializations} & \multicolumn{2}{c}{Endpoints}\\
\cmidrule(lr){3-4}\cmidrule(lr){5-6}
Setting & Count & Top 1\% & Bottom 50\% & Top 1\% & Bottom 50\%\\
\midrule
B/32 $\cdot$ 8 & 6 & 2.57 & 2.60 & 1.09 & 1.08\\
B/32 $\cdot$ 14 & 2 & 1.40 & 1.40 & 1.03 & 1.02\\
B/32 $\cdot$ 20 & 6 & 3.74 & 3.74 & 1.14 & 1.22\\
B/16 $\cdot$ 8 & 6 & 2.88 & 2.68 & 1.09 & 1.16\\
B/16 $\cdot$ 14 & 2 & 2.10 & 2.10 & 1.05 & 1.11\\
B/16 $\cdot$ 20 & 2 & 2.00 & 2.00 & 1.02 & 1.10\\
L/14 $\cdot$ 8 & 2 & 2.40 & 2.40 & 1.02 & 1.11\\
L/14 $\cdot$ 14 & 2 & 2.80 & 2.80 & 1.04 & 1.13\\
L/14 $\cdot$ 20 & 2 & 2.00 & 2.00 & 1.03 & 1.07\\
\bottomrule
\end{tabular*}
\end{IFAppItem}
\end{figure}

\begin{figure}[!tbp]\IFAppFloatBody
\begin{IFAppItem}{table}
\caption{Spectral transplants on eight-task ViT-B/32. (a) Additional seed-0 initialization controls. (b) Mixed initialization followed by IF-Merge: accuracy (\%) / holdout KL for seeds 0--2. (c) Direct endpoint changes relative to the same-seed unmodified endpoint. H/T denote the top 10\% / remaining 90\% singular directions; Random is energy-matched with a flat spectrum. The final columns summarize seed means and sample SDs.}
\label{tab:start-transfer-details}\label{tab:spectral-transplant-seeds}
\IFAppTableFont\renewcommand{\arraystretch}{0.98}
\textbf{(a) Additional initialization controls (seed 0)}\par\smallskip
\begin{tabularx}{\linewidth}{@{}>{\raggedright\arraybackslash}p{0.60\linewidth}*{2}{>{\raggedleft\arraybackslash}X}@{}}
\toprule
Merging init.\ & \shortstack{Holdout KL\\$\downarrow$} & \shortstack{Test (\%)\\$\uparrow$}\\
\midrule
WA & 0.2063 & 87.02\\
Iso-C & 0.1124 & 88.26\\
\midrule
WA linear layers + Iso-C frozen params & 0.2088 & 87.00\\
Iso-C linear layers + WA frozen params & 0.1105 & 88.35\\
WA with six protected Iso-C blocks & 0.1200 & 88.32\\
WA with eight Iso-C blocks without a full first-round step & 0.1156 & 88.22\\
\bottomrule
\end{tabularx}

\par\smallskip
\textbf{(b) Spectral transplant at initialization: accuracy (\%) / holdout KL}\par\smallskip
\begin{tabular*}{\linewidth}{@{\extracolsep{\fill}}lrrrrr@{}}
\toprule
Initialization & Seed 0 & Seed 1 & Seed 2 & Acc. mean $\pm$ SD & KL mean $\pm$ SD\\
\midrule
WA & 87.02 / 0.2063 & 87.02 / 0.1806 & 86.95 / 0.1987 & \IFAppScore{87.00}{0.04} & \IFAppScore{0.1952}{0.0132}\\
Iso-C & 88.26 / 0.1124 & 88.43 / 0.0890 & 88.17 / 0.1110 & \IFAppScore{88.29}{0.13} & \IFAppScore{0.1041}{0.0131}\\
\midrule
WA-H + Iso-C-T & 87.60 / 0.1458 & 87.81 / 0.1203 & 87.67 / 0.1373 & \IFAppScore{87.69}{0.11} & \IFAppScore{0.1345}{0.0130}\\
Iso-C-H + WA-T & 87.01 / 0.2048 & 87.12 / 0.1767 & 86.90 / 0.1947 & \IFAppScore{87.01}{0.11} & \IFAppScore{0.1921}{0.0142}\\
WA-H + Random & 86.94 / 0.2110 & 86.98 / 0.1804 & 86.86 / 0.2032 & \IFAppScore{86.93}{0.06} & \IFAppScore{0.1982}{0.0159}\\
\bottomrule
\end{tabular*}
\par\smallskip\textbf{(c) Endpoint transplant: $\Delta$accuracy (\%) / $\Delta$holdout KL}\par\smallskip
\begin{tabular*}{\linewidth}{@{\extracolsep{\fill}}llrrrrr@{}}
\toprule
Part & Intervention & Seed 0 & Seed 1 & Seed 2 & $\Delta$Acc. & $\Delta$KL\\
\midrule
Head & Add to WA & +0.14 / -0.0188 & +0.29 / -0.0100 & +0.23 / -0.0122 & \IFAppScore{+0.22}{0.08} & \IFAppScore{-0.0137}{0.0046}\\
Head & Remove from Iso-C & -0.20 / +0.0109 & -0.30 / +0.0094 & -0.25 / +0.0084 & \IFAppScore{-0.25}{0.05} & \IFAppScore{+0.0096}{0.0013}\\
\addlinespace[3pt]
Tail & Add to WA & +1.46 / -0.1071 & +1.65 / -0.1003 & +1.54 / -0.1039 & \IFAppScore{+1.55}{0.10} & \IFAppScore{-0.1038}{0.0034}\\
Tail & Remove from Iso-C & -1.59 / +0.1105 & -1.79 / +0.1101 & -1.64 / +0.1141 & \IFAppScore{-1.67}{0.10} & \IFAppScore{+0.1116}{0.0022}\\
\addlinespace[3pt]
Full & Add to WA & +1.28 / -0.0945 & +1.44 / -0.0921 & +1.24 / -0.0883 & \IFAppScore{+1.32}{0.11} & \IFAppScore{-0.0916}{0.0031}\\
Full & Remove from Iso-C & -1.26 / +0.0947 & -1.41 / +0.0913 & -1.21 / +0.0890 & \IFAppScore{-1.29}{0.10} & \IFAppScore{+0.0917}{0.0029}\\
\bottomrule
\end{tabular*}

\end{IFAppItem}
\end{figure}

\begin{figure}[!tbp]\IFAppFloatBody
\begin{IFAppItem}{table}
\caption{Retention of initialization differences in the bottom-half spectral band on eight-task ViT-B/32. The first two columns summarize blocks accepting a full step, with and without amplified matrices. The last column reports the first-round solution before update selection.}
\label{tab:spectral-solver-details}
\IFAppTableFont
\begin{tabular*}{\linewidth}{@{\extracolsep{\fill}}lrrr@{}}
\toprule
Iso-C run & All matrices & Excluding amplified & First-round solution\\
\midrule
CG100 & 0.36 & 0.34 & 0.44\\
CG400 & 0.06 & 0.03 & 0.01\\
No warm start & -0.02 & -0.03 & -0.03\\
Full-step control & 0.35 & 0.34 & 0.44\\
\bottomrule
\end{tabular*}
\end{IFAppItem}
\end{figure}

\begin{multicols}{2}[][50pt]

\IFAppHeading{Loss connectivity}
\textbf{CLIP interpolation paths.}
Tab.~\ref{tab:endpoint-paths-full} reports all 14 paths by endpoint type, with group maxima alongside the individual records. Each path is $\theta(\lambda)=(1-\lambda)\theta_i+\lambda\theta_j$, sampled at $\lambda=0,0.1,\ldots,1$. The common evaluation loss is the task-averaged cross-entropy $L_{\rm CE}$ on the same test images with the same classification heads. With the endpoint chord $c_{ij}(\lambda)=(1-\lambda)L_{\rm CE}(\theta_i)+\lambda L_{\rm CE}(\theta_j)$, the CE loss barrier is
\begin{equation}
B_{\rm CE}(i,j)=
\max_{\lambda\in\{0,0.1,\ldots,1\}}
\bigl[L_{\rm CE}(\theta(\lambda))-c_{ij}(\lambda)\bigr].
\end{equation}
The accuracy barrier is the maximum of the endpoint chord minus the path accuracy, reported for task-averaged accuracy and worst-task accuracy. A zero CE loss barrier means that, at the sampling resolution and reported precision, the path loss does not exceed the endpoint chord. The five paths between IF endpoints link the endpoints of WA, TA, TIES, RegMean, and Iso-C into a connected graph, and the six paths to joint training further connect the corresponding training solutions. The teacher KL columns report the endpoint values and the minimum over sampled points; a lower KL at interior points suggests that the endpoint predictions may be complementary.

\end{multicols}

\begin{figure}[!tbp]\IFAppFloatBody
\begin{IFAppItem}{table}
\caption{All 14 interpolation paths on eight-task CLIP ViT-B/32. Each path uses 11 points and, by default, 1,024 test images per task. Accuracy barriers are in percentage points. Expert KL lists the left endpoint, the sampled minimum, and the right endpoint. IF($x$) denotes the endpoint obtained from $x$, and MTL is the solution after 3,000 joint-training steps. Group maxima list mean-accuracy / worst-task (1,024 images) / worst-task (256 images) barriers.}
\label{tab:endpoint-paths-full}\label{tab:endpoint-paths}
\IFAppTableFont
\renewcommand{\arraystretch}{0.94}
\begin{tabular*}{\linewidth}{@{\extracolsep{\fill}}lrrrrr@{}}
\toprule
 & & & \multicolumn{2}{c}{Worst task} & \\
\cmidrule(lr){4-5}
Endpoint pair & CE & Macro & 1,024 & 256 & Expert KL\\
\midrule
\multicolumn{6}{@{}l}{\textbf{Between IF endpoints (5 paths; max. 0.07/0.54/1.48)}}\\
IF(TA)$\leftrightarrow$IF(WA) & 0.0000 & 0.00 & 0.31 & 0.66 & 0.223/0.222/0.223\\
IF(TA)$\leftrightarrow$IF(TIES) & 0.0000 & 0.07 & 0.49 & 1.41 & 0.223/0.218/0.218\\
IF(WA)$\leftrightarrow$IF(TIES) & 0.0000 & 0.04 & 0.47 & 0.66 & 0.223/0.218/0.218\\
IF(TA)$\leftrightarrow$IF(RegMean) & 0.0000 & 0.05 & 0.51 & 1.33 & 0.223/0.214/0.217\\
IF(Iso-C)$\leftrightarrow$IF(WA) & 0.0000 & 0.00 & 0.54 & 1.48 & 0.189/0.188/0.223\\

\addlinespace[3pt]\multicolumn{6}{@{}l}{\textbf{IF endpoint to joint training (6 paths; max. 0.00/0.20/1.52)}}\\

IF(TA)$\leftrightarrow$MTL s0 & 0.0000 & 0.00 & 0.20 & 0.51 & 0.223/0.173/0.211\\
IF(WA)$\leftrightarrow$MTL s1 & 0.0000 & 0.00 & 0.10 & 0.47 & 0.223/0.176/0.225\\
IF(TIES)$\leftrightarrow$MTL s2 & 0.0000 & 0.00 & 0.08 & 0.62 & 0.218/0.176/0.225\\
IF(RegMean)$\leftrightarrow$MTL s0 & 0.0000 & 0.00 & 0.13 & 1.52 & 0.217/0.170/0.211\\
IF(TA)$\leftrightarrow$MTL(Iso-C) & 0.0000 & 0.00 & 0.00 & 0.31 & 0.223/0.147/0.198\\
IF(Iso-C)$\leftrightarrow$MTL s0 & 0.0000 & 0.00 & 0.03 & 0.62 & 0.189/0.159/0.211\\

\addlinespace[3pt]\multicolumn{6}{@{}l}{\textbf{Between jointly trained models (2 paths; max. 0.00/0.29/1.21)}}\\

MTL s0$\leftrightarrow$MTL s1 & 0.0000 & 0.00 & 0.24 & 0.66 & 0.211/0.203/0.225\\
MTL s0$\leftrightarrow$MTL s2 & 0.0000 & 0.00 & 0.29 & 1.21 & 0.211/0.201/0.225\\

\addlinespace[3pt]\multicolumn{6}{@{}l}{\textbf{Initialization to joint training (1 path)}}\\

TA initialization$\leftrightarrow$MTL s0 & 0.0000 & 0.00 & 0.00 & 0.00 & 0.929/0.203/0.211\\
\bottomrule
\end{tabular*}\end{IFAppItem}
\end{figure}

\begin{multicols}{2}[][50pt]

\IFAppHeading{Unseen-task generalization}
Tab.~\ref{tab:unseen-task-details} evaluates both the eight merged tasks and the twelve tasks not involved in merging on a common set of 256 test images per task. The six IF endpoints reach 56.2\%--57.6\% on unseen tasks, while the three joint-training endpoints started from the pretrained model reach 51.7\%--53.2\%. In a comparison matched on merged-task performance, the IF endpoint from Iso-C and 2,000 steps of joint training both reach 88.6\%, with 57.6\% and 53.3\% on unseen tasks. Relative to the pretrained model's 62.6\%, these are drops of 5.0 and 9.3 percentage points, respectively, indicating that IF-Merge retains more unseen-task capability in this setting.

\end{multicols}

\begin{figure}[!tbp]\IFAppFloatBody
\begin{IFAppItem}{table}
\caption{Accuracy on the eight merged tasks and twelve unseen tasks for CLIP ViT-B/32 (\%, 256 test images per task). Joint-training seeds 0--2 start from the zero-shot model; runs without a stated step count use 3,000 steps. WiSE-FT interpolates between the pretrained weights and the joint-training solution of seed 0. Dashes denote unreported scores.}
\label{tab:unseen-task-details}
\IFAppTableFont\renewcommand{\arraystretch}{1.03}
\begin{minipage}[t]{\dimexpr(\linewidth-\columnsep)/2\relax}
\vspace{0pt}\IFAppTableFont
\begin{tabularx}{\linewidth}{@{}>{\raggedright\arraybackslash}Xrr@{}}
\toprule
Model & \shortstack{Merged\\tasks} & \shortstack{Unseen\\tasks}\\
\midrule
Pretrained & -- & 62.6\\
\midrule
Init.\ (TA) & -- & 54.6\\
Init.\ (TIES) & -- & 56.2\\
Init.\ (RegMean) & -- & 57.7\\
Init.\ (Iso-C) & -- & 53.8\\
\midrule
IF-Merge (WA) & 87.5 & 57.1\\
IF-Merge (TA) & 87.0 & 56.5\\
IF-Merge (TIES) & 87.4 & 56.8\\
IF-Merge (RegMean) & 87.6 & 56.4\\
IF-Merge (Iso-C) & 88.6 & 57.6\\
IF-Merge (Iso-CTS) & -- & 56.2\\
\midrule
Midpoint of IF(TA) and joint seed 0 & -- & 58.0\\
Midpoint of IF(Iso-C) and joint seed 0 & -- & 57.6\\
\bottomrule
\end{tabularx}
\end{minipage}\hfill
\begin{minipage}[t]{\dimexpr(\linewidth-\columnsep)/2\relax}
\vspace{0pt}\IFAppTableFont
\begin{tabularx}{\linewidth}{@{}>{\raggedright\arraybackslash}Xrr@{}}
\toprule
Model & \shortstack{Merged\\tasks} & \shortstack{Unseen\\tasks}\\
\midrule
Joint training seed 0 (200 steps) & 77.4 & 58.1\\
Joint training seed 0 (500 steps) & 82.7 & 54.5\\
Joint training seed 0 (1,000 steps) & 85.2 & 54.9\\
Joint training seed 0 (1,500 steps) & 87.7 & 52.0\\
Joint training seed 0 (2,000 steps) & 88.6 & 53.3\\
Joint training seed 0 & 90.1 & 53.0\\
Joint training seed 1 & -- & 51.7\\
Joint training seed 2 & -- & 53.2\\
Joint training (averaged init.) & -- & 53.1\\
Joint training (Iso-C init.) & -- & 51.4\\
\midrule
WiSE-FT ($\lambda=0.3$) & 77.2 & 62.3\\
WiSE-FT ($\lambda=0.4$) & 82.9 & 61.8\\
WiSE-FT ($\lambda=0.5$) & 86.3 & 60.7\\
WiSE-FT ($\lambda=0.6$) & 88.2 & 59.7\\
WiSE-FT ($\lambda=0.7$) & 89.1 & 58.8\\
WiSE-FT ($\lambda=0.8$) & 89.9 & 57.1\\
WiSE-FT ($\lambda=0.9$) & 90.2 & 55.4\\
\bottomrule
\end{tabularx}
\end{minipage}
\end{IFAppItem}
\end{figure}
\par\vspace{8pt}

\begin{multicols}{2}[][35pt]

Unseen-task gains vary by initialization: $+3.8\%$ for Iso-C, $+1.9\%$ for TA, and $-1.3\%$ for RegMean. WiSE-FT ($\lambda=0.7$) reaches 89.1\%/58.8\%, illustrating how interpolation adjusts adaptation and retention. Low-loss connectivity thus coexists with distinct task behavior.

\end{multicols}

\end{document}